\documentclass[11pt]{article}
\usepackage[letterpaper,margin=1in]{geometry}
\usepackage{amsmath,amsthm,amssymb,booktabs,graphicx,xcolor,microtype,url}
\definecolor{deepblue}{RGB}{27,72,122}
\usepackage[colorlinks=true,citecolor=teal,urlcolor=deepblue,linkcolor=deepblue]{hyperref}
\hypersetup{pdftitle={Why Can More Uncertain Language Models Generate Less Diverse Outputs?},
pdfauthor={Hangyu Liu},pdfsubject={Finite memory, predictive entropy and dispersion across generated documents}}
\newtheorem{theorem}{Theorem}
\newtheorem{corollary}[theorem]{Corollary}
\newtheorem{proposition}[theorem]{Proposition}

\newcommand{\hf}{H_{\rm free}}
\newcommand{\ce}{\mathrm{CE}}

\title{Why Can More Uncertain Language Models\\[3pt]Generate Less Diverse Outputs?}
\author{Hangyu Liu\\[2pt]\small Independent Researcher\\
\small\href{mailto:ylzz1997@outlook.com}{\texttt{ylzz1997@outlook.com}}}
\date{}
\makeatletter
\renewcommand{\maketitle}{%
\begin{center}
{\LARGE\bfseries\@title\par}
\ifx\@author\@empty\else
\vspace{.8em}\begin{tabular}{c}\@author\end{tabular}\par
\fi
\end{center}}
\makeatother
\begin{document}
\maketitle
\begin{abstract}
Increasing token entropy is a common way to encourage exploration in
on-policy reinforcement learning. The intuition is that more
randomness at each step should lead to more diverse responses. Yet
higher token entropy can coincide with more similar token
frequencies across responses. The key is how long a random choice
influences later tokens.

When memory is limited, local fluctuations tend to average out over
a long response. With enough memory, responses can converge because
the model infers a common writing style from the prompt. In a
two-style Bernoulli mixture, we prove that for sufficiently long
prompts, an intermediate memory window maximizes token-frequency
variance across responses to the same prompt. This window grows
logarithmically with response length. A finite-state calculation
predicts this window to within one token in all 288 comparisons
across 72 trained Transformers.

The context window determines how much history a model can see.
Model capacity affects how effectively it uses that history. In
controlled experiments with the same context window, narrower
Transformers have higher token entropy during generation. Their
larger local fluctuations produce more variation in token
frequencies across short responses. Wider models sustain stronger
correlations across positions, allowing early differences to
persist. For long responses, the ordering reverses and frequency
variance is higher in the wider models. By modeling the learning
dynamics, we predict the crossover length before training.

In Pythia-160M and Pythia-410M, restricting context to 16 tokens
raises mean next-token entropy on shared prefixes. Individual
responses contain more distinct tokens on average, yet
token-frequency variance across responses falls by 49\% and 36\%,
respectively. Weaker covariance across text blocks accounts for most
of both declines.
\end{abstract}

\section{Introduction}
Imagine two writing styles. In one, a particular word appears about
twenty times per hundred tokens. In the other it appears about eighty
times. A writer who forgets the style after every token might flip a
fair coin each time. Individual choices become maximally uncertain,
yet almost every long text uses the word about half the time.

Now ask a model to continue the same paragraph twice. With enough
memory it can infer the style from the opening. Two
continuations then agree for a different reason. Each follows the same
evidence. Between these extremes a chance choice can steer an answer
for many tokens, even when the opening is identical. \emph{How much
memory makes repeated answers to one prompt most varied?}

We study the variance of a frequency across independently generated
answers, holding the prompt fixed. This choice matters for applications
that compare several rollouts of one problem \cite{dapo}. It also
distinguishes two meanings of diversity. Under ancestral sampling with deterministic
states, the mean next-token entropy $\hf$ along a model's own paths is the
entropy of complete strings divided by their length. For example,
uniformly permuting $n/2$ zeros and $n/2$ ones gives nearly one bit per
token, yet the frequency of ones is always $1/2$.

We first show why an intermediate window can give the most varied
answers. In a two-style source with a sufficiently long shared prompt,
the maximizing window grows logarithmically with answer length
(Section~\ref{sec:window}). To predict its location at finite lengths,
we compute the variance for every candidate window before training.
After 2,048 updates, the prediction is within one token of the observed
maximizer in all 288 comparisons across 72 Transformers
(Section~\ref{sec:learned}).

At a fixed window, even the ordering of two predictors can change
as answers grow. We prove this reversal for two suffix rules with
different assumed noise levels and observe it in trained models of
different widths. Sections~\ref{sec:measure} and~\ref{sec:load}
trace the reversal to the effect of a choice on later predictions.
We bound this effect using information about the generated past
and forecast its contribution from AdamW dynamics. Finally, we
test whether shortening context makes the frequencies of tokens
more alike across answers in English (Section~\ref{sec:real}).

\paragraph{Related work.}
Markov approximation characterizes entropy rates \cite{gray}.
Work on language models relates prediction to memory and
calibration \cite{bergovoy,braverman}. To connect generation
diversity \cite{wu} to long-range lexical statistics
\cite{takahashi}, we ask how much a draw changes expected future
counts. We use a martingale decomposition \cite{zhu} and bound
local variance via binary entropy \cite{wyner}. Our Transformer
\cite{attention} analysis builds on counting
\cite{yehudai,shaffy}, associative memory \cite{cabannes}
and repeated observations \cite{zucchet}.

\section{When is variation across answers largest?}
\label{sec:window}
A document draws a marker rate $\Theta$ uniformly from
$\{p,\bar p\}$, where $0<p<1/2$ and $\bar p=1-p$. Given $\Theta$,
the marker indicators $X_i$ are independent Bernoulli draws.
Write $P_j$ for the law of $j$ bits, $H_j=H(P_j)$ in bits,
$H_0=0$, and $\delta=1/2-p$. The marker frequency
$M_n=n^{-1}\sum_{i=1}^n X_i$ has variance $\delta^2+p\bar p/n$.

At prediction time the model sees the last $k$ raw bits, or all
available bits if fewer. Population cross-entropy (CE) is uniquely
minimized at the true conditional probability given this information,
since the excess conditional loss is a KL divergence and all suffixes
have positive probability. With $s$ markers in $j$ visible bits the
probability of the high rate is $\eta_j(s)$ and the predictor is
\[
 \omega=p/\bar p,\qquad \eta_j(s)=(1+\omega^{2s-j})^{-1},
 \qquad g_j(s)=p+2\delta\,\eta_j(s).
\]
The two possible window laws $\mu_p^k,\mu_{\bar p}^k$ are Bernoulli
product measures. Their overlap
$\tau_k=\sum_x\min\{\mu_p^k(x),\mu_{\bar p}^k(x)\}$ is twice the
minimum error of guessing the style, with $\tau_0=1$.
All multiplicative constants in $\asymp_p$ depend only on $p$.

\paragraph{Starting without a prompt.}
Let $Q_{n,k}$ generate $n$ bits using this predictor. Write
$L_{n,k}=-\mathbb E_{P_n}\log_2 Q_{n,k}/n$ for test CE and
$D_{n,k}=nL_{n,k}-H_n$ for total forward KL in bits.

\begin{theorem}[Local entropy and document variance]\label{thm:window}
For $0\le k\le n$, the mean free entropy equals test CE,
\begin{equation}
 H(Q_{n,k})/n=L_{n,k}=[H_k+(n-k)(H_{k+1}-H_k)]/n.
 \label{eq:window-ce}
\end{equation}
It decreases strictly up to $k=n-1$. With $Q=Q_{n,k}$,
$\mathbb E_Q M_n=1/2$ and
\begin{align}
 \operatorname{Var}_Q(M_n)&\asymp_p(1+n\tau_k)^{-1}
 \asymp_p (1+D_{n,k})^{-1},\label{eq:window-var}\\
 \mathbb E_Q|M_n-1/2|&\asymp_p(1+n\tau_k)^{-1/2}.\label{eq:window-abs}
\end{align}
For $k\ge1$, $\tau_k\asymp_p k^{-1/2}e^{-Ck}$, with
$C=-\ln(2\sqrt{p\bar p})>0$.
\end{theorem}

\begin{corollary}\label{cor:window}
If $n\tau_k\to0$, the total variation distance to $P_n$ tends to zero.
If $n\tau_k\to\infty$, it tends to one and the frequency concentrates
at $1/2$. The latter holds even with vanishing excess CE per token
when $k=\lfloor(1-\epsilon)\ln(n)/C\rfloor$ for fixed $0<\epsilon<1$.
\end{corollary}

\paragraph{Starting from the same evidence.}
Give every model the same random prompt $Z\sim P_h$ with $h\ge k$.
Generate $n$ more tokens and measure their frequency $M$ excluding
the prompt. Let $Q^Z$ be this continuation law and $P^Z$ the true
law given $Z$. Write
\[
 W_{n,k}=\mathbb E_Z\operatorname{Var}_{Q^Z}(M),\qquad
 D^h_{n,k}=\mathbb E_Z D_{\rm KL}(P^Z\Vert Q^Z).
\]
We average the variance \emph{after} conditioning. Between-prompt
variation in the expected answer therefore contributes nothing.

\begin{theorem}[Repeated answers to one prompt]\label{th:warm}
For every $n\ge1$ and $0\le k\le h$, both mean test CE and mean
free entropy equal $H_{k+1}-H_k$, strictly decreasing in $k$. Yet
\begin{equation}
 \boxed{\displaystyle
 W_{n,k}\asymp_p \frac1n+\frac{n\tau_k}{(1+n\tau_k)^2}
 \asymp_p\frac1n+\frac{D^h_{n,k}}{(1+D^h_{n,k})^2}.}
 \label{eq:warm}
\end{equation}
If $h\ge\lceil\ln(n)/C\rceil$, every maximizing window satisfies
$Ck_{\max}=\ln n-\frac12\ln\ln n+O_p(1)$ as $n$ grows, with
a deterministic bounded remainder.
\end{theorem}

\begin{figure}[htbp]
\centering\includegraphics[width=\linewidth]{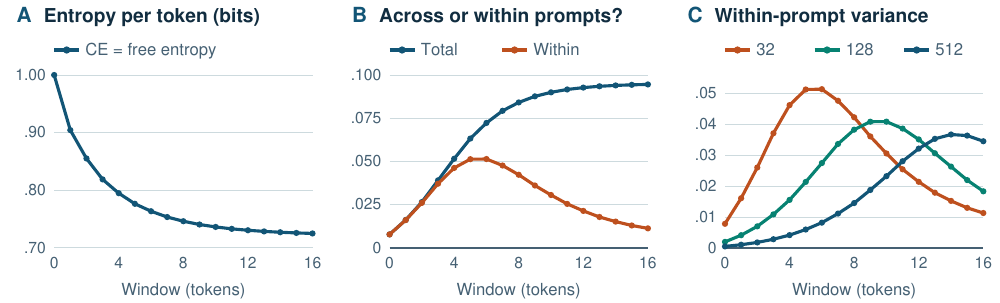}
\caption{A shared prompt changes the effect of memory.
Each point is an exact finite recursion for $p=.2$ and the same
distribution of 16-token prompts. Total variance pools responses
over prompts. Within-prompt variance compares responses to the same
prompt. Panels A and B use 32 generated tokens. Panel C varies that length.}
\label{fig:warm}
\end{figure}

For 32 new tokens, increasing the window from zero to six to
fourteen lowers entropy from $1$ to $.764$ to $.727$ bits. The
within-prompt variance first rises from $.0078$ to $.0514$, then
falls to $.0152$ (Figure~\ref{fig:warm}). At the long end, much of
the remaining variation across documents comes from the prompts.

\paragraph{Why an intermediate window wins.}
When $n\tau_k$ is large, many chances to change style make long
averages concentrate. When $n\tau_k$ is small, most continuations
follow the style revealed in the prompt. The key to the lower bound
is a rare suffix with nearly equal counts. One more draw can shift the
predictions for order $\min(n,1/\tau_k)$ steps. We next quantify
this effect. Appendices~\ref{app:window} and~\ref{app:warm}
give the proofs.

At fixed $k\ge1$, the variance ratio $4nW_{n,k}$ relative to
a memoryless fair coin increases strictly with length and first
reaches one at $n\asymp_p\tau_k^{-1/2}$
(Appendix~\ref{app:cross-test}).

\section{Does the peak survive learning?}\label{sec:learned}
A trained decoder may treat two orderings of the same suffix
differently. Write $q(w)$ for any fixed probability of a one given
the ordered $k$-bit suffix $w$. Let $W_q$ be its mean within-prompt
variance for the setting of Theorem~\ref{th:warm} and $W_*$ that
of the CE optimum. We give two ways to control the discrepancy.

\paragraph{An average error guarantee.}
Let $e$ be test CE in excess of the optimal $k$-window CE in bits
per token. With $\operatorname{kl}_2$ denoting binary KL in bits,
\begin{equation}
 \operatorname{kl}_2(2W_*\Vert 2W_q)\le 2ne.
 \label{eq:kl-certificate}
\end{equation}
Indeed the optimal chain is stationary on $P_k$, so its forward
KL to the learned continuation law, averaged over prompts, is $ne$.
For two independent answers to the same prompt this doubles.
Output a bit with probability $(M-M')^2$ given their frequencies.
Its mean is twice the within-prompt variance. Data processing proves
\eqref{eq:kl-certificate}. At the peak, bounded $ne$ guarantees
$W_q$ bounded away from zero. Even vanishing $e$ alone permits the
peak height at that window to tend to zero.

\begin{theorem}[Stability under logit error]\label{th:uniform-window}
Suppose the largest absolute difference $\varepsilon$ between
the logits of $q(w)$ and $g_k(|w|_1)$, in natural units, is at most
$A_0/(k+1)$ on $k$-bit suffixes. Here $|w|_1$ counts ones. With $h\ge k$ as above and fixed $A_0$,
\[
 W_q\asymp_{p,A_0}\frac1n+\frac{n\tau_k}{(1+n\tau_k)^2}.
\]
If $k\to\infty$ and $n^2\tau_k\to0$, then $nW_q\to p\bar p$.
\end{theorem}

The rule need not be symmetric or monotone. The uniform tolerance
has the right order. Allowing $k\varepsilon$ to diverge arbitrarily
slowly permits a monotone predictor with vanishing logit error to
suppress the peak at $n\tau_k\asymp1$. Appendix~\ref{app:robust}
proves these claims and bounds free entropy on the learned paths.

\paragraph{A sufficient width.}
A two-block Transformer can meet this tolerance simultaneously
for all windows up to $K$ at width $O_p(1+\ln K)$. Uniform attention
uses a beginning token to encode the imbalance of ones and zeros.
The optimal logit saturates exponentially in that imbalance, so
the feedforward layers need to resolve only $O_p(1+\ln K)$ distinct
values to accuracy $K^{-2}$. Proposition~\ref{prop:representation}
constructs the weights. Thus a window range up to order $\ln n$
can exhibit the peak at width $O_p(1+\ln\ln n)$. This is an
existence bound with growing weights.

\paragraph{Testing the prediction before training.}
We trained 72 two-layer causal Transformers on the two-style
source, crossing $p=.1,.2$, widths $4,8,32$ and 12 paired seeds.
One model sees all prefix lengths during CE training. For every
prediction we retain its weights and give it a beginning token and
the last $k$ bits, resetting positions. We evaluate every suffix
through length 14. Exact recursion over the 32,767 states gives
the response moments for prompts of length 14.

\begin{figure}[htbp]
\centering\includegraphics[width=\linewidth]{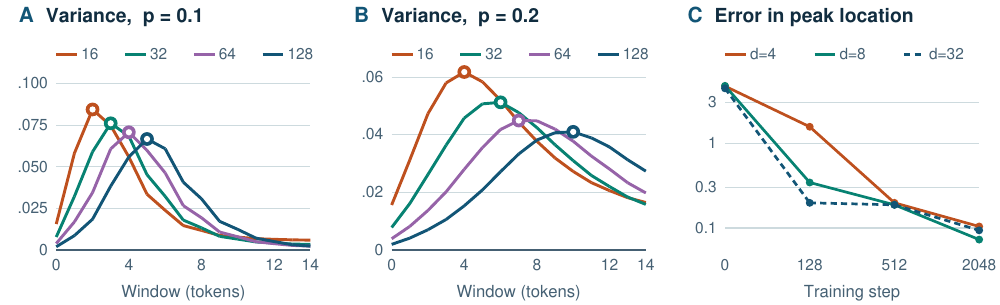}
\caption{An intermediate window maximizes same-prompt variance
in trained decoders. The first two panels show seed means at width
eight. Colors give continuation lengths. Circles mark windows chosen from the
CE-optimal recursion. The final panel shows how far the maximizing
window of each trained model lies from the prediction, averaged
over both sources, four lengths and 12 seeds at each width (tokens, log scale).}
\label{fig:learned}
\end{figure}

For $n=16,32,64,128$ the predicted maxima are $2,3,4,5$ at
$p=.1$ and $4,6,7,10$ at $p=.2$. After 2,048 updates, the chosen
window beats both endpoints in all 288 comparisons. It is optimal
in 262 and one token away in 26. CE and free entropy both fall
from zero history to this window and again to the longest window.
The mean location error falls from $1.56$ tokens at width four and
$.20$ at width 32 after 128 steps to at most $.11$ at both widths.
Teacher CE alone certifies both comparisons in 203 cases via
\eqref{eq:kl-certificate} (Appendix~\ref{app:network-tests}).

\subsection{Holding the window fixed and changing the answer length}
Which model gives more varied answers when both see the same
number of tokens? Consider a predictor that acts as though the two
styles were harder to distinguish. Both predictors receive prompts
from the original source. Only the prediction rules change.

\begin{theorem}[Length reversal]\label{th:length}
Fix $0<p<q<1/2$. Take prompts from the $p$ source with $h\ge k$.
For $r=p,q$ use any ordered suffix rule within $A_0/(k+1)$ in
maximum logit error of the optimal rule for source $r$.
Write $t_r=\tau_k(r)$ and $N_*=(t_pt_q)^{-1/2}$.
For sufficiently large $k$ the $q$ rule has higher test CE and
higher free entropy at every length. Its pooled variance is lower
for $n\ge2$. For some fixed $0<c<C$ its within-prompt variance satisfies
\[
 W_q>W_p \quad(n<cN_*),\qquad W_q<W_p \quad(n>CN_*).
\]
\end{theorem}

The noisier rule changes style more often. While its choices
already average out, a change of style is still rare for the
other rule. The two within-prompt variances scale as $1/(nt_q)$ and $nt_p$ near
the crossover. Equating them gives the geometric mean above.
Appendix~\ref{app:noise} also shows how small the loss gap can be.
For the exact rules with $q-p\to0$, $k(q-p)\to\infty$ and
$n=\lceil1/t_p\rceil$, both CE and entropy gaps vanish. Yet
$W_p$ stays bounded below while $W_q\to0$. If $E$ is the CE gap
in bits per token, then
\[
 \ln(W_p/W_q)\sim (1-2p)k\sqrt{\frac{\ln 2}{2p(1-p)}\,E}.
\]

\paragraph{A width comparison at fixed context.}
We tested this change in ordering by training 48 fresh pairs of
widths 4 and 32 at $p=.15$. We fixed $k=7$ and 128 AdamW updates
before training. The two widths see identical documents.
For each pair we compute continuation moments at every
length up to 256. Width four raises test CE by $.0142$ bits per
token. At lengths 8 and 128 it raises free entropy by $.060$ and
$.064$ bits. Yet the difference in $W$ changes from $+.00672$
to $-.01132$. At both lengths the narrower model also has lower
pooled variance and smaller mean absolute distance from $1/2$.
The joint one-sided test of these nine predictions gives
$p=7.51\times10^{-5}$ (Appendix~\ref{app:width-pred}).

\begin{figure}[htbp]
\centering\includegraphics[width=\linewidth]{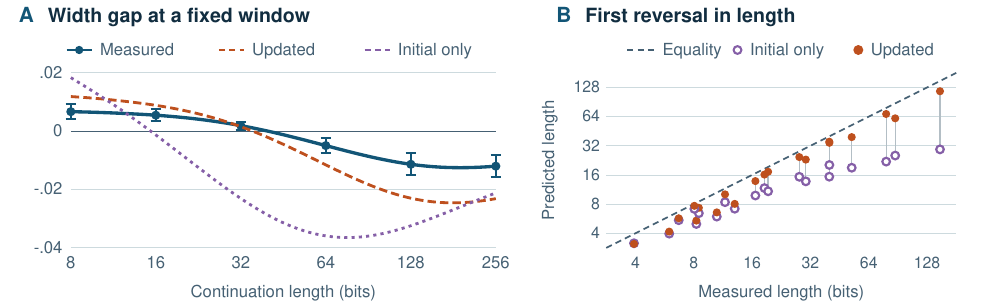}
\caption{Width 4 minus width 32. Left, within-prompt variance gap
at $k=7$ after 128 updates, with pointwise 95\% intervals.
Right, predicted versus measured reversal lengths for five windows
and four checkpoints. Each vertical line joins the two forecasts.
Length axes are logarithmic.}
\label{fig:horizon}
\end{figure}

\paragraph{Predicting the reversal before training.}
Updating the logit Jacobian every 16 AdamW steps gave 35.3
tokens, versus 40.0 observed. All 20 forecasts in
Figure~\ref{fig:horizon} were early. The largest error at
$k=7$ was how strongly a draw influenced later choices.
Recomputing derivatives every step helped when given each
trial's initialization (Appendix~\ref{app:transfer-time}).
Section~\ref{sec:load} removes that information.

\section{How much can one choice change an answer?}\label{sec:measure}

Before turning to multi-attribute models and pretrained language models,
we separate three distinct sources of document-level variation.
For token features $F_i$, which may be scalars or vectors, write
$T=\sum_{i=1}^n F_i$ for the document sum. At a fixed prompt
$\mathcal F_0$, the variance trace of the document average $T/n$ splits
into within-position fluctuations and cross-position covariances,
\begin{equation}
 \operatorname{tr}\operatorname{Cov}(T/n)
 =n^{-2}\sum_{i,j}\operatorname{tr}\operatorname{Cov}(F_i,F_j).
 \label{eq:cov}
\end{equation}
The $n$ diagonal terms measure variability at individual positions.
The other $n(n-1)$ terms measure how pairs of positions vary together.

\paragraph{Separating draw noise, prefix variation, and covariance.}
Specialize to binary signs $X_i\in\{-1,1\}$ and write
$\mu_i=\mathbb E[X_i\mid\mathcal F_{i-1}]$ for the conditional mean
given the prompt and draws through step $i-1$.
The frequency of positive signs is $M=(1+n^{-1}\sum_iX_i)/2$.
Let $W=\mathbb E\operatorname{Var}(M\mid\mathcal F_0)$.
We average three quantities over prompts and the relevant positions,
namely
the conditional draw variance $\bar v=\mathbb E[1-\mu_i^2]$,
the variation of predictions across sampled prefixes
$v_{\rm path}=\mathbb E\operatorname{Var}(\mu_i\mid\mathcal F_0)$,
and the average covariance $C$ between distinct signs given the prompt ($C=0$ at $n=1$).
Applying the law of total variance at every position turns
\eqref{eq:cov} into
\[
 4nW=\underbrace{\bar v}_{\rm draw}
     +\underbrace{v_{\rm path}}_{\rm prefix}
     +\underbrace{(n-1)C}_{\rm covariance}.
\]
Even with the prompt fixed, two continuations can reach different
prefixes and therefore assign different probabilities to the next token.
The first two terms sum to $1-S$, where $S$ averages the squared
prompt-conditional means $\mathbb E[X_i\mid\mathcal F_0]^2$.
Thus two models can exchange places as the answer grows.
Writing $\Delta$ for the first model minus the second, the first has higher $W$
exactly when $(n-1)\Delta C>\Delta S$. Both terms can depend on $n$.

\paragraph{Isolating the reach of one token choice.}
To see how much a single sampled token moves the final document count,
imagine drawing two tokens independently at the same prefix
$\mathcal F_{i-1}$. Let $\Delta F_i$ denote the difference between their
feature vectors, and let $\Delta b_i$ denote the difference between the
expected remaining sums $b_i=\mathbb E[\sum_{j>i}F_j\mid\mathcal F_i]$
following the two choices.
Because martingale increments $\mathbb E[T\mid\mathcal F_i]-\mathbb E[T\mid\mathcal F_{i-1}]$
are mutually orthogonal, we can sum their second moments to obtain
\begin{equation}
 \mathbb E\operatorname{tr}\operatorname{Cov}(T\mid\mathcal F_0)
 =\tfrac12\sum_{i=1}^n\mathbb E\|\Delta F_i+\Delta b_i\|^2 .
 \label{eq:innovation}
\end{equation}
Each term equals half the expected squared gap between the two
conditional forecasts of the entire document sum. Tokens that receive
zero direct feature weight ($F_i=0$) can still contribute strongly to
document dispersion through $\Delta b_i$ if they steer later choices.

For binary signs, write $g_i$ for one plus half the difference in
expected remaining sums after drawing $+1$ versus $-1$. For $F_i=X_i$, the $i$-th
contribution to $4n^2W$ is $\mathbb E[(1-\mu_i^2)g_i^2]$.
This weights local draw variance by the squared effect on the final sum.
Local entropy constrains the first factor, $v_i=1-\mu_i^2$. For path
averages $\bar v$ and $H$ (in bits),
$f^{-1}(H)\le\bar v\le H$ where $f(v)=h_2((1+\sqrt{1-v})/2)$
(Appendix~\ref{app:force}). The size of $g_i$ depends on whether later choices
reinforce or cancel the current one.

\paragraph{A universal mutual-information bound for any vocabulary.}
The same decomposition extends without modification to any finite
vocabulary. Write $p_i$ for the next-token distribution given the full prefix.
Represent each drawn token by its one-hot vector. Let
$V_{\rm id}$ be the resulting within-prompt variance trace of the
token-frequency vector. Let $A_0$ be the mean conditional variance
trace $\mathbb E[1-\|p_i\|^2]$, averaged over positions.
Suppose conditioning on the generated history reduces mean next-token
entropy by $\mathcal I$ bits per token beyond knowing only the prompt
and position. Then
\begin{equation}
 \bigl(\sqrt{nV_{\rm id}}-\sqrt{A_0}\bigr)^2
 \le (n-1)(\ln 2)\,\mathcal I .
 \label{eq:vocab-bound}
\end{equation}
For $A_0>0$, dividing by $A_0$ bounds the relative departure
from the draw contribution $A_0/n$,
\[
 \left|\sqrt{nV_{\rm id}/A_0}-1\right|
 \le \sqrt{(n-1)(\ln 2)\,\mathcal I/A_0}.
\]
Thus $(n-1)\mathcal I=o(A_0)$ suffices for $V_{\rm id}\sim A_0/n$.
A small information gain per token can still add up over a long answer.
In a family with a common output gain, two predictors remembering
one bit attain the same minimum CE and free entropy. One asymptotically
attains the bound, while the other cancels the bit's effect across
positions (Appendix~\ref{app:information}).

\section{How many attributes must the model remember?}\label{sec:load}
Draw $m$ independent fair signs. Each cycle reports them in order
with independent flips of probability $p\in(0,1/2)$. Start with a
one-cycle prompt unless specified. For each attribute compute the frequency of
positive reports in $n$ new cycles. Let $W$ average within-prompt
variances over attributes, and $A$ average absolute distances from $1/2$.

\paragraph{Memory per attribute.}
How much persistent variation can a memory-limited model sustain when
it must track $m$ attributes simultaneously?
Suppose a reader retains at most $B$ bits of mutual information
about the latent signs at each cycle start under the data law,
corresponding to $b=B/m\in[0,1]$ bits per attribute. It
minimizes CE given its current state and updates that state from
the new report and fresh randomness. Put $a=1-2p$.

\begin{theorem}[Capacity and diversity]\label{th:capacity}
At the realized states, mean test CE equals mean free entropy
$H$, with $1-H\le a^2 b$. The supremum of $W$ has order
$1/n+b$. At $b=1-h_2(p)$, even among readers attaining the
smallest possible CE, the limits of $4W$ fill $[0,a^4]$.
\end{theorem}

A prompt bit and its first generated replacement predict equally
well on data. Only the replacement preserves a random choice
across the answer (Appendix~\ref{sec:state-budget}).

\paragraph{Two roles of width.}
At fixed depth with one head per block and bounded projections,
a small fixed CE gain over a fair coin requires and admits width
$\Theta_p(\ln^2 m)$ for any window of at least $m$ tokens
(Theorem~\ref{th:widthcost}). A much weaker predictive signal
can already sustain diversity at constant width.

To see how, consider a two-block Transformer reading the latest
$m$ signs. One head scores positions over a range $\sigma\sqrt d$.
Its values can keep or reverse each sign according to its lag.
The output is a normalized weighted average followed by a scalar logit map. Only the oldest sign predicts the next attribute. Keep its sign,
and optimize the position scores, remaining signs and output gain
by population CE (Appendix~\ref{app:alternate}). Independent fair
distractors make every choice of their signs equally good on data.
The oldest position receives $e^{\sigma\sqrt d}$ times the weight
of any other for large $m$. Put $\beta=a^2 e^{\sigma\sqrt d}$. The CE gain is
only $\beta^2/(2m\ln2)+O(m^{-2})$ bits per token.
Intuitively, because the distractor signs are independent and fair on
the data distribution, flipping their value signs leaves population CE
unchanged. During free generation, however, keeping all distractor
signs aligned lets a chance imbalance reinforce itself across cycles,
whereas reversing them cancels the imbalance.

\begin{theorem}[Width for persistent variation]\label{th:signed-width}
Fix $d\ge9$ and $\sigma>0$ in this family. Let $m\to\infty$ and
$n/\ln m\to c\in(0,\infty)$. A CE minimizer with positive limiting
$W$ exists exactly when
\[
 d>d_c(c)=\frac1{\sigma^2}
 \left[\ln\frac{1}{2ca^2(1-e^{-1/(2c)})}\right]^2 .
\]
At or below this threshold all minimizers have $H\to1$ and
$W,A\to0$. Above it, keeping every sign gives $H<1$ and $W,A>0$
in the limit. Reversing all distractors still gives
$H\to1$ and $W,A\to0$.
\end{theorem}

When signs agree, a random imbalance of order $1/\sqrt m$ grows
at rate $\rho$ per cycle, where
$\beta\int_0^1 e^{-\rho u}\,du=1$ for $\beta>1$. Growth becomes
visible after $(\ln m)/(2\rho)$ cycles. This is the earliest possible leading-order onset. Counting each pattern once, only an exponentially
small fraction sustain fixed positive variance
(Appendix~\ref{app:envelope}). This count assigns no probabilities
to the outcomes of training.

\begin{figure}[htbp]
\centering\includegraphics[width=\linewidth]{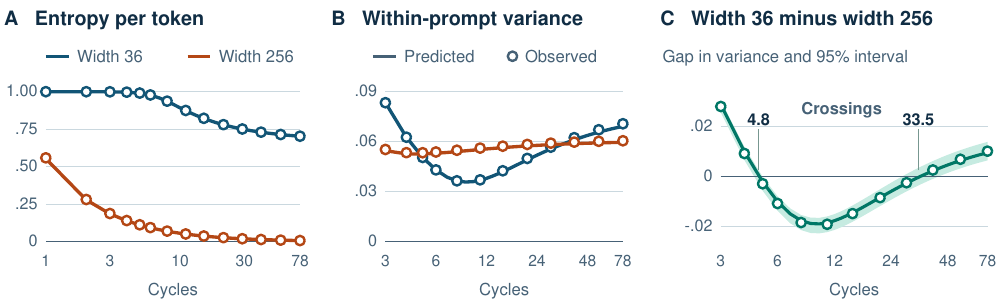}
\caption{Aligned signs at $m=65{,}536$. Lines predict free entropy
and within-prompt variance. Circles average 8,192 pairs of answers.
Shading gives pointwise paired 95\% intervals.}
\label{fig:feedback}
\end{figure}

With aligned signs stronger feedback amplifies noise sooner, yet
also lets the prompt determine the eventual sign more often.
At $a^2=1/2$ and $\sigma=(\ln 2)/4$ we predicted variance crossings
at 4.83 and 34.12 cycles and measured 4.77 and 33.54.
At 11 cycles the narrower model has higher CE and entropy, smaller
variance and frequencies closer to $1/2$. At 78 cycles only the
variance ordering changes (Figure~\ref{fig:feedback}, Appendix~\ref{app:rollout}).

\paragraph{What do trained models retain?}
In 480 networks the narrow model had higher entropy, yet its
$W$ advantage vanished when the load rose from one to two
attributes ($k=9$, 128 updates, 32 cycles, Appendix~\ref{app:lanes}).
With four and six attributes, reordering history at identical
test CE and teacher entropy produced $W$ ratios of 1.48 and 1.22
at width 32 (Appendix~\ref{app:address}).

\begin{figure}[htbp]
\centering\includegraphics[width=\linewidth]{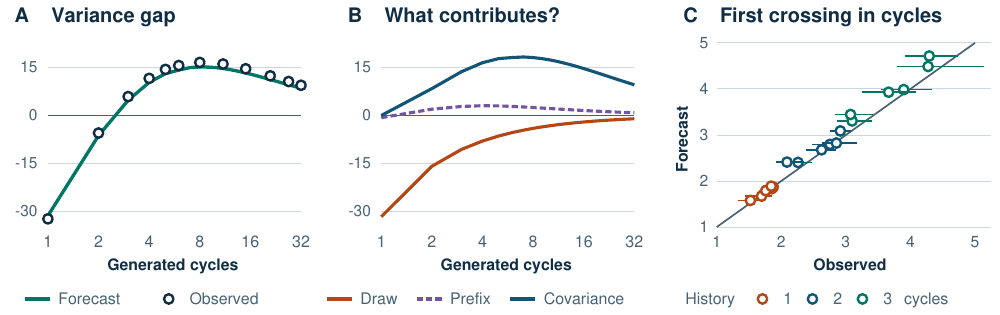}
\caption{Width 32 minus 4. A and B average the 18 settings
in units of $10^{-3}$. C compares interpolated crossings.
Bars invert a simultaneous 95\% bootstrap band for the observed gaps.}
\label{fig:crossing}
\end{figure}

\paragraph{When does the wider model pull ahead?}
We simulate AdamW \cite{adam,adamw} from random initialization
in 32 forecast blocks. We use Gaussian gradients
with the joint covariance across parameters and positions, computed
over all 32,768 documents. We train 256 models in 64 independent
blocks with four attributes. We vary batch size, update count and
prompt length (one to three cycles, filling the window).
Applying Section~\ref{sec:measure} per attribute, we find higher
CE, entropy and local variance at width 4. Its higher $W$ after one cycle
gives way to higher $W$ at width 32 on all 18 mean curves as cross-cycle
covariance accumulates (Figure~\ref{fig:crossing}).

The forecast located 17 of 18 first integer reversals. The band
identifies nine uniquely. Comparing the CE optimum with a fair coin
located 16 but overstated the gaps (RMSE $.0317$ versus $.00187$).
Retesting all three disagreements on 640 fresh blocks favored the
forecast twice and confirmed one miss (Appendix~\ref{app:cross-test}).

\section{What persists in generated English?}\label{sec:real}

We compare full context with a 16-token window at fixed Pythia
weights \cite{pythia}. We pair random draws across windows at
temperature one and divide each 512-token answer into four
128-token blocks.

\paragraph{A benchmark using 33 function words.}
For each of 16 four-token prompts we draw 16 pairs of answers per
model. We sum the sample variances of the 33 word frequencies within
each prompt and average over prompts to get $V$. Dividing by the
corresponding variation across 60 WikiText-103 articles \cite{wiki}
gives $R$ (Appendix~\ref{app:text-full}).

\begin{table}[htbp]\centering\small
\caption{Function words on 16 prompts. Changes are short minus full.
CE uses WikiText. The two entropy changes use the same full-context
prefixes and each policy's own paths, respectively. All three changes
are in bits per token. The share is the fraction of the decline in
$V$ due to weaker covariance across blocks.}
\label{tab:english}
\begin{tabular}{lrrrrrr}
\toprule
Pythia & $\Delta\ce$ & Same prefix & Own path & Full $R$ & Short $R$ & Share\\
\midrule
160M & $+1.680$ & $+.076$ & $-.334$ & .738 & .588 & 76\%\\
410M & $+1.789$ & $+.456$ & $+.076$ & .994 & .557 & 70\%\\
\bottomrule
\end{tabular}
\end{table}

Shortening context raised test CE and mean next-token entropy on
shared prefixes in both models. Word frequencies varied less across
answers, largely because the four blocks covaried less
(Table~\ref{tab:english}). At 160M the short window led to
more predictable continuations, lowering entropy along the model's
own paths. The corresponding change at 410M was inconclusive.
Appendix~\ref{app:real} separates these two effects.

The 33 words also became less frequent. Even after adjusting for
their total rate, the effect of a draw on expected future counts
weakened (Appendix~\ref{app:lex}). We next include every token ID
and ask whether persistence still declines when repetitions within
each block count only once.

\subsection{Full-vocabulary replication on 59 WikiText openings}

We used the first four tokens of each of the 60 WikiText articles.
For each article and model we generated eight pairs of answers,
giving 960 pairs or 1,920 answers. Two articles share an opening.
We computed statistics per article, averaged the two estimates
for that opening and weighted all 59 distinct openings equally
(Appendix~\ref{app:sets}).

We measure dispersion in two ways. First we count all 50,304
token IDs to obtain the frequency variance $V_{\rm id}$ of
\eqref{eq:vocab-bound}. Then we record which IDs appear in each
block. For a block with set $K_b$, its unit vector
$Z_b=\mathbf1_{K_b}/\sqrt{|K_b|}$ ignores repeated uses of the same
ID within the block. Let $V_Z$ be the variance trace of the average
of the four vectors. Writing $A$ for their mean variance trace and
$C$ for the mean covariance trace across the six block pairs gives
$4V_Z=A+3C$. We apply this split separately to each representation.

\begin{table}[htbp]\centering\small
\caption{Full context to 16 tokens on 59 openings. Entropy changes
are in bits per token with pointwise 95\% intervals. Parentheses
give the mean change in distinct IDs or the relative change in
variance. Each covariance share uses the variance drop directly
above it. Appendix~\ref{app:sets} gives the resampling method and
adjusted intervals for the six planned contrasts.}
\label{tab:fullvocab}
\begin{tabular}{@{}lrr@{}}
\toprule
Metric & Pythia-160M & Pythia-410M\\
\midrule
$\Delta$ entropy, same prefix & $+.100\ [+.051,+.147]$ & $+.459\ [+.406,+.514]$\\
$\Delta$ entropy, own path & $-.285\ [-.381,-.189]$ & $+.057\ [-.047,+.159]$\\
Mean distinct IDs per answer & $320.3 \to 333.5\ (+13.2)$ & $296.3 \to 323.2\ (+26.8)$\\
\midrule
\multicolumn{3}{@{}l}{\emph{Token frequencies, counting every occurrence}}\\
Variance $512V_{\rm id}$ & $3.276\to1.661\ (-49.3\%)$ & $3.031\to1.933\ (-36.2\%)$\\
Cross-block share & $74.5\%$ & $85.1\%$\\
\midrule
\multicolumn{3}{@{}l}{\emph{Normalized sets, counting each ID once per block}}\\
Variance $4V_Z$ & $1.000\to .906\ (-9.4\%)$ & $1.070\to .922\ (-13.8\%)$\\
Cross-block share & $93.2\%$ & $97.1\%$\\
Cross-block covariance $C$ & $.0399\to .0108$ & $.0637\to .0160$\\
Single-block variance $A$ & $.8801\to .8737$ & $.8787\to .8744$\\
$\Delta(4V_Z)$ excluding the 33 words & $-.0875$ & $-.1467$\\
\bottomrule
\end{tabular}
\end{table}

\paragraph{More types per answer, more similar frequencies across answers.}
Truncation increased the mean number of distinct IDs in an answer
while reducing frequency variance in both models
(Table~\ref{tab:fullvocab}). Most of the latter change came from
weaker covariance across blocks. Even when repeated uses within a
block counted only once, dispersion of the four-block average fell
on 57 of 59 openings at 160M and 58 of 59 at 410M. Removing all
IDs in the original 33 word groups preserved the decline.

\paragraph{What changed within a block?}
Before generating these answers we recorded in a local analysis
plan that we expected $A$ to rise and both $C$ and $4V_Z$ to fall.
The latter two predictions held at both sizes. The first failed.
At 160M, corresponding blocks from different answers shared a
slightly larger fraction of their types after truncation, lowering
$A$. At 410M the interval for its change included zero.

An exploratory count of how many blocks contained each ID helps
explain the difference. The sets of types in two complete answers
differed in more IDs after truncation. The contribution from reuse
across blocks fell by more than this increase in presence variance
(Appendix~\ref{app:sets}).

\section{Discussion}

Memory lets the prompt constrain an answer and lets a chance choice
steer later tokens. With little memory, fluctuations average out.
With ample memory, answers may converge on the style revealed by the
prompt. In between, an early choice can leave a lasting mark.
These competing effects explain why an intermediate window can
maximize variation and why the ranking can change with answer length.

\paragraph{Scope of the predictions.}
The logarithmic scale in Theorem~\ref{th:warm} concerns a two-style
source with a sufficiently long shared prompt. Theorem~\ref{th:length}
compares two suffix rules. The width experiments test whether trained
models also reverse their ordering. A fixed CE gain requires the
width scale of Theorem~\ref{th:widthcost} under bounded projections.
The threshold in Theorem~\ref{th:signed-width} concerns a particular
family with positional attention. Our AdamW forecast uses the known
law of short binary documents and can cost more than training.
Its uniform error bound at fixed architecture and training time
can have large constants (Appendix~\ref{app:crossing-bound}).

\paragraph{Interpreting the language tests.}
We measure lexical persistence at fixed weights. Semantic diversity
and task reward require separate tests. Along generated paths, entropy fell at 160M and
its change at 410M had an interval spanning zero. On the original
16 prompts the local variance of the 33 features fell in both
models. Answers clustered more tightly around their own prompt
means, which on average moved farther from the WikiText mean.
The change in individual answers' distance to the WikiText mean
was inconclusive at both sizes. Covariance shares depend on the features and
block boundaries. On both sets of prompts, the short window raised
entropy on shared prefixes while reducing lexical persistence.

\paragraph{Use of AI tools.}
OpenAI Codex assisted with derivations, code, analysis and drafting.
Google Gemini assisted with review and editing.

\clearpage
\appendix
\section{Proof of Theorem~\ref{thm:window}}
\label{app:window}
\begin{proof}[Proof of Theorem~\ref{thm:window}]
\emph{Preservation of local blocks.}
The first $k$ tokens have law $P_k$. For $k\ge1$, appending one token
to a window with law $P_k$ gives $P_{k+1}$, and dropping the oldest
token restores $P_k$. Thus the window chain starts in stationarity
and every consecutive block of length at most $k+1$ has its data law.
For $k=0$ the one-token marginals still agree.
Each log-loss term depends only on such a block, so replacing the data
expectation by the generation expectation leaves its mean unchanged.
The entropy chain rule gives \eqref{eq:window-ce}. To see strictness,
for $1\le j<n$,
\[
 n(L_{n,j-1}-L_{n,j})
   =(n-j)I_P(X_1;X_{j+1}\mid X_{2:j}).
\]
Here the conditioning set is empty at $j=1$.
The conditional covariance of the two endpoints is the posterior
variance of $\Theta$, which is positive for every finite intervening
block. The conditional mutual information is consequently positive.

\emph{Overlap and excess loss.}
For $S\sim\mathrm{Binomial}(k,p)$, symmetry gives
$\tau_k=2\Pr(S>k/2)+\Pr(S=k/2)$.
Successive masses to the right of the midpoint have ratio at most
$\omega=p/\bar p$.
Stirling's bounds on the first mass at or above $k/2$ give the stated
order of $\tau_k$ for either parity. Shifting that mass by a fixed
integer preserves its order as $k\to\infty$.

Write $I_j=I_P(\Theta;X_{1:j})$, so $H_j=jh_2(p)+I_j$ and
$0\le I_j\le1$, with $h_2$ binary entropy in bits. For the random
posterior weight $\eta$ under $P_k$,
\[
 \Delta_k=H_{k+1}-H_k-h_2(p)
 =\mathbb E_{P_k}\big[h_2(p+2\delta\eta)-h_2(p)\big]
 \asymp_p \tau_k .
\]
Indeed, the bracket is comparable to $\min(\eta,1-\eta)$ by strict
concavity and its nonzero endpoint derivatives. The latter minimum
has expectation $\tau_k/2$. Equation~\eqref{eq:window-ce} gives
$D_{n,k}=(n-k)\Delta_k-(I_n-I_k)$. Thus
$D_{n,k}\le n\Delta_k\le D_{n,k}+1+\sup_j j\Delta_j$.
The supremum is finite, giving $1+D_{n,k}\asymp_p 1+n\tau_k$.

\emph{A lower bound from short lags.}
For $k\ge1$, couple the generator to the data by sharing the first $k$
tokens and a fresh independent uniform draw at each later step. The
two processes threshold that draw at $g_k$ and $\Theta$, respectively.
Until their first mismatch the generator evaluates $g_k$ on the data
window. There, the expected mismatch probability per step is
$\mathbb E|\Theta-g_k|=4\delta\,\mathbb E_{P_k}[\eta(1-\eta)]
\le 2\delta\tau_k$. A union bound on the data path thus bounds the
probability of any mismatch in a prefix of length $\ell$, giving
\begin{equation}
 \|P_\ell-Q_{\ell,k}\|_{\mathrm{TV}}\le 2\delta(\ell-k)_+\tau_k,
 \label{eq:window-tv}
\end{equation}
where we use full history if $k>\ell$.
The stationary lag covariance $\gamma_t=\operatorname{Cov}_Q(X_1,X_{1+t})$
is at least $\delta^2/2$ for $1\le t\le\min(n-1,\delta/(4\tau_k))$.
Indeed, the data covariance is $\delta^2$, the means agree, and
\eqref{eq:window-tv} bounds the difference in the probability of two ones.

Every $\gamma_t$ is nonnegative. To see this, generate the whole
sequence from independent uniforms. At step $i$ a one is emitted
when the new uniform falls below $g_{k_i}(s)$. Since this threshold
increases with the marker count $s$, each bit is a coordinatewise
nonincreasing function of the uniforms.
Two such functions have nonnegative covariance by conditioning on
one coordinate and inducting on the others. The one-coordinate case
follows by taking the expectation of the product of their differences
at two independent draws. In
\[
  \operatorname{Var}_Q(M_n)
   =\frac{1}{4n}+\frac{2}{n^2}\sum_{t=1}^{n-1}(n-t)\gamma_t,
\]
retaining the diagonal and lags up to $b_*=\min(n/2,\delta/(4\tau_k))$
gives at least $\delta^2(1+\lfloor b_*\rfloor)/(2n)$, of order
$(1+n\tau_k)^{-1}$ up to factors depending only on $p$.

\emph{A uniform coupling of overlapping windows.}
For the upper bound, drive all possible initial $k$-bit windows
by the same sequence of fresh independent uniforms $U_i$. We show
that with probability at least $c_p k\tau_k$ all chains have
identical states after $3k$ steps. The factor $k$ accounts for the
number of opportunities to synchronize in a block.

Set $Y_i=\mathbf{1}\{U_i\le p\}$, a lower bound on every emitted bit.
Fix an integer $J=J(p)$ large enough for the two failure bounds
below to sum to less than $1/2$ and for $\bar p-2\delta\omega^J\ge b$,
where $b=1/2+3\delta/4$. Put $a=\lceil k/2\rceil+J$.
Then take $k$ large enough that
$a/k\le1/2+\delta/8$. For $k\le t<2k$ let $A_t$ be the event that
the $k$ baseline bits $Y_i$ ending at $t$ contain exactly $a$ ones.
Then $\Pr(A_t)\asymp_p\tau_k$. Conditional on $A_t$ those ones are
uniformly arranged. Let $D_j$ count the ones among the first $j$
of these bits. Let $F_j$ count the next $j$ uniforms after $t$ that
are at most $b$.

For all $1\le j\le k$ require
\[
 D_j\le (1/2+\delta/4)j+J/4,\qquad
 F_j\ge (1/2+\delta/2)j-J/4.
\]
The conditional failure probability is at most
$2\sum_{j\ge1}\exp[-2(\delta j/8+J/4)^2/j]$, which tends to zero
as $J$ grows. We used the one-sided bound $\exp(-2x^2/j)$
for deviations of size $x$ in a count of $j$ draws with or without
replacement. To verify it, expose the draws in order and take the
martingale of conditional expected final counts. Each increment
has conditional range of length at most one, since a success in
a draw without replacement only reduces the expected remaining count.
The conditional log moment generating function of a centered increment
is at most $\lambda^2/8$, as its second derivative is a tilted
variance bounded by $1/4$. Iteration and optimization of the
exponential bound give the claim.

For $0\le j<k$ additionally require
\[
 U_{t+j+1}\notin[\bar p-2\delta\omega^{J+\delta j/2},\bar p].
\]
The extra failure probability is at most
$2\delta\omega^J/(1-\omega^{\delta/2})$. Both bounds tend to zero with
$J$ independently of $k$, justifying our choice.
Under these conditions, after $j$ further steps each chain has at least
\[
 a-D_j+F_j\ \ge\ k/2+J/2+\delta j/4
\]
ones, where $D_0=F_0=0$. To prove this by induction, retain the
$a-D_j$ baseline ones still in the window. For a count $s$ at least
as large as the displayed bound, $0\le\bar p-g_k(s)\le
2\delta\omega^{2s-k}\le 2\delta\omega^{J+\delta j/2}$. Every chain's
next probability therefore lies in the excluded interval. All chains
emit the same next bit, which
dominates $\mathbf{1}\{U_{t+j+1}\le b\}$, establishing the bound at
$j+1$. After $k$ common bits the states agree.

Let $B_t$ be $A_t$ intersected with these success conditions. For
$1\le j<k$, conditional on $A_t$, the event $A_{t+j}$ requires $D_j$
to equal the number of incoming baseline ones. Their means are at
least $j/2$ and exactly $pj$, respectively. Splitting at
$(1/2-\delta/2)j$ and using the preceding deviation bound gives
\[
 \Pr(A_{t+j}\mid A_t)\le2\exp(-\delta^2 j/2).
\]
For $Z=\sum_{t=k}^{2k-1}\mathbf{1}_{B_t}$ we therefore have
$\mathbb E Z\ge c_1 k\tau_k$ and $\mathbb E Z^2\le c_2 k\tau_k$
for positive constants depending only on $p$,
using $B_t\cap B_{t+j}\subseteq A_t\cap A_{t+j}$ and summing the
geometric bound. Cauchy--Schwarz gives
$\Pr(Z>0)\ge(\mathbb E Z)^2/\mathbb E Z^2\ge(c_1^2/c_2)k\tau_k$.
All these events use only uniforms within the $3k$ steps.
For the finitely many smaller positive $k$, forcing $k$ successive
uniforms below $p$ suffices, after reducing $c_p$.

\emph{From coupling to dispersion.}
Start with a window of law $P_k$ and call its last bit $X_1$.
By stationarity, the window ending at $X_k$ also has law $P_k$.
The subsequent transition is $g_k$, so this construction realizes
$Q_{n,k}$. Repeating the coupling in disjoint blocks bounds
the probability of unequal states after $t$ updates by
$\alpha_t=(1-c_p k\tau_k)^{\lfloor t/(3k)\rfloor}$, with
\[
 \sum_{t\ge0}\sqrt{\alpha_t}
 =\frac{3k}{1-\sqrt{1-c_p k\tau_k}}\le\frac{6}{c_p\tau_k} .
\]
In particular a bounded product of centered bits beginning at least
$t$ updates in the future has conditional expectation, given the
past, within $2\alpha_t$ of its unconditional expectation. Couple the
current state to an independent stationary state using the same future
uniforms to see this. For $k=0$ take $\alpha_0=1$ and $\alpha_t=0$
for $t>0$, with variance exactly $1/(4n)$.
Thus $|\gamma_t|\le 2\alpha_t$ and the preceding variance sum,
together with the trivial bound $1/4$, proves \eqref{eq:window-var}.

Finally put $W_i=X_i-1/2$. For $i_1\le i_2\le i_3\le i_4$, separating the
first factor or the last factor from the other three gives
\[
 |\mathbb E_Q[W_{i_1}W_{i_2}W_{i_3}W_{i_4}]|
 \le 2\min\{\alpha_{i_2-i_1},\alpha_{i_4-i_3}\}
 \le 2\sqrt{\alpha_{i_2-i_1}\alpha_{i_4-i_3}} .
\]
Zero gaps use the trivial bound. Summing over the two outer gaps
and at most $n^2$ choices of $i_2,i_3$ gives
$\mathbb E_Q(M_n-1/2)^4\le c_3(n\tau_k)^{-2}$ for some $c_3=c_3(p)$.
Boundedness improves the right-hand side to order
$(1+n\tau_k)^{-2}$. For $W=M_n-1/2$, H\"older's inequality gives
\[
 \frac{(\mathbb E_Q W^2)^{3/2}}{(\mathbb E_Q W^4)^{1/2}}
 \le\mathbb E_Q |W|\le(\mathbb E_Q W^2)^{1/2}.
\]
Using \eqref{eq:window-var} proves \eqref{eq:window-abs}.
\end{proof}

\begin{proof}[Proof of Corollary~\ref{cor:window}]
If $n\tau_k\to0$, use \eqref{eq:window-tv}. If $n\tau_k\to\infty$,
the event $|M_n-1/2|<\delta/2$ has probability tending to one
under $Q_{n,k}$ by \eqref{eq:window-var} and to zero under $P_n$
by the conditional law of large numbers. The proposed $k$ satisfies
$n\tau_k\to\infty$ while $D_{n,k}/n\le\Delta_k\to0$.
\end{proof}
\begin{figure}[htbp]
\centering\includegraphics[width=.89\linewidth]{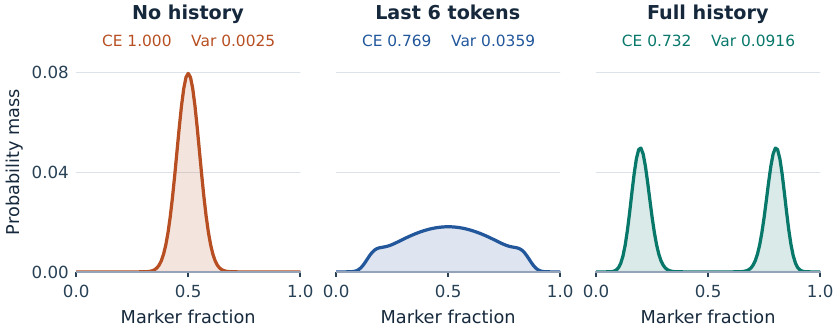}
\caption{The complete frequency distributions with no initial
prompt, computed by propagating the joint law of suffix and count
for $n=100$, $p=.2$.}
\label{fig:coins}
\end{figure}
\label{app:budget}
\paragraph{What can a fixed rollout budget discover?}
Concentration makes a high marker frequency hard to sample. Reward a
rollout if $M_n\ge 1/2+\delta/2$. Let $S_b$ denote at least one success
in $b$ independent draws from the same policy and empty prompt.
Flipping all bits preserves the law, so the upper tail is half the
two-sided tail. By a union bound and Chebyshev's inequality,
\[
 \Pr_{Q_{n,k}^{\otimes b}}(S_b)
 \le \frac{2b}{\delta^2}\operatorname{Var}_{Q_{n,k}}(M_n)
 \le \frac{C_p b}{1+n\tau_k}.
\]
For fixed $b$ this vanishes in the concentrating regime. With full
history each rollout succeeds with probability tending to $1/2$
by the conditional law of large numbers, so the batch succeeds with
probability tending to $1-2^{-b}$. The probability of seeing both
reward values tends to $1-2^{1-b}$ under full history and to zero
under concentration.

\section{Proof of Theorem~\ref{th:warm}}
\label{app:warm}
Only the last $k$ prompt bits matter for the predictor. They have
law $P_k$ regardless of $h\ge k$, so each window stays stationary.
This gives both entropy claims by the local block argument in
Appendix~\ref{app:window}. For $k=0$ all new bits are fair and
independent. We first prove the variance formula in terms of
$\tau=\tau_k$, taking $k\ge1$.

\paragraph{One draw with $L$ steps left.}
At a stationary window, force a one and a zero at the next position.
Let $G_L$ be one plus the difference in expected counts over the next
$L$ positions, in that order. Only the last $k-1$ preceding bits
enter $G_L$. Common uniforms keep the two branches ordered, hence
$G_L\ge1$ is nondecreasing in $L$. If $v=g_k(s)(1-g_k(s))$ for the
original window count $s$, then $p\bar p\le v\le 1/4$.
Stationarity and \eqref{eq:innovation} give
\begin{equation}
 n^2 W_{n,k}=\sum_{L=0}^{n-1}\mathbb E[vG_L^2].
 \label{eq:warm-sum}
\end{equation}

\paragraph{Upper bound.}
We claim
\begin{equation}
 \mathbb E G_L^2\asymp_p 1+\tau\min(L,\tau^{-1})^2 .
 \label{eq:bit-gain}
\end{equation}
For a length $m$ continuation, couple to the true mixture conditional
on the same prompt using common uniforms and the latent rate.
Averaged over prompts, a mismatch costs at most $2\delta m\tau$
in probability by the argument for \eqref{eq:window-tv}. Predict the
continuation frequency from the last $k$ prompt bits by $g_k$.
Its squared risk on the mixture is
$p\bar p/m+4\delta^2 E[\eta_k(1-\eta_k)]\le p\bar p/m+2\delta^2\tau$.
The squared error is bounded by one. The best predictor given the
prompt thus has risk $W_{m,k}\le C_p(1/m+m\tau)$ under generation.
For $m\tau\ge1$, pooling over prompts instead gives an upper bound
$C_p/(m\tau)$ by Theorem~\ref{thm:window}. Indeed the new bits
start in stationarity, giving the same law as generation without a
prompt using window $\min(k,m)$. If $k>m$, $m\tau_k$ is bounded by
a constant depending only on $p$, and boundedness suffices.
Using $m=2L$ in \eqref{eq:warm-sum} and retaining the last $L$
terms of the sum proves the upper bound for $L\ge1$.
The case $L=0$ is immediate.

\paragraph{A suffix where a single draw matters.}
Here is a matching lower bound. For all sufficiently large $k$, with
probability at least $c_p\tau$ over the preceding $k-1$ bits,
\begin{equation}
 G_L-1\ge c_p\min(L,\tau^{-1})\qquad(L\ge1).
 \label{eq:suffix-pivot}
\end{equation}
Require $a=\lfloor k/2\rfloor$ ones among those bits. Its probability
is comparable to $\tau$ by the midpoint estimates in
Appendix~\ref{app:window}. Given this event, the ordering is uniform.
Fix a large integer $J$ depending only on $p$. For every $j\le k-1$
require the count $D_j$ of the oldest $j$ of these bits to satisfy
\[
 |D_j-j/2|\le J/8+\delta j/8 .
\]
The conditional mean differs from $j/2$ by at most $1/2$.
The same sampling bound as in Appendix~\ref{app:window}, summed over
$j$, shows that at least half the orderings qualify for $J$ large.

Fix any such ordering. Immediately after the forced draw the two
counts are $a+1$ and $a$. Require the next $J$ uniforms to belong
to $(g_k(a),g_k(a+1))$. This has probability at least a strictly
positive constant depending only on $p$, since the gap depends
only on $p$ and parity. The higher chain then emits $J$ ones and
the lower $J$ zeros, by induction on the counts.

Use the subsequent independent uniforms to form two reference
sequences with thresholds $\bar p$ and $p$. Let $B_t^+,B_t^-$ count
their first $t$ successes. For $t<k$ impose
\[
 |B_t^+-\bar p t|,\ |B_t^--pt|\le J/8+\delta t/8 .
\]
The failure probability tends to zero with $J$ uniformly in $k$.
Consider the hypothetical windows assuming agreement with these
sequences for $t$ steps after the forced run. When $j=J+t\le k-1$,
the window counts are
$a+1+J-D_j+B_t^+$ and $a-D_j+B_t^-$.
Their distances above and below $k/2$ are both at least
$(1/4-\delta/8)J+3\delta t/4$.
When $J+t\ge k$ but $t<k$, the other $k-t$ bits are all ones or all
zeros, respectively. Both margins are at least
$(k-t)/2+7\delta t/8-J/8$. For $k$ large enough these bounds
exceed $c(J+\delta t)$ with $c>0$.

Consequently the probability of a first mismatch at a step $t+1$
with these margins is at most $4\delta\omega^{2c(J+\delta t)}$.
For $t\ge k$ the hypothetical windows consist entirely of the
reference bits. At each such step the sum of the expected threshold
errors is at most $4\delta\tau$, by
$\sum_x\mu_p^k(x)\mu_{\bar p}^k(x)/(\mu_p^k(x)+\mu_{\bar p}^k(x))
\le\tau$. These bounds are on the hypothetical paths. We never
condition their laws on previous agreement.

Choose $J$ large and $c_0>0$ small. Conditional only on the fixed
ordering and the forced run, the probability of any failure up to
$\lfloor c_0/\tau\rfloor$ subsequent steps is then at most $\delta$.
At every such step the expected difference of the two bits is at
least $2\delta-\delta=\delta$, since a failure costs at most one.
Outside the forced run event monotonicity still gives a nonnegative
difference. Including the $J$ divergent draws proves
\eqref{eq:suffix-pivot}. This proves the lower bound of
\eqref{eq:bit-gain}, with $G_L\ge1$ covering the finitely many small $k$.

\paragraph{Summing and translating to loss.}
In \eqref{eq:warm-sum} the upper bound follows by using $G_n$.
For $n\ge2$ a constant fraction of the terms have $L\ge n/2$,
which gives the lower bound. Thus
$W_{n,k}\asymp_p 1/n+\tau\min(n,\tau^{-1})^2/n$.
The formula includes $n=1$ and also $k=0$ by direct computation.
Moreover,
\[
 D^h_{n,k}=n\Delta_k-\sum_{j=h}^{h+n-1}\Delta_j,\qquad
 \sum_{j=h}^\infty\Delta_j\le C_p\tau_h\le C_p\tau_k .
\]
Here $\Delta_j$ is defined in Appendix~\ref{app:window} and the
tail bound follows from the exponential estimate for $\tau_j$.
Hence $D^h_{n,k}\asymp_p n\tau_k$ for $n$ sufficiently large
depending only on $p$. Bounded lengths are covered by the $1/n$
term. Finally the nearest integer to
$(\ln n-\frac12\ln\ln n)/C$ is feasible for all large $n$ under the
stated prompt-length condition. It gives $n\tau_k\asymp_p1$, so
every maximizer must do so as well. The overlap estimate gives the
claimed location. The argument allows ties.

\paragraph{Beyond the peak.}
The source risk given the entire prompt is
$W_P=p\bar p/n+4\delta^2 E[\eta_h(1-\eta_h)]\asymp_p 1/n+\tau_h$,
by comparison with the smaller posterior mass. The comparison for $\tau_k\asymp n^{-\alpha}$ with
$\alpha>1$ is detailed below. Both $W_P$ and
$W_{n,k}$ are minima over the same class of squared prediction
losses from the prompt with predictions in $[0,1]$. Their difference
in absolute value is bounded by the joint coupling error
$2\delta n\tau_k$. Since $W_P\ge p\bar p/n$, the relative error
vanishes when $n^2\tau_k\to0$.

\paragraph{Numerical check.}
For each window $w$, propagate the mean and variance of its future
count backwards by conditioning on the next bit. The conditional
variance is the average of the two branch variances plus $vG_L^2$.
Average under $P_k$ and divide by $n^2$. An independent computation
uses the pooled second moment minus the variance of the conditional
mean. In 68 settings ($p=.2$, $h=16$, $k=0,\ldots,16$ and
$n=32,128,512,2048$) the two agree to $10^{-12}$.
The maximizing windows on that grid are $6,10,14,16$, respectively.
The last is at the endpoint of the available range.

\paragraph{How much memory recovers the source variance?}
There is a second scale beyond the peak. Suppose
$Ck=\alpha\ln n-\tfrac12\ln\ln n+O(1)$ for a fixed $\alpha>1$
and $h\ge k$. Then $\tau_k\asymp n^{-\alpha}$, and
Theorem~\ref{th:warm} gives
\[
 D^h_{n,k}\asymp n^{1-\alpha},\qquad
 W_{n,k}\asymp n^{-1}+n^{1-\alpha}.
\]
The true source has within-prompt variance of order $1/n$.
For $1<\alpha<2$ the conditional KL tends to zero, yet the ratio
of generated to true variance diverges. The source order returns at
$\alpha=2$, and the ratio tends to one for $\alpha>2$.
A rare change of style can dominate fluctuations around a
well-established style long after the two laws are close in total
variation.

\section{From prediction errors to continuation variance}
\label{app:robust}
We first prove Theorem~\ref{th:uniform-window}, then give error
constructions at the crossover and exhibit decoder weights that
satisfy the uniform guarantee. The two ways of controlling error
address different questions. Average teacher CE gives a finite
interval for a particular variance. Uniform accuracy ensures
the correct order for all horizons simultaneously.

\subsection{Proof of Theorem~\ref{th:uniform-window}}
\begin{proof}
Constants below may depend on $p,A_0$. Write $\tau=\tau_k$ and
$T_z(x)=xe^z/(1-x+xe^z)$. The count rules $g_\pm=T_{\pm\varepsilon}\circ g$
are increasing. Common uniform draws from the same window therefore
bracket the learned bits between their outputs at every step.
The maps $T_z$ for $|z|\le A_0$ have uniformly bounded derivatives.
We first take $k$ sufficiently large.

\paragraph{Escape and synchronization.}
We establish two estimates, uniform over starting windows.
First, chains governed by $q$ can be coupled from all windows
with expected synchronization time at most $C/\tau$.
Second, let $M_l$ be the next $l$ bits' frequency. For each fixed
$B<\infty$ and $C_0 k\le l\le B/\tau$,
\begin{equation}
 \min\{\Pr(M_l\ge1/2+\delta/4),\Pr(M_l\le1/2-\delta/4)\}
 \ge c_B\min(1,l\tau),
 \label{eq:uniform-escape}
\end{equation}
where $C_0$ depends only on $p$. The constant $c_B>0$ may depend
also on $B$.

Use uniforms $U_i$ and put $r=T_{-\varepsilon}(p)$, $s=T_{-\varepsilon}(\bar p)$,
$t=T_{\varepsilon}(\bar p)$. All chains dominate $\mathbf1\{U_i\le r\}$.
In a block of $2k$ uniforms, look for a window of these baseline
bits with exactly $a=\lceil k/2\rceil+J$ ones, with $J$ a large
fixed integer. Require that the oldest $j$ bits contain at most
$(1/2+\delta/4)j+J/4$ ones for every $j\le k$. The first qualifying
end time is a stopping time. Its occurrence in the block has
probability at least $c_J k\tau$. Indeed, the mass at $a$ is of
order $\tau$, since the binomial log likelihood ratio against rate
$p$ is bounded in absolute value by $k\varepsilon$. Conditional on this count,
the ordering is uniform and the departure condition holds with
probability at least $1/2$ by the bound in Appendix~\ref{app:window}.
For a shift $1\le j<k$, conditional on the first count being $a$,
the departing and arriving counts have means $aj/k\ge j/2$ and
$rj\le pj$. The probability of another count $a$ is at most
$2\exp(-\delta^2 j/2)$ by the same concentration bound.
Thus among the $k$ windows ending at positions $k,\ldots,2k-1$
the number of qualifying ends has mean at least $c_J k\tau$ and
second moment at most $C_J k\tau$. Cauchy--Schwarz gives the claim.

Restart uniform numbering after a hit. Let $Y_i=\mathbf1\{U_i\le s\}$.
For $j\le k$ require $\sum_{i\le j}Y_i\ge(1/2+\delta/2)j-J/4$.
The failure probability is bounded by a quantity tending to zero
as $J\to\infty$, since $s\ge1/2+3\delta/4$ for large $k$.
After $j<k$ steps in which the chain dominates $Y$, its count
is at least $k/2+J/2+\delta j/4$, by the departure condition.
Consequently its prediction is in
$[s-a_j,t]$ with $a_j=C\omega^{J+\delta j/2}$.
Excluding $U_{j+1}\in[s-a_j,t]$ for $0\le j<k$ ensures by induction
that every chain emits exactly $Y_1,\ldots,Y_k$.
These exclusions alone hold with probability bounded below by a
constant independent of large $J,k$: each interval has length at
most $1/2$, and the sum of lengths is at most
$k(t-s)+\sum_j a_j\le A_0/2+C$. Choose $J$ so the arrival failure
costs less than half this probability. A $3k$ block now synchronizes
all starting windows with probability at least $c k\tau$.
Disjoint blocks prove the claimed expected time bound.

For \eqref{eq:uniform-escape}, use a separate threshold $J=J_B$,
which can be chosen after fixing the synchronization constant.
Search for a hit using disjoint $2k$
blocks in the first $\alpha l$ steps with $\alpha=\delta/4$.
For $C_0$ large the probability is at least $c_J'\min(1,l\tau)$.
After the first hit, we need only dominate the $Y_i$.
In the first $k$ steps the exclusions shorten to $[s-a_j,s]$,
so the total failure cost including arrivals can be made arbitrarily
small by increasing $J$. At steps $i>k$ dominance continues if
we avoid the events
\[
 F_i=\{g_-(Y_{i-k}+\cdots+Y_{i-1})<U_i\le s\}.
\]
Each has probability at most $\xi=C\tau$ independently of $J$.
Indeed the law of the $k$ reference bits is dominated by $e^{A_0}$
times the high-rate product law, under which
$\mathbb E[\bar p-g]\le2\delta\tau$. Conditional on avoidance of
all earlier $F_j$, the probability of $F_i$ is at most $2\xi$.
To see this inductively, events through $i-k-1$ are independent
of $F_i$, and conditioning further on avoidance of the last $k$
events costs a factor at most $(1-2\xi)^{-k}\le2$.
Hence avoidance through step $l$ has probability at least
$(1-2\xi)^l\ge c_B'>0$. Choose $J$ so the initial failure cost is
below $c_B'/4$. Over the remaining at least $(1-\alpha)l$ steps
the mean of $Y_i$ is at least $1/2+\delta/2$ except with probability
exponentially small in $l$. Subtracting both failure bounds gives
the upper-tail claim since $(1-\alpha)(1/2+\delta/2)>1/2+\delta/4$.
Reflection gives the lower-tail claim, also for nonsymmetric $q$,
by applying the argument to $1-q(1-w)$ with bitwise complementation.

\paragraph{Long continuations.}
The expected synchronization time bounds the range of expected
future counts across all initial states by $C/\tau$ at every
horizon. It also gives $W_q\le C'/(n\tau)$: at lag $j$ and fixed
prompt, the covariance in absolute value is at most the probability
that the simultaneous coupling has not synchronized in $j-1$ steps,
by conditioning on the prefix through the earlier bit. Sum over lags.

For the lower bound choose $L=\lceil A/\tau\rceil$ with
$A>4C/\delta$ and $A\ge1$. Reveal successive disjoint blocks of
$L$ bits. At the start of each full block, \eqref{eq:uniform-escape}
with $B=A+1$ gives positive constant probabilities of high and low
block counts separated by at least $L\delta/2$. The expected count
after the block can offset this gap by at most $C/\tau$.
The conditional expectation of the total count upon revealing
the block therefore has conditional variance at least $cL^2$.
The increments of these successive conditional expectations are
orthogonal, so $n^2W_q\ge c\lfloor n/L\rfloor L^2$ for $n\ge L$.
For $C_0 k\le n<L$, \eqref{eq:uniform-escape} applied to the entire
continuation gives $W_q\ge c\min(1,n\tau)$. Indeed at least one
of its two tails lies at distance $\delta/4$ or more from the
conditional mean. This proves the required lower bound whenever
$n^2\tau$ exceeds a fixed positive constant, since then $n\gg k$.

\paragraph{Short continuations.}
We show uniformly in $n$ that
\begin{equation}
 \left|W_q-p\bar p/n\right|
 \le C\big(1/(n\sqrt{k})+n\tau\big).
 \label{eq:short-clip}
\end{equation}
Classify the initial window as low at count $\le k/2$ and high
otherwise. For the low class clip every prediction for the entire
continuation to $[T_{-\varepsilon}(p),T_{\varepsilon}(p)]$, and for the high class clip
instead to $[T_{-\varepsilon}(\bar p),T_{\varepsilon}(\bar p)]$.

The clipped and original paths under common uniforms differ with
probability at most $Cn\tau$, averaged over the initial windows.
To prove this for the low class, use the upper bracketing chain.
Its stationary mass per word is the optimal mass multiplied by
$\exp(\varepsilon s)[1-g(s)+\exp(\varepsilon)g(s)]$ at count $s$, then normalized.
Indeed for any count rule $q_s$, per-word weights satisfying
$w_{s+1}(1-q_{s+1})=w_s q_s$ are stationary: incoming mass for
a word ending in one is $w_{s-1}q_{s-1}+w_s q_s=w_s$, and the
zero case is analogous. The displayed multiplier solves this
recurrence after the shift. Its ratio between any two words is at
most $e^{A_0}$, so at every time the upper chain from $P_k$ is
dominated by $e^{2A_0}P_k$. Crossing from low to high requires visiting
count $\lfloor k/2\rfloor$, of probability $O(\tau)$ per step.
While the upper count $s$ is low, the conditional probability of
the first clipping mismatch is bounded by
$T_{\varepsilon}(g(s))-T_{\varepsilon}(p)\le C(g(s)-p)$.
Under $P_k$ the expectation of $(g(s)-p)\mathbf1_{\{s\le k/2\}}$
is at most $\delta\tau$. A union bound proves the assertion.
The high case uses the lower bracketing chain with the same
midpoint estimate. Since squared losses for predicting the frequency
from the prompt with predictions in $[0,1]$ are bounded by one, the
optimal risks for the original and clipped laws differ by at most
$Cn\tau$.

Fix a prompt for the clipped process. Its predictions lie in an
interval of length at most $\varepsilon/2$ about the initial side's rate.
Two paths from any states with this same clipping interval
synchronize in a $k$-step block with probability at least
$(1-\varepsilon/2)^k\ge c>0$ by avoiding the interval.
Thus the conditional variance of the sum of the $n$ successive
conditional means is at most $Cnk\varepsilon^2$. Indeed the absolute
covariance of these means at lag $j\ge1$ is at most
$\varepsilon^2(1-c)^{\lfloor(j-1)/k\rfloor}$ by the preceding coupling.
The variance of the sum of the orthogonal one-step residuals
is $n(p\bar p+O(\varepsilon))$. Cauchy--Schwarz bounds the absolute cross
term by $Cn\sqrt{k}\varepsilon$. Dividing by $n^2$, averaging over prompts
and using the clipping error gives \eqref{eq:short-clip}.
This supplies the upper bound when $n\tau\le1$ and the missing
lower bound when $n^2\tau$ is sufficiently small. It also proves
the asserted relative limit.

Finally for any bounded positive $k$ both bit probabilities are
uniformly bounded below by a positive constant. Forcing $k$
common zeros gives bounded expected synchronization time.
In the block argument choose a fixed length larger than twice this
bound and use all-zero and all-one blocks. Shorter horizons use
the same two events directly. This gives $W_q\asymp 1/n$, as
required for bounded $k$. At $k=0$ the rule is a fixed Bernoulli
probability bounded away from the endpoints.
\end{proof}

\paragraph{Entropy on learned paths.}
Under Theorem~\ref{th:uniform-window}, for prompts drawn from $P_h$
with $h\ge k\ge1$, the mean next-token entropy on generated prefixes
at every deterministic step is
\[
 h_2(p)+O_{p,A_0}(k^{-1/2}).
\]
The same bound holds for the expected average over any fixed
contiguous interval of generation. On data prefixes, test CE is
$h_2(p)+O_{p,A_0}(\tau_k+\varepsilon^2)$, since the excess at fixed suffix
is at most $\varepsilon^2/(8\ln 2)$ by the logit curvature bound, and
$H_{k+1}-H_k-h_2(p)\asymp_p\tau_k$ by Appendix~\ref{app:window}.

To prove the entropy claim, first generate a block of $k$ bits
from any starting window with the optimal rule. At each position
independently select a fair bit with probability $2p$. Otherwise
use a fresh uniform with threshold $(g(s)-p)/(1-2p)$. Condition
on the selected positions and the other uniforms. As a function
of the $m$ selected bits, the total count increases strictly
when any one of them is changed from zero to one. Indeed subsequent
outputs can only increase under the common uniforms.
For each fixed count the corresponding subsets of the $m$ positions
thus form an antichain. A chain formed by adding positions in
uniformly random order visits at most one such subset and visits
any specific subset of size $j$ with probability $1/\binom mj$.
Hence the conditional probability of the count is at most
$2^{-m}\binom m{\lfloor m/2\rfloor}\le C/\sqrt{m+1}$.
Averaging over $m\sim\mathrm{Binomial}(k,2p)$ gives $O_p(k^{-1/2})$
by binomial concentration.

Each realized bit's log probability changes by at most $\varepsilon$ at a
fixed suffix. Thus a learned block of $k$ draws from the same
initial state is dominated by $e^{k\varepsilon}\le e^{A_0}$ times the optimal
block law. This bounds the largest count probability in any window
of $k$ generated bits. For earlier steps compare just the draws
since the prompt, using the same likelihood bound and stationarity
of $P_k$ under the optimal rule. Its largest count mass is also
$O_p(k^{-1/2})$ by the block argument. Finally
\[
 |h_2(q(w))-h_2(p)|\le C_{p,A_0}
 \big(\varepsilon+\omega^{|2s-k|}\big),\qquad s=|w|,
\]
by the posterior formula and probabilities bounded away from zero
and one. The geometric term sums to a constant over possible counts.
This establishes the uniform bound on expected entropy.

\subsection{Why the error scales matter}
\paragraph{How accurate must a learned window be?}
Let $g(s)=g_k(s)$ be the CE minimizer and $q(w)$ any fixed prediction
rule on the ordered $k$-bit window $w$, with $s=|w|$ ones. Its excess
test CE in bits per token is
\[
 e=\mathbb E_{w\sim P_k}\operatorname{kl}_2(g(|w|)\Vert q(w)),
\]
where $\operatorname{kl}_2$ denotes binary KL. Write $W_*$ and $W_q$
for the within-prompt frequency variances of the two generators.
Use the same distribution $P_h$ of prompts, $h\ge k$.
By \eqref{eq:kl-certificate} we have
$|W_q-W_*|\le\sqrt{ne\ln 2}/2$ by Pinsker, and
\[
 W_q\ge \tfrac12\,2^{-(2ne+h_2(2W_*))/(2W_*)}.
\]
For $0<a\le n\tau_k\le b<\infty$, Theorem~\ref{th:warm} therefore
gives $W_q\ge c\exp(-Cne)$, with positive constants depending only on
$p,a,b$. A bounded total excess loss suffices to keep the variance
bounded away from zero at this scale. If $\sup_{k\le h}ne_k=o(1)$, with $e_k$ the error at window $k$,
and the grid includes the crossover of Theorem~\ref{th:warm}, every
maximizer of the learned curve also satisfies $n\tau_k\asymp_p1$.
This last conclusion uses the uniform upper bound away from the
crossover as well as the lower bound at it.

\paragraph{Sharpness of the loss scale.}
Take odd $k=2m+1$ tending to infinity with $a\le n\tau_k\le b$.
Change the probabilities only at $s=m,m+1$, to $\epsilon$ and
$1-\epsilon$ respectively, where $0<\epsilon<p/2$.
Then
\[
 e\asymp_p \tau_k\ln(1/\epsilon),\qquad
 W_q\le C_{p,b}\big(n^{-1}+\epsilon\big).
\]
The loss estimate follows from the order-$\tau_k$ midpoint mass
and the original probabilities in $[p,1-p]$.
For any count rule $q_s\in(0,1)$ a stationary law on windows gives
each individual word with $s$ ones weight $w_s$ satisfying
\[
 w_{s+1}(1-q_{s+1})=w_s q_s\quad(0\le s<k).
\]
For a word ending in one, its incoming mass is
$w_{s-1}q_{s-1}+w_sq_s=w_s$. The calculation for zero is the same.
The optimal stationary law is $P_k$. For our two changes it suffices
to multiply its individual word weights at counts $m,m+1$ by
$(1-g(m))/(1-\epsilon)$ and renormalize. Thus this stationary law
and $P_k$ have bounded density ratios in both directions, uniformly
in $k,\epsilon$. Since the initial window has law $P_k$, every later
window is also dominated by a constant times $P_k$.

Classify a window as low at $s\le m$ and high otherwise, and write
$r(s)=p$ or $1-p$ accordingly. To switch sides the chain must emit
the unlikely bit at a midpoint, so the probability of any switch is
at most $C_p n\tau_k\epsilon$. Also
$\mathbb E_{P_k}(g-r)^2\le C_p\tau_k$, since the smaller posterior
mass has expectation $\tau_k/2$. Including the changes at the
midpoints gives the same bound for $q$. Predict the frequency by
the initial side's rate. Its mean squared error is bounded, up to a
constant, by the sum of the variance of the mean sampling residual
($\le1/(4n)$ by orthogonality), the mean squared deviation of $q$
from its current side's rate (by Jensen), and the probability of a
switch. This proves the bound on $W_q$.

For any diverging budget $M_n$ on $ne$, set
$\epsilon=\exp[-c\min(M_n,\ln n)]$. Taking $c>0$ small enough
meets the budget eventually and gives $W_q\to0$.
This also gives $e\to0$. For $1\ll M_n\le\ln n$ the exponential order of
the lower bound is sharp up to constants in the exponent.

\paragraph{A broad perturbation with vanishing logit error.}
The phenomenon also occurs with all probabilities bounded away from
zero and one. Write $\ell_s=\ln(g(s)/(1-g(s)))$, $\rho=(1-p)/p$,
and $\sigma(t)=1/(1+\exp(-t))$. Again take $k=2m+1$ odd with
$a\le n\tau_k\le b$. On the low side use
\[
 q_s=\sigma(\ell_s-u_s),\qquad
 0\le u_s\le d\le1,\qquad
 u_s=0\ \text{unless } m-L<s\le m,
\]
and reflect by $q_{k-s}=1-q_s$.
Put $A=\sum_{s\le m}u_s$. Then
\[
 e\le C_p d^2\tau_k\rho^L,\qquad
 W_q\le C_{p,b}\big(n^{-1}+\tau_k\rho^L+e^{-A}\big)
\]
whenever $\tau_k\rho^L=o(1)$. Here $e^{-A}$ denotes $\exp(-A)$.
In fact $P_k$ assigns the two bands combined mass at most
$C_p\tau_k\rho^L$. Moving one count from the midpoint towards zero
increases the binomial mass under either source by at most $\rho$.
CE in nats as a function of the logit has second derivative at most
$1/4$ and zero first derivative at the optimum. This proves the
first bound.

For the stationary law before renormalizing, multiply the per-word
weight under $P_k$ on the low side by
\[
 \exp\left(-\sum_{i<s}u_i\right)\frac{1-g(s)}{1-q_s},
\]
and reflect on the high side. The adjacent-weight identity above
verifies this formula. The multiplier is at most one, equals one
outside the bands and is at most $\exp(1-A)$ at the two midpoints.
Separate the initial mass in the bands, charging its entire
probability to the risk. The remaining subprobability law is dominated
by the unnormalized stationary law and remains so after every
transition. Consequently the probability of a switch in this part
is at most $C_p n\tau_k\exp(-A)$. The mean squared discrepancy
between $q$ and the current side's rate is at most
$C_p(\tau_k+\tau_k\rho^L)$ in this part. The same initial-side
risk bound proves the claim.

For any diverging allowance $M_n$ for $ne$, choose
$L=\lfloor\min\{\sqrt{k},\ln M_n/(2\ln\rho)\}\rfloor$ and
$d=L^{-1/2}$. A fixed smooth bump of height one supported in
$(0,1)$, multiplied by $d$ and evaluated at $(m-s)/L$, gives
$A\asymp dL\to\infty$, $ne\le M_n$ eventually, $e\to0$ and
$W_q\to0$. Even the largest logit error tends to zero.

For a uniform logit error budget $d_k$ satisfying $kd_k\to\infty$,
take $L=\lfloor c k\rfloor$, where
$0<c<\min\{1/2,-\ln(2\sqrt{p(1-p)})/\ln\rho\}$, and use a constant
$u_s=\min(d_k,k^{-1/2})$ throughout the low band. This gives
$W_q\to0$ and vanishing logit error within budget. The band can
also be smoothed as above. The band construction need not be
monotone in count at the outer edge. For a monotone rule use
$u_s=d=\min(d_k,k^{-1/2})$ on the entire low side and reflect.
This also has $e\le d^2/(8\ln2)$. Fix $t\in(p,1/2)$.
The initial probability of $\min(s,k-s)>tk$ is exponentially small
by binomial concentration. On the remaining words the initial
law is dominated by $p^{-1}\exp(tkd)$ times the unnormalized
stationary law given by the same multiplier formula. A switch
on this part consequently has probability at most
$C_p n\tau_k\exp(-(m-tk)d)=o(1)$. For any step its contribution to
the squared deviation from the current side's rate is at most
$C_p(d^2+\tau_k\exp(tkd))=o(1)$, using $|q-g|\le d/4$ everywhere
and applying domination only to $(g-r)^2$. This proves $W_q\to0$
for a monotone count rule under every such budget.

\subsection{Can the decoder express the optimal suffix predictor?}
\label{app:representation}

Write $\ell=\ln((1-p)/p)$. On a suffix of length $k$ containing
$s$ ones, let $t=2s-k$. The optimal logit in natural units is
\[
 z(t)=\ln\frac{1+\exp((t+1)\ell)}{\exp(\ell)+\exp(t\ell)} .
\]

\begin{proposition}[Uniform approximation across window lengths]
\label{prop:representation}
For $K\ge1$ and $0<\epsilon\le1$, put
$J=\min\{K,\lceil 1+\ln(2/\epsilon)/\ell\rceil\}$.
The two-block pre-normalized decoder with one attention head per
block, learned positions, biased GELU feedforward layers of hidden
width $2d$, final layer normalization and untied bias-free linear
readout admits a single set of weights with logit error at most
$\epsilon$ on every suffix of every length $0\le k\le K$ when
$d\ge4$ and $2d\ge J+1$. Weight magnitudes at most
$C_p K\epsilon^{-5/2}$ suffice at fixed normalization stabilizer.
\end{proposition}

\begin{proof}
With inner product $\langle x,y\rangle=x^\top y/d$, choose three
orthonormal mean-zero vectors $e,f,g$ with bounded entries, e.g.,
normalized real Fourier modes. Use embeddings $-e,e,f$ for zero,
one and the beginning token. Set positional embeddings to zero
and layer-normalization gains and offsets to one and zero.
All residuals have mean zero, so each normalization is
$L(x)=x/\sqrt{\langle x,x\rangle+\xi}$ with stabilizer $\xi>0$.

Set the first queries and keys to zero, values to the normalized
inputs and the output projection to $A\sqrt{1+\xi}$ times the
identity. After this uniform attention the last residual and its
normalized coordinate are
\[
 y=x_{\rm last}+\frac{A}{k+1}(te+f),\qquad
 x=\langle e,L(y)\rangle=u(t)+O(K/A),\qquad
 u(t)=t/\sqrt{1+t^2}.
\]
Indeed, $x=0$ at $k=0$. Otherwise the last embedding shifts $t$
by $\pm(k+1)/A$ before normalization and the stabilizer adds
$\xi(k+1)^2/A^2$ under the square root. Take $A\ge K+1$.

Linearly interpolate the values $z(j)$ at $u(j)$ for integers
$-J\le j\le J$, extending by constants on both sides.
The resulting function is the sum of a constant and shifted hinges
$(x-u(j))_+$ weighted by slope changes. The sum of the absolute
slope changes is bounded independently of $K,J$. Indeed,
$0\le\ell-z(j)\le e^{-(j-1)\ell}$ for $j\ge0$ and
$u(j+1)-u(j)\ge (1+(j+1)^2)^{-3/2}$. These bounds give summable
absolute slopes, using odd symmetry for negative $j$. The error
from the constant extension on integer inputs is at most
$\epsilon/2$ when $J<K$ and zero otherwise.

Split the interpolant as $w_1+w_2$, assigning the constant and
negative-index knots to $w_1$. Both functions are uniformly
bounded and Lipschitz on $[-2,2]$ with constants depending on $p$.
Write $\tilde w_j$ for the versions replacing each hinge $(a)_+$
by $\operatorname{GELU}(Sa)/S$. This changes each function by
$O_p(1/S)$ uniformly, since
$\sup_a|\operatorname{GELU}(a)-(a)_+|\le 1/\sqrt{2\pi}$ by the
Gaussian tail bound. All order bounds here are deterministic.

Use $J+1$ hidden units in the first block to add
\[
 T\big[f+\alpha\{\tilde x e+\tilde w_1(x)g\}\big],
 \qquad \tilde x=\operatorname{GELU}(S(x+2))/S-2 .
\]
This costs $J$ units for the hinges and one for the shifted
identity, with the constant terms supplied by the output bias.
For $|x|\le1$ we have $\tilde x=x+O(1/S)$. Call the resulting
residual $y_1$. Disable attention in the second block. Its feedforward
layer uses the other $J+1$ knots and adds
$T\alpha\tilde w_2(x')g$, where $x'=\langle e,L(y_1)\rangle/\alpha$.
Read the final normalized residual along $g/\alpha$.

To bound the error, $\|y\|\le A+1$. After dividing by $T$,
the normalization denominator at the second feedforward input
is $1+O_p(\alpha^2+A/T)$ by orthogonality, including the
$\xi/T^2$ stabilizer term. Thus
$x'=x+O_p(1/S+\alpha^2+A/(\alpha T))$.
For sufficiently small error this lies in $[-2,2]$,
and the final denominator obeys the same bound. The resulting logit
differs from $(w_1+w_2)(u(t))$ by at most a constant times
\[
 K/A+1/S+\alpha^2+A/(\alpha T).
\]
Choose $\alpha$ a sufficiently small multiple of $\sqrt\epsilon$
and $A,S,T$ sufficiently large multiples of $K/\epsilon$,
$1/\epsilon$, and $A/(\alpha\epsilon)$, respectively.
The error is then at most $\epsilon/2$ in addition to the extension
error. The input weights in the feedforward layers scale at most
as $S/\alpha$, output weights as $T\alpha/S$ and output biases
as $T$. This proves both claims.
\end{proof}

In particular, $\epsilon=K^{-2}$ requires only
$O_p(1+\ln K)$ width and $O_p(K^6)$ weight magnitudes by this
construction. The excess CE per token is at most
$\epsilon^2/(8\ln 2)$ bits by the curvature bound $1/4$ on
logistic loss in nats. These are sufficient bounds under unrestricted
weights. They do not describe the weights found by training.

\paragraph{Finite check.}
We used $K=14$, $J=\min(K,2d-1)$, $\xi=10^{-5}$,
$A=2^{34},T=2^{92},S=2^{36},\alpha=2^{-18}$.
Across all 32,767 suffixes including the empty one, the largest
absolute logit error at width four was below $1.86\times10^{-6}$
for $p=.1$ and $2.29\times10^{-4}$ for $p=.2$.
It was below $2\times10^{-9}$ for both sources at widths eight
and 32. The two-block model on CPU in double precision and a
separate array calculation agreed to within $2\times10^{-10}$.

Taking $K=\lceil\ln n/C\rceil$ and $h\ge K$, the construction with
$\epsilon=K^{-2}$ gives $(k+1)\epsilon\le2$ for every $k\le K$.
Theorem~\ref{th:uniform-window} therefore applies with one constant
to the entire curve. A window in the crossover has order-one
variance and every maximizing window has $n\tau_k\asymp_p1$.
This gives the stated sufficient width. A learned positional table
may still allocate $(K+1)d$ entries. The construction sets them to
zero, and neither the width nor the weight bound is a necessity claim.

\subsection{Two noise levels and one prompt distribution}
\label{app:noise}

Fix $0<p<q<1/2$. Prompts of length $h\ge k$ and test documents
always come from the source with parameter $p$. For
$r\in\{p,q\}$, let $g_{r,k}$ denote the optimal predictor for
parameter $r$, write $\delta_r=1/2-r$, and abbreviate the overlap
at that parameter to $t_r=\tau_k(r)$. Allow any fixed rule on
ordered $k$-bit suffixes whose logits differ from those of
$g_{r,k}$ by at most $A_0/(k+1)$. Write $W_r$ for the expected
within-prompt variance of the next $n$ bits' frequency and $V_r$
for its variance pooling over prompts.

\paragraph{Proof of Theorem~\ref{th:length}.}
For all sufficiently large $k$, the $q$ rule has higher test CE
and higher mean free entropy at every length. It has $V_q<V_p$
for every $n\ge2$. Yet for constants $0<c<C$ depending only on
$p,q,A_0$,
\begin{equation}
 W_q>W_p\quad(n<cN_*),\qquad
 W_q<W_p\quad(n>CN_*),\qquad
 N_*=(t_p t_q)^{-1/2}.
 \label{eq:noise-reversal}
\end{equation}
Thus the transition lies at the geometric mean of the two
memory scales up to constant factors. Equivalently
$\ln N_*=\tfrac12[C(p)+C(q)]k+\tfrac12\ln k+O(1)$, with
$C(r)=-\ln(2\sqrt{r(1-r)})$. This brackets all sign changes
without requiring a unique crossing.

\begin{proof}
We extend the short-continuation argument in the proof of
Theorem~\ref{th:uniform-window} to the common prompt law.
Conditional on the low style, the last $k$ prompt bits are
independent with rate $p$. Clip the $r$ rule throughout the
continuation to the interval with endpoints $T_{\pm\varepsilon}(r)$
defined in that proof, with $\varepsilon=A_0/(k+1)$. In the
high style clip about $1-r$.

In the low style, independent bits of rate
$u=T_\varepsilon(r)\ge p$ dominate both the initial suffix and
the clipped continuation coordinatewise under common uniforms.
At a first disagreement between the original and clipped paths,
their preceding windows still agree. At count $s$ the threshold
gap is at most $C(g_{r,k}(s)-r)$, increasing as a bound in $s$.
Thus the probability of a first disagreement at any given step
is bounded by
\[
 C\mathbb E_{\mu_u^k}[g_{r,k}-r]
 \le Ce^{k\varepsilon}\mathbb E_{\mu_r^k}[g_{r,k}-r]
 \le C' t_r .
\]
The first inequality compares product densities and the second
uses the posterior formula. No conditioning on earlier agreement
is needed. Reflection handles the high style. The total failure
probability through step $n$ is $O(nt_r)$.

Given prompt and style, the clipped variance is
$r(1-r)/n+O(1/(n\sqrt k))$ by the martingale and clipped coupling
estimate following \eqref{eq:short-clip}. The conditional mean
differs from the selected rate by $O(1/k)$. Given the prompt alone,
uncertainty about the clipping style adds at most $O(\tau_h(p))$
to the mean conditional variance by the posterior bound in
Appendix~\ref{app:warm}. This is $O(t_r)$ since discarding bits
and adding independent flips takes the length-$h$ style experiment
at $p$ to the length-$k$ experiment at $r$. Both variances are
minimum squared risks for a bounded target, with and without
the prompt. The coupling therefore gives
\begin{align}
 W_r&=r(1-r)/n+O(1/(n\sqrt k)+nt_r),\nonumber\\
 V_r&=\delta_r^2+r(1-r)/n+O(k^{-1/2}+nt_r).
 \label{eq:noise-short}
\end{align}
The escape and synchronization arguments in the proof of
Theorem~\ref{th:uniform-window} are uniform in the initial suffix.
Together with \eqref{eq:noise-short} they imply
\[
 W_r\asymp \frac1n+\frac{nt_r}{(1+nt_r)^2},
 \qquad V_r\le C/(nt_r).
\]
The same lag covariance bound applies to a random initial state
since it controls the range of future means over all states.

For a sharper lower bound, take two independent continuations at
one prompt, clipping their coupled copies using the same latent
style from the prompt law. The original draws use independent
uniforms and do not use the style. Write $D$ for the difference
of clipped counts divided by $\sqrt{2n}$. Its martingale residual
part has bounded fourth moment by the bounded-increment martingale tail
inequality. Its predictable part has second moment $O(1/k)$ by
the same clipped covariance bound, since the two conditional
means cancel given the prompt and style. On either coupling
failing, the lost contribution to $\mathbb E D^2$ is at most
$O(\sqrt{nt_r}+1/k)$ by Cauchy--Schwarz. Hence
\[
 nW_r\ge r(1-r)-O(k^{-1/2}+\sqrt{nt_r}).
\]

Now $t_q/t_p\to\infty$. For any fixed $D_0$, if $n^2t_q\le D_0$,
this lower bound gives $nW_q\ge q(1-q)-o(1)$ while
\eqref{eq:noise-short} gives $nW_p=p(1-p)+o(1)$.
For $n^2t_q>D_0$ and $nt_q\le1$,
$W_p/W_q\le C'(1/D_0+t_p/t_q)$, so choose $D_0$ large. When
$nt_q\ge1\ge nt_p$ we have
$W_p/W_q\asymp t_q+n^2t_p t_q$. For $nt_p\ge1$ the ratio is of
order $t_q/t_p$. This proves \eqref{eq:noise-reversal}.

For the pooled comparison, bounded $n\ge2$ give a limiting gap
$(1-1/n)(\delta_p^2-\delta_q^2)>0$ by \eqref{eq:noise-short}.
For large $n$ the frequency is an average of conditional means
in $[q-O(1/k),1-q+O(1/k)]$ plus a martingale average of second
moment at most $1/(4n)$. Hence
$\sqrt{V_q}\le\delta_q+O(1/k)+1/(2\sqrt n)$.
When $nt_p$ is sufficiently small, \eqref{eq:noise-short}
gives the comparison. Otherwise $V_p\ge W_p\gtrsim 1/(nt_p)$
and $V_q\le C/(nt_q)$ suffice.

Finally, on low-style test prefixes
$\mathbb E[g_{r,k}-r]=O(t_r)$ by domination by independent
rate-$r$ bits, and similarly on high-style prefixes. Test CE
therefore tends to $h_2(p)+\operatorname{kl}_2(p\Vert r)$.
For the first $k$ draws the clipping argument bounds the free
entropy error relative to $h_2(r)$ by $O(1/k+kt_r)$, using the
same bound on the one-step clipping gap. For later draws the
full-block entropy argument in Appendix~\ref{app:robust}
applies from every initial window, giving $O(k^{-1/2})$. This
establishes both strict comparisons.
\end{proof}

When $n/N_*\to\infty$ and $nt_p\to0$, all four effects occur
together. Along with higher test CE, higher free entropy and
lower within-prompt variance, the $q$ rule has
$\limsup\mathbb E|M-1/2|\le\delta_q$ by the predictable mean
bound, whereas the $p$ rule gives the larger limit $\delta_p$
by the short coupling. If the $q$ rule is symmetric under bit
complementation, as the exact predictor is, then
$\mathbb E|M-1/2|\to0$ since $\mathbb E M=1/2$ and $V_q\to0$.

\paragraph{Vanishing loss and entropy gaps.}
Fix $p$ and take the exact rules with $q=p+u_k$, where
$u_k>0$, $u_k$ tends to zero and $ku_k$ tends to infinity.
Use $n=\lceil1/t_p\rceil$. Write $E$ for the CE gap in bits per
token, $D$ for the free entropy gap, both in the order $q$ minus $p$,
and $a=p(1-p)$. Then
\begin{align}
 E&\sim \frac{u_k^2}{2a\ln 2},\qquad
 D\sim u_k\log_2\frac{1-p}{p},\nonumber\\
 \ln(W_p/W_q)&\sim\frac{1-2p}{2a}\,k u_k
 \sim \frac{1-2p}{2a}\,k\sqrt{2a\ln 2\,E}.
 \label{eq:vanishing-gaps}
\end{align}
In particular $W_p$ stays bounded below while $W_q$ and
$\mathbb E_q|M-1/2|$ tend to zero.

Here are details on uniformity. The teacher CE error relative to
$h_2(p)+\operatorname{kl}_2(p\Vert r)$ is $O(t_r)$ by the same
domination and bounded derivatives. Couple the first $k$ bits to
independent rate-$r$ draws given the low style, or rate $1-r$ given
the high style, then run $g_{r,k}$ on the reference path. Its
window now has the stationary law at $r$. The probability of a
disagreement by time $k$ is $O(kt_r)$ by the clipping argument,
and common randomness keeps the paths together after that on
agreement. On the first $k$ positions the expected entropy differs
from $h_2(r)$ by $O(kt_r)$ by clipping. At all later positions the
same bound follows from stationarity on the reference path and
the coupling. These errors are exponentially small in $k$.

The overlap estimates and the upper and lower bounds on $W_r$ are
uniform for $r$ in a compact subinterval of $(0,1/2)$. In the
synchronization and escape proof the drift is bounded below, the
geometric ratio is bounded below one, the two bit probabilities are
bounded away from zero, and both fixed count offsets can be chosen
using these bounds. Stirling's inequalities for the middle count
and the geometric bounds on the remaining tail are uniform there
as well. Thus
$\ln(t_q/t_p)=k[C(p)-C(q)]+O(1)\sim k u_k(1-2p)/(2a)$.
It follows that $nt_q\to\infty$,
$W_q\asymp t_p/t_q$ and $W_p\asymp1$. The pooled bound and
complement symmetry give the absolute deviation claim.
Expanding the binary KL and entropy yields \eqref{eq:vanishing-gaps}.
The maximum absolute logit discrepancy of these two rules is also of order $u_k$.
For a fixed count $s$, the derivative of the posterior style
probability in $r$ is bounded in absolute value by
$C|2s-k|\omega_r^{|2s-k|}$ with $\omega_r=r/(1-r)$.
Hence $\partial_r g_{r,k}(s)$ is uniformly bounded and
$\partial_r g_{r,k}(0)\to1$. The logit map has bounded derivative
on the resulting probability range.

\section{Binary decoders with one or more attributes}
\label{app:network-tests}

\paragraph{Training and context policy.}
We recorded the design and exact population predictions locally
before training. For each seed 141001--141012 we drew independent
documents of 15 bits. Each has a fair style bit and independent
flips of probability $p=.1$ or $.2$. The same uniforms are used for
both rates. Each width sees the same examples within a seed and
rate. The input is the beginning token followed by 14 bits.
Position $k$ predicts bit $k+1$ for $k=0,\ldots,14$, with mean
binary CE over all 15 positions and 128 independent documents
per update. The maximum test window is 14. We always supply
a beginning token followed by exactly the raw suffix, recomputing
positions and hidden states. The model has no other recurrent state.

Each decoder has the architecture of
Proposition~\ref{prop:representation}, with causal softmax
attention and residual connections. The token embeddings are
standard normal at initialization, the position embeddings
independent centered normals with standard deviation $.08$.
Linear weights and biases use the default uniform initialization
with half-width the inverse square root of the input dimension.
Normalization starts with unit gain and zero shift, with stabilizer
$10^{-5}$. Widths $4,8,32$ give 428, 1,368 and 17,760 parameters.
We ran 2,048 FP32 AdamW updates with $(\beta_1,\beta_2)=(.9,.98)$,
weight decay $.01$, stabilizer $10^{-8}$ and learning rate
$.003\min(1,(i+1)/64)[.55+.45\cos(\pi i/2048)]$ at step $i$
starting at zero. We retained every network at initialization and
after 128, 512 and 2,048 updates.

\paragraph{Numerical calculation.}
We extract all conditional logits using causal prefix outputs.
For short prefixes that occur in several enumeration batches, the
last copy is retained. A separate evaluation with only the requested
suffix supplied differs by at most $1.44\times10^{-5}$ in logits.
The following recursion is exact for the saved probabilities up to
floating-point arithmetic. It assumes no stationarity of the
learned suffix law. Given window $w$ and $q=q(w)$, let $w_b$ append
bit $b$ and discard the oldest, using the empty state when $k=0$.
Start the conditional count mean $m$, variance $v$ and expected
entropy sum $u$ at zero. Update simultaneously for each longer
continuation,
\begin{align*}
 D(w)&=1+m(w_1)-m(w_0),\\
 m'(w)&=m(w_0)+q D(w),\\
 v'(w)&=(1-q)v(w_0)+qv(w_1)+q(1-q)D(w)^2,\\
 u'(w)&=h_2(q)+(1-q)u(w_0)+qu(w_1).
\end{align*}
Averaging $v/n^2$ and $u/n$ under $P_k$ gives the within-prompt
variance and free entropy. Adding the variance of $m/n$ gives
pooled variance. An independent calculation propagating state masses
and count moments forward agrees within $10^{-12}$ for all 17,280
combinations of seed, width, step, source, window and length.
These repeated evaluations are not independent replicates.

\paragraph{Planned comparisons.}
Let $k_0(p,n)$ be the smallest maximizer of the optimal recursion
on the integer grid. For each rate and width we tested two
conjunctions at the final update. First, the variance at $k_0$
must exceed the values at both endpoints at all four lengths.
Second, the window predicted for 16 must beat the window predicted
for 128 when generating 16 bits, with the ordering reversed when
generating 128. Each component uses a one-sided Student test on
12 paired seed differences. We took the maximum $p$-value within
each conjunction and applied Holm across all 12 conjunctions.
The largest adjusted value was $3.0\times10^{-13}$. Every component
difference is positive in all 12 seeds. As a sensitivity check using
only the signs, all 12 conjunctions pass with adjusted value
$12/2^{12}=.00293$. The smallest mean endpoint margin is
$.0131$ with pointwise 95\% interval $[.0124,.0139]$ at
$p=.2,d=32,n=128$ versus $k=14$.

\begin{center}\small
\begin{tabular}{rrccrrrr}
\toprule
$p$ & $d$ & Predicted & Measured & Exact & Certified & MAE & CE excess\\
\midrule
.1&4 &2,3,4,5&2,3,4,5&48&43&.000819&.000150\\
.1&8 &2,3,4,5&2,3,4,5&48&46&.000524&.000086\\
.1&32&2,3,4,5&2,3,4,5&48&44&.000582&.000100\\
.2&4 &4,6,7,10&4,6,8,10&38&20&.000583&.000229\\
.2&8 &4,6,7,10&4,6,7,10&41&24&.000412&.000109\\
.2&32&4,6,7,10&4,6,7,10&39&26&.000544&.000124\\
\bottomrule
\end{tabular}
\end{center}
Measured windows maximize the seed-mean curves for
$n=16,32,64,128$. The Exact column counts matches to individual maximizers
out of 48. The Certified column counts cases where the lower endpoint of
the interval for $W_q(k_0)$ from \eqref{eq:kl-certificate} exceeds
both endpoint windows' upper bounds. We invert the inequality by
bisection on $[0,1/4]$, using only the optimal recursion and
the learned teacher CE errors. The last two columns average the
absolute difference from the optimal variance and the excess CE
in bits over the entire grid, respectively.

For $p=.2$ the top two oracle windows can differ by as little as
$.000018$ in variance. For the one mismatch of seed-mean maximizers,
choosing the forecast window 7 instead of 8 costs $.000052$.
Across 24 mean curves the average variance lost by choosing the
forecast is $.0000022$. Always using the best fixed window under
the oracle, 3 at $p=.1$ and 6 at $p=.2$, costs $.00934$.
Allowing a different best constant for each rate and width chosen
after seeing the trained curves costs $.00917$. The mean loss on
individual curves from using $k_0$ is $.000019$. The number of
individual curves beating both endpoints at $k_0$ rises from
67 at initialization to 271, 287 and 288 at the three updates
(out of 288 each time).

\paragraph{Effect of order and asymmetry.}
Average the learned logits over suffixes with a common count $s$
to obtain $z_s$. Put $q_E(s)=\sigma(z_s)$ and
$q_C(s)=\sigma((z_s-z_{k-s})/2)$. The teacher excess CE separates as
\[
 e=E_{P_k}\big[
 \operatorname{kl}_2(g\Vert q_C)
 +\operatorname{kl}_2(q_C\Vert q_E)
 +\operatorname{kl}_2(q_E\Vert q)\big].
\]
Indeed the cross term for projecting onto count logits vanishes
because $g-q_E$ depends only on the count, whereas the removed
logit difference has zero mean given it. For the other projection
$g-q_C$ is odd under complementation and the removed logit is even.
Averaged over rates, seeds and windows at the last step, the order
term in bits per token is $.000066,.000025,.000017$ at widths
4, 8 and 32. The respective totals are $.000190,.000097,.000112$.
Recomputing continuation laws with each projection leaves all 24
seed-mean maximizing windows unchanged.

At the final checkpoint, 16 of 24 seed-mean free entropy curves
decrease at every integer window. The endpoint comparison in
Section~\ref{sec:learned} requires only the three specified windows.

\subsection{Predicting the effect of width at fixed context}
\label{app:width-pred}

\paragraph{Origin of the test.}
The earlier 72-network study suggested a sharper test than changing
the context at one width. We held each pair of widths 4 and 32 at
the window chosen for 128 bits and evaluated the same networks on
shorter continuations. At update 128 the mean gap in $W$ at lengths
16 and 128 was $+.0101,-.0284$ at $p=.1,k=5$ and $+.0023,-.0110$
at $p=.2,k=10$. This comparison was exploratory.
We also tried freezing the Jacobian or updating it every 32 steps,
using the gradient variance at the optimal rule. Both missed the sign
at $p=.2,n=16$. We used these pilots to choose a smaller interval
and a variance estimate that accounts for the current residual.

\paragraph{Forecast calculation.}
Linearization of neural networks has been studied for gradient
descent \cite{lee}, adaptive optimizers \cite{yang} and language
model fine-tuning \cite{malladilm}. Here we approximate the
finite-width predictor over a binary prefix tree. Noisy labels from
one document can affect many gradient coordinates and positions.
We retain the within-document dependence in a separate variance
calculation for each coordinate. For another effect of batch size
see \cite{malladi}.

For each width, we draw 24 initial models with seeds 152001--152024.
At an anchor $\theta_a$ compute every logit $f_a(u)$ and its full
parameter Jacobian $J_a(u)$ for $|u|\le14$. The beginning token is
always present. This uses the initialization and later parameters
of the deterministic approximation alone. With $P(u)$ the
prefix probability under $p=.15$ and $\pi_u=g_{p,|u|}(|u|_1)$
where $|u|_1$ counts ones, use the affine logits to compute
\[
 f(u)=f_a(u)+J_a(u)(\theta-\theta_a),\qquad
 \mu=\frac1{15}\sum_{|u|\le14}P(u)J_a(u)^\top
          [\sigma(f(u))-\pi_u].
\]
The sum is the exact population gradient in nats of this affine
model. In the AdamW recursion use $\mu$ in the first moment and
$\mu^{\odot2}+\nu_a$ in the second. Here $\nu_a$ is the coordinatewise
variance of the minibatch gradient at the anchor, computed using
the full tree in Appendix~\ref{app:adam0}. Use the same decay,
bias correction and learning rates as in the training run.
The initial forecast keeps the first anchor. The updated forecast
recomputes it every 16 steps, retaining both optimizer moments.
Report affine logits at the end of each segment before any refresh.
At 128 steps the latter calculation uses eight Jacobians per
initialization. Each covers 32,767 prefixes, so the computation can
exceed the cost of training. It does not reuse any fitted model or
generated path. The formula approximates the expectation of an
adaptive update by a ratio of moments and ignores uncertainty in
the evolving parameters. Appendix~\ref{app:adam0} controls the
first approximation at initialization.

\paragraph{Independent evaluation.}
We locked the design locally, recorded both forecasts and then
trained on 48 new seeds 153001--153048, sharing documents across
the two widths within each seed. The first 128 steps follow the
same schedule as in Appendix~\ref{app:network-tests}, without
rescaling the cosine period. All pairs were retained. Prompts are
drawn from $P_{14}$, and each expectation is computed by summation.
We select the primary window $k=7$ by maximizing the population
optimum's $W$ over windows 0 through 14 at $n=128$.
The primary lengths are 8 and 128. Define $A=\mathbb E|M-1/2|$,
where $M$ excludes the prompt, and $V$ as frequency variance pooled
over prompts. We computed $A$ by propagating the joint law of
suffix and accumulated count. A separate implementation verified
the aggregate results using forward moments for $W,H,V$ and a
backward count polynomial for $A$.

\begin{center}\small
\begin{tabular}{llrrrr}
\toprule
Length & Gap & Initial & Updated & Measured & Paired 95\% interval\\
\midrule
Both & CE & .09042 & .04594 & .01422 & $[.00728,.02115]$\\
8 & $H$ & .17153 & .10264 & .05975 & $[.04259,.07690]$\\
  & $W$ & .01838 & .01189 & .00672 & $[.00407,.00936]$\\
  & $V$ & $-.04852$ & $-.02634$ & $-.01477$ & $[-.01921,-.01033]$\\
  & $A$ & $-.08520$ & $-.04716$ & $-.02536$ & $[-.03304,-.01768]$\\
128 & $H$ & .17526 & .10519 & .06358 & $[.04502,.08215]$\\
    & $W$ & $-.03239$ & $-.02295$ & $-.01132$ & $[-.01515,-.00750]$\\
    & $V$ & $-.03853$ & $-.03884$ & $-.02129$ & $[-.02768,-.01491]$\\
    & $A$ & $-.08899$ & $-.07190$ & $-.04464$ & $[-.05742,-.03187]$\\
\bottomrule
\end{tabular}
\end{center}

Every difference is width four minus width 32. $H$ denotes free
entropy in bits per token. The CE gap is identical across lengths
because the data law is stationary. For the joint directional test
we take the maximum one-sided paired Student $p$-value across
the nine rows. All nine directions must pass. Repeating this
intersection test using signs gives $p=.0000309$, with at least
38 of 48 pairs in the predicted direction in every row.
Intervals in the table are pointwise. We bootstrap whole pairs
20,000 times for the first positive-to-nonpositive crossing of
the mean $W$ gap, interpolating consecutive lengths from 1 to 256.
Every resample has a crossing. The interval quantifies evaluation
seed uncertainty, leaving the saved forecast fixed.

\paragraph{Performance across lengths and training times.}
We also evaluated windows $3,5,7,9,11$ at steps $32,64,96,128$
and lengths $8,16,32,64,128,256$. Each of the 20 measured curves
has one sign change on the full grid of 256 lengths. The mean
absolute crossing errors are $19.59$ tokens with the initial
Jacobian and $6.42$ with updates. At step 128 the updated forecasts
are $7.7,17.3,35.3,68.2,117.1$ versus measured values
$8.1,19.4,40.0,78.7,149.2$. The last case accounts for the
largest error. Results below average over 120 dependent cells,
with each of 20 CE gaps repeated at all lengths.

\begin{center}\small
\begin{tabular}{lrrrrr}
\toprule
 & Correct $W$ signs & MAE $W$ & MAE $V$ & MAE CE & MAE $H$\\
\midrule
Zero gap & 0 & .01726 & .04550 & .10368 & .17294\\
Initial Jacobian & 99 & .01130 & .01300 & .04413 & .04082\\
Updated at 128 for all times & 100 & .01152 & .02193 & .07734 & .09835\\
Updated every 16 steps & 113 & .00570 & .01086 & .03110 & .03796\\
\bottomrule
\end{tabular}
\end{center}

Both numerical methods get all directions for $V$, CE and $H$.
An infinitesimal increase in noise from the ideal rule, evaluated
by differentiating the continuation recursion with the prompt law
fixed, gives 86 correct $W$ signs. A zero forecast abstains.
On the 20 comparisons at 128 updates and lengths 16 through
128, carrying over the earlier mean gap at each length gives
13 correct signs and error $.00797$. The updated calculation gives
19 and $.00551$. Zero has smaller error $.00460$ on this subset.

\paragraph{Which term changes sign?}
After evaluation we decomposed the saved predictions and measurements
as in Section~\ref{sec:measure}. For signs $2X_i-1$ the frequency
variance satisfies $4nW=1-S+(n-1)C$. Starting from the vector of
one-step conditional sign means, repeated application of the suffix
transition operator gives each later sign mean given the prompt.
Averaging their squares yields $S$, and the identity gives $C$.
At seven bits of context after 128 updates, the observed terms
$-\Delta S,(n-1)\Delta C$ are $+.083,+.132$ for $n=8$ and
$+.043,-5.841$ for $n=128$. The difference in covariance changes
sign while the local contribution stays positive.
Across 240 individual width settings the updated approximation
has mean absolute errors $.02294$ for $S$ and $.01237$ for $C$,
versus $.05643$ and $.03266$ using the initial Jacobian.
For the 120 width differences the updated errors are $.03863$ and
$.02246$, with 109 and 116 directions correct, respectively.

\paragraph{Does the change in width resemble added noise?}
In a second retrospective check, let $b_s$ be the vector of
width-four next-bit probabilities minus those at width 32 for seed
$s$ after 128 updates. Project it onto
$\partial_p g_{p,k}$ in the binary CE curvature metric
$\|x\|^2=\sum_{|u|=k}P(u)x_u^2/[\pi_u(1-\pi_u)]$.
At $k=7$ the coefficient is positive in 42 of 48 pairs.
The squared norm of the projection of the mean difference is
$68.1\%$ of the squared norm of that mean. Summing the projected
and original squared norms over pairs before taking the ratio gives
$45.0\%$. The mean-vector fraction ranges from $5.4\%$ at $k=3$
to $74.0\%$ at $k=11$. This comparison concerns the direction of
teacher errors. It neither verifies the maximum error condition
of Theorem~\ref{th:length} nor measures variance explained on generated
answers.

\subsection{The initial response to a learning-rate schedule}
\label{app:adam0}

Fix the initialization $\theta_0$ of the binary Transformer and multiply
all $T$ learning rates by the same scalar $\alpha$. Batches are
independent draws from the training law. For a single coordinate let
$g_j$ be the gradient of batch $j$ at $\theta_0$, including the
derivatives through both attention and feedforward blocks. At step $s$
write
\[
 a_j=\frac{(1-\beta_1)\beta_1^{s-j}}{1-\beta_1^s},\qquad
 b_j=\frac{(1-\beta_2)\beta_2^{s-j}}{1-\beta_2^s}
 \quad (1\le j\le s).
\]
All expectations below condition on $\theta_0$. For decay $w$ and
stabilizer $\epsilon>0$ the exact expected velocity is, coordinatewise,
\begin{equation}
 v_T=\left.\frac{d}{d\alpha}E\theta_T(\alpha)\right|_0
 =-\sum_{s=1}^T\eta_{s-1}(w\theta_0+R_s),\qquad
 R_s=E\frac{\sum_j a_jg_j}{\sqrt{\sum_j b_jg_j^2}+\epsilon}.
 \label{eq:adam0}
\end{equation}
Indeed every update has an explicit factor $\alpha$. Its remaining
factor is continuous at zero, where every gradient is evaluated at the
same weights. Finite document support and finite $T$ allow termwise
differentiation. A deterministic population gradient would instead
give $Eg/(|Eg|+\epsilon)$ at every step.

\begin{proposition}[Minibatch correction at initialization]
\label{prop:adam0}
Put $r^2=Eg^2$. If $r=0$ then $R_s=0$. Otherwise write
$X=g/r$, $Y=X^2-1$, $\lambda=\epsilon/r$,
$B_i=\sum_j b_j^i$, $A_i=\sum_j a_j b_j^i$ and
$\kappa^2=\sum_j a_j^2/b_j$. Define
\begin{align*}
 R^{(0)}&=\frac{EX}{1+\lambda}=\frac{Eg}{\sqrt{Eg^2}+\epsilon},\\
 R^{(1)}_s&=R^{(0)}-\frac{A_1 E[XY]}{2(1+\lambda)^2},\\
 R^{(2)}_s&=R^{(1)}_s+
 \frac{3+\lambda}{8(1+\lambda)^3}
 \left[(EX)B_2 E[Y^2]+A_2\operatorname{Cov}(X,Y^2)\right].
\end{align*}
For $Z=\sum_j b_jY_j$ the following bounds hold at every step,
including the first,
\[
 |R_s-R^{(i)}_s|\le
 \frac{\kappa}{(1+\lambda)^2} E|Z|^{i+1},
 \qquad i=1,2 .
\]
Here $EZ^2=B_2 EY^2$ and
$E|Z|^3\le\sqrt{EZ^2\,EZ^4}$, with
$EZ^4=B_4 EY^4+3(B_2^2-B_4)(EY^2)^2$.
\end{proposition}

\begin{proof}
Set $m=\sum_j a_j X_j$ and $t=\sqrt{1+Z}$.
Cauchy--Schwarz gives $|m|\le\kappa t$. An exact expansion is
\[
 \frac1{t+\lambda}=\frac1{1+\lambda}-
 \frac{Z}{2(1+\lambda)^2}+\frac{Z^2D(t)}{2(1+\lambda)^2},
 \qquad D(t)=\frac{1+2/(t+\lambda)}{(1+t)^2}.
\]
We have $tD(t)\le(t+2)/(1+t)^2\le2$. Also
\[
 D(t)-D(1)=\frac{1-t}{(1+t)^2}
 \left[(t+3)D(1)+\frac{2}{(t+\lambda)(1+\lambda)}\right].
\]
As $D(1)\le1$, this gives
$t|D(t)-D(1)|\le |Z|(t+2)/(1+t)^2\le2|Z|$.
Multiply the expansion by $m$ and take expectations, first omitting
the $D$ term and then retaining $D(1)$. Independence and $EY=0$
give $E[mZ]=A_1 E[XY]$ and
$E[mZ^2]=(EX)B_2 EY^2+A_2\operatorname{Cov}(X,Y^2)$.
The same independence gives the second and fourth moments of $Z$.
\end{proof}

In particular, the error in the ratio of moments $R^{(0)}$ is at
most the size of the first correction plus its remainder bound.
For a batch mean of $B$ independent document gradients $G$,
$E\exp(ug)=(E\exp(uG/B))^B$. Expanding through degree eight
therefore suffices for both bounds. Each document gradient includes
all its correlated labels.

\paragraph{Exact second moment on a prefix tree.}
For documents with $K+1$ labels, let $P(u)$ be the true probability
of prefix $u$, $\pi_u$ the next-bit probability under the data law,
$q_u$ the initial prediction and $J_u$ the derivative of its logit
in the coordinate under study. Starting with $H_u=0$ at depth $K+1$,
compute the conditional expected sum of remaining gradients in nats,
\[
 H_u=J_u(q_u-\pi_u)+(1-\pi_u)H_{u0}+\pi_u H_{u1}.
\]
Then $Eg=H_{\varnothing}/(K+1)$ and
\[
 \operatorname{Var}(g)=\frac{1}{B(K+1)^2}
 \sum_{|u|\le K}P(u)\pi_u(1-\pi_u)
 \left(-J_u+H_{u1}-H_{u0}\right)^2 .
\]
Indeed the difference in the conditional expected gradient sums
between next bits one and zero is $-J_u+H_{u1}-H_{u0}$. Iterating
the conditional variance identity and averaging independent documents
gives the formula. Dropping the two child terms is exact at
$q_u=\pi_u$ throughout the tree. Away from this case the cross term
can have either sign.

\paragraph{Propagation to an observable.}
For any smooth scalar statistic $F(\theta)$, the derivative of
$EF(\theta_T(\alpha))$ at zero is $\nabla F(\theta_0)^\top v_T$.
If the bounds above give coordinate errors $d_{s,i}$ in $R_s$,
the induced absolute error in this derivative is at most
$\sum_i|\partial_i F(\theta_0)|\sum_s\eta_{s-1}d_{s,i}$
for nonnegative rates. This applies directly to logits and to the
difference in within-prompt variances at two windows. For example,
with logit $f_t$, bit $X_t$, probability $q_t$ and frequency $M$,
the conditional score identity gives
\[
 \nabla W=E\left[(M-E[M\mid\mathcal P])^2
             \sum_{t=1}^n(X_t-q_t)\nabla f_t\right].
\]
The mean's derivative cancels by conditional centering.
The bounds control averaging over batches at $\alpha=0$.
Extrapolating this derivative to a finite training rate introduces
a separate error.

\subsection{How logit errors move a reversal}
\label{app:timing-error}

Take two fixed suffix rules with logits $f$ and $\widehat f$,
evaluated on the same prompt distribution. Write $\Delta$ for
forecast minus measured and use a bar for the arithmetic mean of
the two endpoint quantities. Put $q=\sigma(f)$, $b=q(1-q)$ and
write $w_i$ for the next suffix after bit $i$. For a function $u$
of the suffix define
\[
 Du(w)=u(w_1)-u(w_0),\qquad K u(w)=u(w_0)+q(w)Du(w).
\]
Let $h_j,v_j$ be the mean and variance of the next $j$ bits' count
given the current suffix, starting at zero for $j=0$. With
$d_j=1+D h_{j-1}$ the conditional mean and variance identities give
$h_j=K h_{j-1}+q$ and $v_j=K v_{j-1}+b d_j^2$.

\paragraph{Signed errors.}
At every suffix the product rule for differences gives
\begin{align*}
 \Delta h_j &= \bar K\Delta h_{j-1}+\Delta q\,\bar d_j,\\
 \Delta v_j &= \bar K\Delta v_{j-1}
 +\underbrace{\Delta q\,D\bar v_{j-1}}_{\text{choice of next state}}
 +\underbrace{(1-2\bar q)\Delta q\,\overline{d_j^2}}_{\text{local variance}}
 +\underbrace{2\bar b\,\bar d_j D\Delta h_{j-1}}_{\text{future gain}} .
\end{align*}
Indeed $\Delta(xy)=\Delta x\,\bar y+\bar x\,\Delta y$ and
$\Delta q=\Delta f\int_0^1\sigma'(f+t\Delta f)\,dt$.
The first source changes which branch's remaining variance is
selected. The second changes the conditional variance of a bit.
The third changes how much the two choices separate the expected
final counts. Propagate each source separately by $\bar K$,
average over prompts, then divide by $n^2$ at $j=n$. The resulting
three terms sum to $\Delta W_n$. This symmetric convention shares
product interactions. It describes the output error and does not
identify separate causal effects of training.

\paragraph{Conversion to units of length.}
Apply this calculation within each width and matched initialization
and training replica before averaging. Let $G$ be the resulting
measured narrow-minus-wide variance gap as a function of length
and $\widehat G$ the forecast. Interpolate all curves and their
components linearly between consecutive integers. For distinct
roots $N,\widehat N$ suppose each curve is positive before its root
and negative after it. Define
\[
 m=\frac{\widehat G(N)-G(\widehat N)}{2(\widehat N-N)}>0.
 \qquad
 \widehat N-N=\frac{\Delta G(N)+\Delta G(\widehat N)}{2m}.
\]
The equality uses $G(N)=\widehat G(\widehat N)=0$.
Thus each source gets a signed contribution in tokens by averaging
its narrow-minus-wide gap at both roots and dividing by $m$.
One can also use just one endpoint with its own secant slope.
The symmetric formula avoids choosing a reference endpoint.

\paragraph{An error bound.}
For any binary suffix rules put $\epsilon=\|\widehat f-f\|_\infty$.
Then
\[
 \left|\arcsin(2\sqrt{\widehat W_n})-\arcsin(2\sqrt{W_n})\right|
 \le \tfrac12\sqrt n\,\epsilon,\qquad
 |\Delta W_n|\le \tfrac18\sqrt n\,\epsilon.
\]
To see this, interpolate the logits linearly. At each point on
the path the score is the sum of the new-bit residuals multiplied
by the logit differences at their prefixes. Its conditional mean
given the prompt is zero and orthogonality bounds its second moment
by $n\epsilon^2/4$. Given a prompt let the frequency $M$ have mean
$\mu$ and variance $v$, with $M'$ an independent copy. Expanding
$E(M-M')^4\le E(M-M')^2$ gives
$\operatorname{Var}((M-\mu)^2)\le v-4v^2$.
Differentiating the mean conditional variance $W$ multiplies
$(M-\mu)^2-v$ by the score inside the expectation. The term
involving the derivative of $\mu$ vanishes by centering.
Cauchy--Schwarz and concavity of $v-4v^2$ give
\[
 |W'|\le \tfrac12\sqrt n\,\epsilon \sqrt{W(1-4W)} .
\]
Integration proves both bounds. At boundary values one may first
replace $W$ by $(1-\eta)W+\eta/8$ for $0<\eta<1$,
which satisfies the same differential inequality by concavity,
then let $\eta$ decrease to zero. The first constant is sharp
at $n=1$ with a fair rule and an infinitesimal constant logit shift,
since $2\sqrt{q(1-q)}=1/\cosh(f/2)$.
Concavity of the square root under length interpolation
therefore gives
\[
 |\widehat N-N|\le
 \frac{\sqrt N+\sqrt{\widehat N}}{16m}
 \sum_{\text{widths }d}\mathbb E\|\widehat f_d-f_d\|_\infty .
\]
The secant slope depends on the two curves. A small slope makes
timing more sensitive even at a fixed variance error.

\subsection{A small integration rule for the training law}
\label{app:edge-rule}

Classical positive integration rules can exactly preserve selected
moments on small supports \cite{bayer}. Here the desired moments
are masses of transitions on a graph. We give an explicit
construction and show why replacing labels by conditional probabilities
matters. This use of conditional expectation relates to variance
reduction \cite{rao} and the statistical view of soft targets in
distillation \cite{distill}. Our targets are available analytically.

Let $P$ be the fair two-style mixture on $h$ bits, with rates
$p$ and $1-p$. For $t=0,\ldots,h-1$ the state $s$ records $t$,
the number of ones so far and the last bit, with a special start
state at $t=0$. Write $\pi_s$ for the probability of visiting $s$
and $g_s$ for the conditional probability of the next bit being one.
Under $P$, $g_s$ is also the conditional probability given the entire
past. An edge $e=(s,b)$ records the state and the next bit.

\paragraph{Construction.}
Start with unit mass on the empty word. At each state sort the
incoming prefixes lexicographically. Assign the first fraction $1-g_s$
of their combined mass to bit zero and the rest to bit one, splitting
a prefix if necessary. Append the chosen bit and regroup at the next
states. Finally average this document law with its bitwise complement
to obtain $Q$. There are $D=1+\sum_{t=1}^{h-1}2t=1+h(h-1)$ states.
Each state splits at most one path, hence at most $D+1$ documents
remain before symmetrization. In exact arithmetic complementary
states have complementary branch masses and reversed prefix order.
Starting with the fair first bit, induction gives complement symmetry
already, so $D+1=212$ documents suffice at $h=15$.

Induction on $t$ also gives every edge its true mass. Indeed, correct
incoming totals imply correct outgoing totals by construction.
Complementing preserves these marginals. Thus for any edge functions
$a$ the document average $A=h^{-1}\sum_t a(e_t)$ satisfies
$E_Q A=E_P A$. This integrates a coordinate of the CE gradient
exactly if the model probability and the corresponding logit derivative
depend only on the state. The actual Transformer can distinguish
different orderings within that state.

\paragraph{Why use soft labels for the mean?}
For a fixed model write $q_t$ for its next-bit probability, $J_t$
for one logit derivative and $S_t$ for the state before bit $X_{t+1}$.
Define the hard and soft document gradients by
\[
 G=\frac1h\sum_t J_t(q_t-X_{t+1}),\qquad
 G_*=\frac1h\sum_t J_t(q_t-g_{S_t}).
\]
Conditioning on the complete prefix gives $E_P G=E_P G_*$ exactly.
The greedy rule preserves $E_Q[X_{t+1}\mid S_t]=g_{S_t}$, but
the full order of the prefix may predict the assigned branch. Thus
\begin{align*}
 E_Q G-E_Q G_* &=-\frac1h\sum_t
   E_Q\operatorname{Cov}_Q(J_t,X_{t+1}\mid S_t),\\
 |E_Q G-E_Q G_*| &\le\frac1h\sum_t E_Q
 \sqrt{\operatorname{Var}_Q(J_t\mid S_t)\,g_{S_t}(1-g_{S_t})}.
\end{align*}
The bound follows by conditional Cauchy--Schwarz. Using $m_*=E_Q G_*$
removes this covariance term, leaving $(E_Q-E_P)G_*$ as the mean
error. The two errors can cancel, so improvement is empirical.
For batch size $B$ the soft calculation uses
$m_*^2+\operatorname{Var}_Q(G)/B$ for the raw second moment.
Keeping hard labels in the variance retains label fluctuations.
For example, at $q_t=g_{S_t}$ the soft gradient vanishes while
the hard gradient can have positive variance.

\paragraph{Which second moments are preserved?}
Put
\[
 \phi_s=\frac{\mathbf 1\{\text{visit }s\}(X_{t+1}-g_s)}
 {\sqrt{\pi_s g_s(1-g_s)}},\qquad
 \Gamma_Q=E_Q[\phi\phi^\top].
\]
Under both laws these features have mean zero and unit variance.
Under $P$ they are orthogonal by disjoint support at a given time
and conditional centering at distinct times. Write $H_s$ for the
conditional expected remaining sum of $a$ under $P$, with terminal
value zero. Let $s_b$ be the successor on bit $b$. Telescoping
$a(s,b)+H_{s_b}-H_s$ along the path gives the pointwise expansion
\[
 A-E_P A=\alpha^\top\phi,\qquad
 \alpha_s=\frac{\sqrt{\pi_s g_s(1-g_s)}}{h}
   \big[a(s,1)+H_{s_1}-a(s,0)-H_{s_0}\big].
\]
Consequently
\[
 \operatorname{Var}_P A=\|\alpha\|^2,\qquad
 \operatorname{Var}_Q A-\operatorname{Var}_P A
 =\alpha^\top(\Gamma_Q-I)\alpha .
\]
The largest possible absolute relative variance error on nonconstant
edge sums is exactly $\|\Gamma_Q-I\|_{\rm op}$, since any linear
combination of the features is itself an edge sum. A rule matching
all edge masses and all such variances requires at least $D+1$
paths by the rank of the centered feature matrix. In fact, for $h\ge4$ the two-moment requirement forces
at least $16\lfloor(h-2)^2/4\rfloor$ paths. By polarization it
preserves the joint law of every pair of edges. At times
$1\le i<j\le h-1$ with $j\ge i+2$, each of the $4i$ possible
first edges admits $4(j-i-1)$ second edges. There are $j-i-2$
intervening bits before the last bit of the second state, giving
$j-i-1$ possible added counts, followed by any two bits. Each
feasible pair has positive mass and a path covers only one.
Set $j=h-1$ and maximize over $i$.

At $h=15$ this requires at least 672 paths. With the 212-path rule
at $p=.15$ the extreme eigenvalues of $\Gamma_Q$ are approximately
$.0000651$ and $4.132$. Thus second moments can be badly distorted
even for edge functions.

\paragraph{Order dependence and minibatch size.}
For a fixed parameter vector, let $G$ be one coordinate of the
document gradient, averaged over the $h$ positions. Choose $a(e)$
as the conditional mean under $Q$ of the corresponding position
gradient on edge $e$. Suppose its deviation from $a(e)$ on every
history taking that edge is bounded by $d(e)$. Write
$r^2=E_P[(h^{-1}\sum_t d(e_t))^2]$, obtainable by propagating two
moments on the state graph given the bounds. Then
\[
 |E_P G-E_Q G|\le r,\qquad
 (\|\alpha\|-r)_+^2\le\operatorname{Var}_P G
 \le(\|\alpha\|+r)^2 .
\]
Indeed $E_Q G=E_Q A=E_P A$ and $\|G-A\|_{L^2(P)}\le r$.
Centering contracts this norm, giving the variance interval.
For the mean $g$ of $B$ independent document gradients,
put $m=E_Q G$. The raw second moment under the data law lies in
\[
 \left[(|m|-r)_+^2+\frac{(\|\alpha\|-r)_+^2}{B},
       (|m|+r)^2+\frac{(\|\alpha\|+r)^2}{B}\right].
\]
Thus averaging suppresses the variance error but leaves errors in
the mean. The bounds require control over omitted histories, which
cannot be inferred from the retained documents alone.

\subsection{Can we predict the width gap for new training runs?}
\label{app:transfer-time}

\paragraph{Where the early crossings came from.}
The two samples underlying Figure~\ref{fig:horizon} differ in
initialization as well as training history. We revisited the 24
forecast seeds with three independent streams of documents per
seed, shared across widths (144 new fits). We keep the two widths
and all three streams together when resampling seeds. At $k=7$
after 128 steps the matched crossing is $47.29$. The original
time error therefore splits as
\[
 \underbrace{35.30-40.05}_{\text{original comparison}}
 =\underbrace{35.30-47.29}_{\text{matched error}}
 +\underbrace{47.29-40.05}_{\text{change of sample}}.
\]
The matched error has a percentile interval of $[-19.72,-6.38]$
from 20,000 bootstrap draws. The last difference has interval
$[-7.46,22.57]$ when we resample the two groups independently.
Both initializations and batches change between groups.

With the symmetric allocation in Appendix~\ref{app:timing-error},
changing the next state contributes $+10.39$ tokens and changing
the local variance contributes $+7.95$. The error in future gain
contributes $-30.34$. It remains negative using either endpoint
alone ($-25.96,-39.11$). Across the 20 matched comparisons the
symmetric gain contribution is always negative. The net error is
negative in 18. These curves reuse the same training histories.

\paragraph{Recomputing the gradient through both blocks.}
An affine model fixes how each logit responds to its parameters
between updates of the Jacobian. We remove this restriction. Starting
at the specified random initialization, at each step we propagate
the CE derivative through both causal attention blocks, the residual
connections and both feedforward layers. In particular the adjoint
reaching the queries and keys changes with the GELU derivatives. The
soft-target rule in Appendix~\ref{app:edge-rule} gives vectors
$u=E_QG_*$ and $z=\operatorname{Var}_Q(G)/B$ at the current
parameters, computed coordinatewise. Starting with zero moments,
our deterministic forecast at update $s$ uses
\begin{align*}
 m_s&=.9m_{s-1}+.1u,\qquad
 v_s=.98v_{s-1}+.02(u^{\odot 2}+z),\\
 \theta_s&=(1-.01\eta_{s-1})\theta_{s-1}
 -\eta_{s-1}\frac{m_s/(1-.9^s)}
 {\sqrt{v_s/(1-.98^s)}+10^{-8}}.
\end{align*}
We read all suffix logits from this nonlinear network. This
calculation uses the specified learning rates and no fitted
coefficients. It approximates a stochastic optimizer with a single
trajectory. Even summing over all documents would still make this
approximation.

\paragraph{Development comparisons.}
At $p=.15$ we could afford to sum the gradient moments over
all $2^{15}$ words. This gives a reference for measuring how much
the reduction to 212 documents costs. We also tried changing just
the logit readout at a checkpoint of the affine calculation and
refreshing just the full gradient mean every step while keeping
the variance fixed for 16 steps. All comparisons here were made
after seeing the original results.

\begin{center}\small
\begin{tabular}{lrrr}
\toprule
Calculation & Gap MAE & Crossing at $k=7$ & Roots found\\
\midrule
Affine, updated every 16 steps & .00739 & 35.30 & 20\\
Nonlinear readout only & .01078 & 30.27 & 20\\
Full mean, variance every 16 steps & .00155 & 48.98 & 20\\
Full mean and variance at each step & .00154 & 49.36 & 20\\
212 words, hard labels & .00880 & --- & 16\\
212 words, soft targets for the mean & .00160 & 50.12 & 20\\
\bottomrule
\end{tabular}
\end{center}

Reevaluating only the final logits made the error larger. Updating
the gradient mean at every step while reusing the variance
recovered almost all the improvement from full enumeration.
The crossing column uses update 128, with measured value $47.29$.
The last column counts downward crossings over the 20 curves,
each observed through length 256. Gap MAE averages absolute
errors in narrow-minus-wide $W$ over the 120 cells from
Appendix~\ref{app:width-pred} and 24 seeds, after averaging the
three measured replicas within a seed. The mean absolute crossing
errors for the affine, full and soft calculations were $8.96$,
$3.80$ and $4.00$ tokens. Hard labels alone even missed the
crossing in the displayed case. A reduced support that integrates
all edge means exactly can still lead training astray.

\paragraph{Two new tests.}
We fixed the design, saved the predicted logits and signed curves,
then ran the training trials. The archive contains the local hashes
for each stage. In A we used $p=.175$, batches of 64 and widths
4 and 24. In B we used $p=.125$, batches of 256 and widths 6 and
32. We used 24 new initialization seeds per panel (161001--161024
and 162001--162024) and two independent training streams per seed,
shared across widths. This gave 192 fits with the original schedule.
Widths share a seed index, while their parameter shapes differ.
All forecast methods use the actual initialization, the data law
and the optimizer settings. Training uses only ordinary hard
labels. We obtain all continuation moments by summing over suffix
states. The changes of noise, batch size and widths are joint.

\begin{figure}[htbp]
\centering\includegraphics[width=\linewidth]{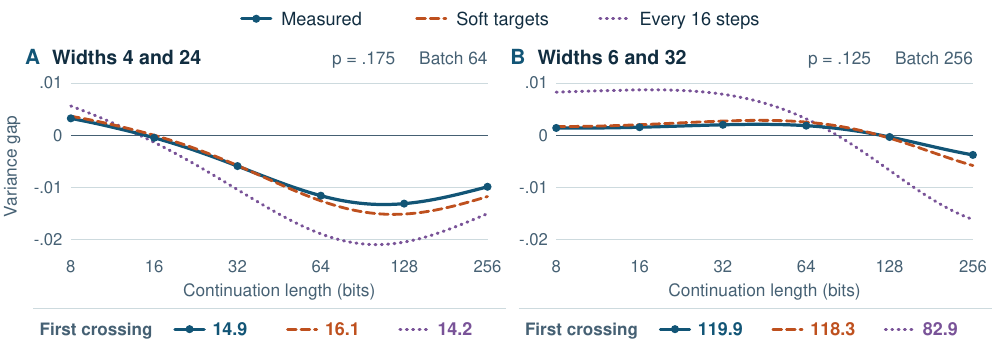}
\caption{Forecasts made before training in two new settings.
Each panel shows mean narrow-minus-wide $W$ at $k=7$ after 128
AdamW steps. Dots mark the six lengths used to score the gap.
Crossings use every integer length from 1 to 256.}
\label{fig:timing}
\end{figure}

The primary comparison uses the same gap MAE, here averaging
the two measured replicas before taking absolute values. For
each seed it is a single mean over 120 cells. We tested a
decrease relative to the 16-step calculation by one-sided paired
Student tests, with Holm adjustment across A and B.
The intervals below are unadjusted two-sided 95\% intervals
for the mean decrease. All entries are in units of $10^{-3}$.

\begin{center}\small
\begin{tabular}{crrrrrr}
\toprule
 & Zero & Other seeds & Hard & 16 steps & Soft & Decrease [95\% interval]\\
\midrule
A &16.51&8.35&11.16&5.92&1.81&$4.11\ [3.59,4.63]$\\
B &16.81&6.14& 6.23&9.81&1.39&$8.43\ [7.12,9.73]$\\
\bottomrule
\end{tabular}
\end{center}

In each panel all 24 seeds improved (adjusted $p=3.74\cdot10^{-14}$
and $1.32\cdot10^{-12}$, respectively). Each one-sided sign test
gives $2^{-24}$. Using the mean of the other 23 soft forecasts
for each seed performs worse. This control has the same forecast
when averaged over seeds, so only a paired score detects the cost
of losing the initialization.

\paragraph{Which quantities improved?}
For binary frequencies, converting to signs gives
$4n\Delta W=-\Delta S+(n-1)\Delta C$. Here and below gaps are
narrow minus wide. We apply the same per-seed absolute error
calculation to the two terms before weighting, free entropy
$H$, test CE and pooled variance $V$. CE is repeated across
lengths. The final columns score the mean gap after averaging
over seeds, counting correct signs out of 120.

\begin{center}\small
\begin{tabular}{llrrrrrrrr}
\toprule
 & &\multicolumn{5}{c}{Per-seed gap MAE ($10^{-3}$)}
 & \multicolumn{3}{c}{Mean $W$ gap}\\
\cmidrule(lr){3-7}\cmidrule(lr){8-10}
 & Method & $S$ & $C$ & $H$ & CE & $V$ & MAE & Signs & Wrong lengths\\
\midrule
A & 16 steps & 35.69&24.14&37.08&25.62&9.77&.00403&119&26\\
  & Soft &14.62&7.30&11.43&2.44&3.45&.00108&118&38\\
B & 16 steps &64.93&39.07&45.34&25.82&14.86&.00785&105&611\\
  & Soft &11.21&5.50&6.54&1.20&2.40&.00084&118&48\\
\bottomrule
\end{tabular}
\end{center}

The last column counts wrong signs on the full grid of $20\times256$
lengths, including curves with no downward crossing. We count just
the 256 lengths per curve, excluding the change-count field included
in the original scoring script. No curve changes sign more than once.
Of 20 curves in A and 20 in B, measured downward crossings number
20 and 16. The corresponding counts are 20 and 19 for the 16-step
method, 11 and 14 for hard labels, and 20 and 16 for soft targets.
The latter identifies exactly which four have no downward crossing.

\paragraph{Predicting a gap and locating its zero.}
In A the 16-step method already locates the zero closely, despite
overstating the gap at long lengths (Figure~\ref{fig:timing}).
On the 20 common crossings the mean signed and absolute errors
are $-1.27,1.30$ tokens before the change and $+1.85,1.91$ after.
In B, on 16 common crossings the corresponding pairs are
$-11.96,13.01$ and $+2.47,2.71$. For the two displayed soft
forecasts, resampling 24 initialization blocks 20,000 times gives
pointwise percentile intervals $[-.37,2.79]$ and $[-29.68,10.85]$
for the signed errors. All draws in A and 19,982 in B have both
roots. The intervals use only these draws.

One of the four exceptions in B has a crossing in the opposite
direction. With $k=3$ after 128 updates the narrower model has
higher CE but lower free entropy. The measured $W$ gap increases
from $-.00355$ at length eight to $+.00247$ at length 32.
The covariance gap changes from $-.0125$ to $+.0106$ while the
$S$ gap remains positive. The saved soft forecast crosses upward
at $23.0$, the observed curve at $20.3$. The 16-step forecast crosses
downward at $12.3$. We identified this example after evaluation.
It illustrates why mapping each width to a single noise level
would discard information about what a bit does to later choices.

\subsection{How many independent attributes can a memory sustain?}
\label{sec:state-budget}
The next theorem and Proposition~\ref{prop:lane-range} prove
Theorem~\ref{th:capacity} and describe the full low-budget range.
We use signs for the bits in this proof.

Draw $m$ independent fair signs $Z_j$. Every cycle, in the same
order, report each sign with independent flip probability
$0<p<1/2$. Put $a=1-2p$. Supply cycle zero as the prompt $X_0$
and generate $n$ more cycles. Let $M_j$ be the frequency of positive
reports at address $j$ in the continuation. Average over addresses,
\[
 W=\frac1m\sum_j E_Q\operatorname{Var}_Q(M_j\mid X_0),\qquad
 V=\frac1m\sum_j E_Q(M_j-1/2)^2 .
\]

A reader carries a state $S$ before each token, initialized before
the prompt independently of the source. It updates the state using
only the old state, the reported token and optional fresh independent
randomness. The update and readout can depend on time
and address. Inside a cycle the state may grow without restriction.
Write $U_t$ for the state entering cycle $t$. Under the teacher law
$P$, assume $I_P(Z;U_t)\le B$ bits for every $1\le t\le n$, with
$0\le B\le m$. A state with at most $2^B$ possible values suffices
for this constraint. The reader uses the CE optimum $P(X\mid S)$
for each token. The generated law $Q$ starts from the teacher
prompt and its state, and uses the same updates throughout.
The state includes all information available to the reader.

\begin{theorem}[Memory, entropy and frequency variance]
\label{th:state-budget}
Let $L$ be mean teacher CE and $H$ mean entropy at the generated
decisions, both evaluated at the realized state in bits per token.
Write $v$ for the generated
average of the squared conditional sign mean. Then
\[
 L=H,\qquad \frac{v}{2\ln 2}\le 1-H\le a^2 B/m,\qquad
 \left|2\sqrt{D}-\sqrt{(1-v)/n}\right|\le\sqrt v
 \quad(D=W,V).
\]
The supremum of $W$ has order $1/n+B/m$, with constants
depending only on $p$. This also holds under a hard limit of $B$
bits at cycle boundaries for integer $B$.
\end{theorem}

\begin{proof}
If the state has its teacher law, sampling the teacher conditional
reproduces the joint law of state and current token. Applying the
same update preserves the next state's law. Induction gives $L=H$
and fair token marginals, so $V$ averages the unconditional per-attribute variances.
This argument does not require the generated history to have its
teacher law.

At address $j$ in cycle $t$ write $S_j$ for the current state.
Under $P$ the sign mean is $\mu_j=a E_P[Z_j\mid S_j]$. Since
$\phi(x)=1-h_2((1+x)/2)$ has
$\phi''(x)=1/[(1-x^2)\ln 2]$, we have
$x^2/(2\ln 2)\le\phi(x)$ and $\phi(ax)\le a^2\phi(x)$.
Thus $E_P\phi(\mu_j)\le a^2 I_P(Z_j;S_j)$. Given $U_t$ and
$Z_{<j}$ one can simulate $S_j$ using fresh flips and state
updates, independently of $Z_j$. Hence
\[
 \sum_j I_P(Z_j;S_j)\le \sum_j I_P(Z_j;U_t,Z_{<j})
 = I_P(Z;U_t),
\]
where the equality uses independence of the signs and the chain
rule. Averaging yields the entropy bounds.

Under $Q$, write $X_{tj}=\mu_{tj}+\xi_{tj}$ at each draw.
The residuals are orthogonal martingale differences given the
generation past including state randomness before each draw.
In the squared norm $m^{-1}\sum_j E_Q[\cdot_j^2]$, their
cycle average has squared norm $(1-v)/n$ and zero conditional
mean given $X_0$. The average of the $\mu_{tj}$ has squared norm
at most $v$ by Jensen. Apply the reverse triangle inequality to
$2M_j-1$, either directly or after subtracting conditional means
given $X_0$. The latter operation contracts the norm.

For sharpness discard the prompt. Remember the first $b$ signs of
the first generated cycle forever, ignoring all other bits. These
signs are initially fair. Each subsequent report at a remembered
address has conditional mean $a^2$ times its saved sign.
The boundary state uses $b$ bits and carries $b\phi(a)$ bits
about $Z$ under $P$. Directly summing the pair products gives
\[
 4W=\frac1n+\frac bm\,
 \frac{2(n-1)a^2+(n-1)(n-2)a^4}{n^2}.
\]
Take $b=B$ for integer budgets. For a fractional information
budget, independently randomize between adjacent integers with
mean $B$ and store the choice. The choice carries no information
about $Z$ and the formula averages linearly. This matches the
upper order.
\end{proof}

For deterministic states, $H$ equals conditional output-string
entropy per token given the prompt, by the chain rule. With private
state randomness the latter is at least $H$, since conditioning
also on the realized state can only reduce next-token entropy.
Likewise $L$ averages the log loss over teacher-forced state paths.
The log loss after marginalizing these paths can be smaller by
Jensen's inequality. In $W$ the prompt is held fixed and any
private randomness, including the prompt encoding, is drawn afresh
for every answer.

If $B/m\to0$ and $n\to\infty$, both CE and local entropy tend to
one, $W,V\to0$, and the average absolute distance from $1/2$
vanishes by Cauchy--Schwarz. If $nB/m\to0$ then $4nW\to1$.
With full history, CE and local entropy are at most
$h_2((1+a^2)/2)<1$ by conditioning on the first report alone.
The full reader samples the true conditional law, giving
$4W=(1-a^2)/n+a^2(1-a^2)$ by conditioning on the hidden sign.
Its mean absolute distance tends to $a/2$. Thus all four comparisons
hold in the high-load limit, even allowing the reader to change its
memory policy over time.

\paragraph{Even optimal CE leaves the variance undetermined.}
For an information budget the exact minimum state-conditional CE is
\[
 L_{\min}=1-\phi\!\left(a\phi^{-1}(B/m)\right)
 \qquad (0\le B/m\le\phi(a)),
\]
with the inverse on $[0,1]$. This uses the binary entropy inequality of Wyner and Ziv
\cite{wyner}. Indeed $\phi(a\phi^{-1}(u))$ is
increasing and concave. Its derivative at $u=\phi(x)$ is
$a\operatorname{atanh}(ax)/\operatorname{atanh}(x)$, decreasing
because the ratio of the derivatives of the numerator and
denominator is $a^2(1-x^2)/(1-a^2x^2)$, decreasing in $x$.
Apply Jensen to the information bound in the proof above. To attain
equality, retain each prompt sign after an independent random flip
with probability $(1-\phi^{-1}(B/m)/a)/2$. Each stored sign has
posterior confidence $\phi^{-1}(B/m)$ about its latent sign.
The number of stored symbols can exceed the information budget
in this construction.

Take $B=m\phi(a)$. One reader keeps the prompt signs forever.
A second starts with the same signs but replaces them once with
the first generated cycle and keeps those instead. Both have
boundary information $B$ and attain $L=H=1-\phi(a^2)$ at every
cycle. Nevertheless
\[
 4W_{\rm keep}=\frac{1-a^4}{n},\qquad
 4W_{\rm replace}=\frac{1-a^4}{n^2}
 \left[n-1+\{1+(n-1)a^2\}^2\right].
\]
In both readers each prediction has mean $a^2$ times the stored
sign. In the second, conditioning on the first generated sign
gives $n-1$ independent subsequent draws. Its conditional expected
total, including that sign, is $1+(n-1)a^2$ times the sign. The
variance formula follows by conditioning again on the prompt.
Only the second reader preserves a random choice made during
generation, giving $4W_{\rm replace}\to a^4(1-a^4)>0$.

\begin{proposition}[The full variance range at minimum CE]
\label{prop:lane-range}
Put $b=B/m$, $r=\phi^{-1}(b)$ and $\lambda=ar$.
Every reader in Theorem~\ref{th:state-budget} satisfies $v\le\lambda^2$.
Fix $0\le b\le\phi(a)$. Among readers attaining $L_{\min}$, the
possible limits of $4W$ fill $[0,\lambda^2]$, as do those of $4V$.
For each $\alpha\in[0,1]$ a single policy independent of the horizon
attains $L=H=L_{\min}$ for every $n$ and
\[
 4W,\ 4V\ \longrightarrow\ \alpha^2\lambda^2,\qquad
 \frac{H_Q(X_{1:n}\mid X_0)}{mn}\longrightarrow L_{\min}.
\]
Here $X_{1:n}$ denotes the output cycles with private state randomness
marginalized. At $b=\phi(a)$ deterministic policies also attain the
range if the horizon is known.
\end{proposition}

\begin{proof}
The function $u\mapsto(\phi^{-1}(u))^2$ is increasing and concave.
Its derivative at $u=\phi(x)$ is $2x\ln 2/\operatorname{atanh}(x)$,
decreasing for $0<x<1$. Apply Jensen to
$\phi(|E_P[Z_j\mid S_j]|)$ over states, addresses and cycles.
Its mean is at most $b$ by the chain rule above, giving
$v\le a^2r^2$. Thus $2\sqrt D\le\lambda+1/\sqrt n$ for $D=W,V$.

Work independently at each address, suppressing $j$. Store
$S_1=J_0X_0$. After report $X_t$, set $S_{t+1}=J_tX_t$
with probability $u_t$ and $S_{t+1}=S_t$ otherwise.
Refresh decisions and signs $J_t$ use independent fresh randomness,
with $E J_t=r/a$. Under $P$ the stored sign is always a noisy copy
of $Z$ with correlation $r$, since the choice of report is independent
of the data. Thus $I_P(Z;U_t)=mb$ across addresses, the optimal
prediction has sign mean $\lambda S_t$, and every decision has
entropy $1-\phi(\lambda)$. Under $Q$ a refresh has conditional
mean $(r/a)\lambda S_t=r^2S_t$. Consequently, for $s<t$,
\[
 d_t=1-(1-r^2)u_t,\qquad
 E_Q[S_s S_t]=\prod_{i=s}^{t-1}d_i,\qquad
 E_Q[S_t\mid X_0]=(r/a)X_0\prod_{i=1}^{t-1}d_i .
\]

For $0<\alpha<1$ set $\beta=\alpha^{-2}-1$,
$c=\beta/(1-r^2)$ and $u_t=c/(t+c)$. For $\alpha=1$ take
$u_t=1/[(t+1)\ln(t+1)]$, and for $\alpha=0$ take
$u_t=1/\sqrt{t+1}$. In all cases $\sum_t u_t=\infty$, so the
conditional mean of $\bar S=n^{-1}\sum_{t=1}^n S_t$ tends to zero.
For $s/n\to x$, $t/n\to y$ with $0<x<y<1$, the product from $s$
to $t-1$ tends to $(x/y)^\beta$ in the interior case, since
$\ln d_i=-\beta/i+O(i^{-2})$. At $\alpha=1$ and $0$ it tends
to one and zero respectively, as the refresh probabilities on
this interval sum to zero in the limit or diverge. Bounded
convergence on the rescaled grid gives, in the interior,
\[
 E_Q\bar S^2\ \longrightarrow\
 2\int_0^1\int_0^y (x/y)^\beta\,dx\,dy
 =\frac1{1+\beta}=\alpha^2 ,
\]
and the constant limits also give $E_Q\bar S^2\to\alpha^2$ at
both endpoints. The average of $X_t-\lambda S_t$ has squared norm
$(1-\lambda^2)/n$ by orthogonality. Thus $2M-1$ and
$\lambda\bar S$ have the same limiting second moment, also after
centering on the prompt.

Given the initial flips and all actions (keep, refresh with either
sign), the state is determined by the prefix and the next-token
entropy remains $L_{\min}$. Removing this conditioning increases
entropy per output token by at most
$[1+\sum_{t=1}^{n-1}(h_2(u_t)+u_t)]/n$, which vanishes since
$u_t\to0$.

Finally, when $r=a$ all $J_t=1$. Refresh after cycles $1$ through
$T=\max\{\lceil\sqrt n\rceil,n-\lfloor\alpha n\rfloor\}$ and
then keep the sign. The first $T$ states have correlations
$a^{2|t-s|}$, so their sum divided by $n$ has second moment
$O_p(1/n)$. The remaining contribution is $(1-T/n)S_{T+1}$,
with $E_Q[S_{T+1}\mid X_0]=a^{2T}X_0$. This gives both limits
as before, with exact output entropy $mnL_{\min}$ given the prompt.
\end{proof}

\subsection{The cost of forgetting position within a cycle}
\label{app:periodic}

Each of $m$ streams independently chooses a Bernoulli rate $p$ or
$\bar p=1-p$ with equal probability, where $0<p<1/2$. Given the
rates, all bits are independent. The streams occur in fixed cyclic
order. Start from a true random prompt $Z$ of at least $K=mr$ bits.
Generate $n$ complete cycles, with $M_i$ the frequency of ones on
stream $i$ excluding the prompt. Let $W$ average the within-prompt
variances of the $M_i$, and let $U$ be the within-prompt variance of
their mean. Both statistics average over prompts. Expanding gives
\[
 W_\perp=\frac{m}{m-1}(W-U)
   =\frac1{m(m-1)}\sum_{i<j}\mathbb E\operatorname{Var}(M_i-M_j\mid Z).
\]

\begin{proposition}[Losing differences between streams]\label{prop:periodic}
Fix $m=2$ or $3$ and let $r\to\infty$ with $n\tau_r$ bounded above
and away from zero. Compare two population CE minimizers. With the
ordered $K$-bit suffix, $W_\perp=W=W_{n,r}\asymp1$ and $U=W/m$.
With only its total count, $W_\perp=O(e^{-cK})$ for some $c>0$.
For every $i\ne j$, $\mathbb E|M_i-M_j|$ stays bounded below in
the first case and tends to zero in the second.
The count rule has higher test CE and higher mean free entropy
for all sufficiently large $r$.
\end{proposition}

The ordered rule runs the single-stream predictor independently
at each position, using the previous $r$ bits from that stream.
Theorem~\ref{th:warm} and conditional independence give its
variances. The absolute deviation claim follows from
$|M_i-M_j|\ge(M_i-M_j)^2$. We prove the count result in three steps.

\paragraph{Stationary cancellation.}
For any nondecreasing rule $g(s)\in(0,1)$ at suffix count $s$,
the stationary mass $\pi$ of each individual word of count $s$ is
proportional to
\[
 w_s=\frac{1}{1-g(s)}\prod_{i=0}^{s-1}\frac{g(i)}{1-g(i)} .
\]
Indeed $w_{s+1}(1-g(s+1))=w_sg(s)$ gives the incoming mass
identity for each word. The chain mixes since all $K$-step
transition probabilities are positive.
Its stationary bit covariances $c_j=\operatorname{Cov}(X_0,X_j)$
are nonincreasing. Exchangeability gives $c_1=\cdots=c_{K-1}$.
Pair initial windows starting with $10$ and $01$ and otherwise
identical. They have equal mass. The next bit $X_K$ agrees with
common uniforms. Once $X_0$ leaves, the second path dominates
the first coordinatewise, and monotonicity preserves that order.
Thus $c_{j-1}-c_j=\mathbb E[(X_1-X_0)X_j]\ge0$ for $j\ge K$.
Mixing gives $c_j\ge0$.

For a pair of streams use weights $b_t$ equal to $1$ on one,
$-1$ on the other and zero elsewhere. Every interval sum has
absolute value at most one. By summation by parts,
$|\sum_{j=1}^h b_{t+j}c_j|\le c_1$. Expanding the square over $l$
complete cycles therefore gives
\[
 \mathbb E_\pi\Big(\sum_{t=1}^{ml}b_t X_t\Big)^2
 \le 2l(c_0+2c_1)\le 3l/2 .
\]
It remains to transfer this estimate to true prompts.

\paragraph{Stationary mass near each average rate.}
Write $J$ for the number of high rates and
$a_j=p+(\bar p-p)j/m$. Given $J=j$, the count law $B_j(s)$
does not depend on which streams are high. Thus the count
predictor is $g(s)=\mathbb E[a_J\mid s]$. It is nondecreasing.
To see this, change one low bit probability to high at a time.
If $u_s$ is the count mass of the other bits, the likelihood
ratio $(p u_s+\bar p u_{s-1})/(\bar p u_s+p u_{s-1})$
increases with $s$ by log concavity of $u$. This log concavity
follows by induction. Convolving with a Bernoulli probability
replaces $u_s$ by $A u_s+B u_{s-1}$, and the cross term in the
log concavity inequality is
$AB(u_su_{s-1}-u_{s-2}u_{s+1})\ge0$ by the ordered successive
ratios and contiguous support. Multiplication gives increasing
$B_{j+1}/B_j$, hence an increasing posterior mean.

Let $D$ and $h$ denote binary KL and entropy in nats. For $j$
high rates among $\theta_1,\ldots,\theta_m$, put
\[
 I_j(x)=\min_{\substack{0\le y_i\le1\\ \sum_i y_i=mx}}
       m^{-1}\sum_i D(y_i\Vert\theta_i).
\]
Uniformly in $s=0,\ldots,K$,
$\ln B_j(s)=-K I_j(s/K)+O(\ln(K+1))$.
Indeed each vector of stream counts $r y_i$ contributes between
$(r+1)^{-m}$ and one times the corresponding exponential, and
there are at most $(r+1)^m$ vectors. Round a minimizer down in
count units and distribute the integer deficit over fractional
entries. This changes each $y_i$ by at most $1/r$. The entropy
modulus $O(r^{-1}\ln(r+1))$, valid also at zero and one by
integrating $h'$, gives the claimed error.

For $0<x<1$ the minimizing fractions are
$y_i=\theta_i e^\lambda/(1-\theta_i+\theta_i e^\lambda)$ with
mean $x$. The common derivative $\lambda=I'_j(x)$ decreases
strictly with $j$ at fixed $x$. Thus $I_j-I_{j+1}$ increases
strictly, crossing zero at a unique $t_j\in(a_j,a_{j+1})$.
The rates are continuous up to the endpoints since all feasible
fractions converge to zero or one there. The crossings are ordered,
so the least rate moves successively from $I_0$ to $I_m$.
Write $a(x)$ for the corresponding $a_j$, choosing either at ties.
Outside any fixed neighborhoods of the crossings, $g(s)$ differs
from $a(s/K)$ by an exponentially small amount, by the uniform
estimate and positive prior masses.

Define
\[
 L(x)=\int_0^x\ln\frac{a(y)}{1-a(y)}\,dy,\qquad F(x)=h(x)+L(x).
\]
Uniformly in $s$, $K^{-1}\ln w_s=L(s/K)+o(1)$. Indeed the
partial sums of the piecewise constant limiting logits are
uniform Riemann approximations. Within total crossing-neighborhood
length $\eta$ the extra error is $O(\eta+1/K)$ since logits are
bounded. First let $K$ grow and then $\eta$ decrease to zero.
The binomial mass bounds now imply
$K^{-1}\ln\sum_s \binom{K}{s}w_s=\max_x F(x)+o(1)$.
On each interval with $a(x)=a_j$, $F(x)=F(a_j)-D(x\Vert a_j)$.
For a product law $\mu_{a_j}^K$, the log mass per bit of a word
minus $L(x)$ is $x\ln a_j+(1-x)\ln(1-a_j)-L(x)$.
Its maximum is $-F(a_j)$ since its slope is positive before
the $j$th interval, zero on it and negative afterwards.
Hence, word by word,
\[
 \mu_{a_j}^K \le
 \exp\{K[\max F-F(a_j)+o(1)]\}\,\pi .
\]

Set $C=-\ln(2\sqrt{p\bar p})$. Adjacent heights differ by
$D(t_j\Vert a_j)-D(t_j\Vert a_{j+1})$ in the order $j$ minus
$j+1$. Both divergences are at most $I_j(t_j)=I_{j+1}(t_j)$
by joint convexity. This common value is strictly below $C/m$.
Indeed at $x=(a_j+a_{j+1})/2$ one can keep the $m-1$ common
rates unchanged and set the remaining fraction to $1/2$ in
either minimization. The cost is $C/m$, and strict improvement
is possible because the interior derivatives are unequal.
Between the means, $I_j$ increases and $I_{j+1}$ decreases,
so their common crossing height is at most the larger midpoint
cost. By reflection $F(a_j)=F(a_{m-j})$. For $m=2,3$ there are
only two potentially distinct heights and they are adjacent.
Consequently all the product laws are bounded by $e^{\alpha K}\pi$
for some fixed $\alpha<C/m$ and all sufficiently large $K$.

\paragraph{Transfer from the prompt.}
Conditional on the styles, couple the first $K$ predictions to
independent bits at rate $a_J$. Each shifted reference window
consists of a true suffix and fresh independent bits. Its expected
count differs from $Ka_J$ by at most $m$, since a contiguous
segment visits all streams equally up to one bit. Concentration
for independent bounded variables and a union bound therefore
keep all reference fractions within a fixed small neighborhood
of $a_J$ except with exponentially small probability.
In such a neighborhood $g(s)-a_J$ is exponentially small.
Using common uniforms and summing the first-mismatch probabilities
gives coupling failure $O(e^{-cK})$. Continue the reference with
the count rule from its product window. On success the paths agree
forever. Use the unconditional reference law to bound the remaining
squared contrast on success. The stationary estimate and product
domination give
\[
 \mathbb E(M_i-M_j)^2
 \le O\!\left(r^2/n^2+e^{\alpha K}/n+e^{-cK}\right).
\]
The first term bounds the initial $r$ cycles using
$(x+y)^2\le2x^2+2y^2$. Since $n\asymp\sqrt r\,e^{Cr}$,
the right side is exponentially small, proving the claims about
$W_\perp$ and absolute differences.

Finally, the count rule's test CE tends to
$\mathbb E h_2(a_J)>h_2(p)$ by concentration and CE optimality.
The first $K$ generated bits have this same limiting mean entropy
by the coupling, and every later prediction has entropy at least
$h_2(p)$ since $p\le g\le\bar p$. Its free entropy thus exceeds
$h_2(p)$ by $\Omega(r/n)$. Both entropies of the ordered rule
are $h_2(p)+O(\tau_r)$ by the single-stream result in
Appendix~\ref{app:window}. This proves the strict comparisons.

\subsection{Width and attention for interleaved attributes}
\label{app:route}

\paragraph{Information in a suffix.}
An ordered window of $k=mr+s$ bits, $0\le s<m$, contains $r$
observations of the next attribute and either $r$ or $r+1$ of the
others. With $I_r=H_r-rh_2(p)$ in the notation of
Section~\ref{sec:window}, its teacher information about all styles
is $(m-s)I_r+sI_{r+1}$ by independence. At the CE optimum each
attribute follows the single-style process with window $r$.
Consequently the largest within-prompt variance is attained at
\[
 k=\frac mC\left(\ln n-\tfrac12\ln\ln n+O_p(1)\right)
\]
when the prompt supplies enough cycles as in Theorem~\ref{th:warm}.
An extra token changes the optimum only when it reveals another
observation of the target attribute. The trained model can respond
to all positions.

\begin{proposition}[Selecting the right positions]\label{prop:route}
Let $m\ge2$ and let $K$ be the maximum raw suffix length. Define
$J$ as in Proposition~\ref{prop:representation}. A two-block
decoder of the same architecture, with $d\ge6$ and $2d\ge J+1$,
can achieve maximum logit error $\epsilon$ relative to the
ordered optimum simultaneously for all $k\le K$. In addition
to the scales of that construction it suffices to use an attention
score scale of order $O_p(m^2\ln(2K/\epsilon))$.

Take $K=mr$, prompts of length at least $K$, fixed $A_0$,
and $n\tau_r$ bounded above and away from zero uniformly in $m$
as $r$ grows. Every predictor with uniform logit error
$A_0/(r+1)$ or less has $W,W_\perp\asymp1$, with constants
independent of $m$. This includes rules that use
off-target bits. Thus width $O_p(1+\ln r)$ suffices at this
transition.
\end{proposition}

\begin{proof}
Extend $e,f,g$ of Proposition~\ref{prop:representation} with
orthonormal mean-zero vectors $u,v$. Add position
$u\cos(i\theta)+v\sin(i\theta)$ to the embedding at position $i$,
including the beginning token at $i=0$, where $\theta=2\pi/m$.
Each input $x_i$ has squared norm two, so a fixed rescaling
undoes the first normalization. Use the following three query
and key coordinates, absorbing the attention scaling into the
query and using a bias for its last coordinate,
\[
 Q_k=\beta\sqrt d\,(\cos((k+1)\theta),\sin((k+1)\theta),1),\qquad
 K_i=(\langle u-f,x_i\rangle,\langle v,x_i\rangle,
       \langle f,x_i\rangle).
\]
The query uses a fixed rotation. The beginning token and all
$i\ge1$ congruent to $k+1$ modulo $m$ receive equal maximal
scores. Every other score is smaller by at least
$\beta(1-\cos\theta)$. Project the values onto $e,f$.
If $t$ is the imbalance at the matching positions, before
normalization the attention average is
\[
 \frac{(t+\Delta)e+f}{1+\lfloor k/m\rfloor+D},\qquad
 |\Delta|\le D\le K\exp[-\beta(1-\cos\theta)].
\]
With output scale $A$ as in the earlier proof, the residual has
normalized $e$ coordinate $u(t)+O(K/A+D)$, where here
$u(t)=t/\sqrt{1+t^2}$. This follows by rescaling the residual by
$(1+\lfloor k/m\rfloor+D)/A$. The $f$ term keeps the norm away
from zero. The two interpolating layers give the same error
bound with an additional $O_p(D)$. The asserted scale makes
this as small a multiple of $\epsilon$ as required, since
$1-\cos(2\pi/m)\ge8/m^2$.

For the variance assertion, use independent uniforms for all
attributes and cycles. For each attribute separately bracket
the generated sequence by the two increasing single-stream
rules with logits shifted by $\pm A_0/(r+1)$. Starting from the
same prompt the coordinatewise ordering persists by induction
even if other streams affect the actual prediction.
By \eqref{eq:uniform-escape}, the lower process has probability
bounded below to finish above $1/2+\delta/4$ and the upper
process to finish below $1/2-\delta/4$. These statements hold
for every initial suffix since $n\asymp1/\tau_r$. The lower
process for one attribute and the upper process for another
use independent uniforms. Consequently either orientation of
a pair difference of size at least $\delta/2$ has probability
bounded below given the prompt. This proves both variance
bounds, using boundedness for the upper bounds.
\end{proof}

The position table still has $K+1$ rows and the query magnitude
can grow with $m$. Width alone does not count stored keys or
the precision of the attention computation. With $d=8$, $K=12$,
$\beta=64$ and the scales from Appendix~\ref{app:representation},
we checked all 8,191 suffixes at each combination of
$m=2,3,4,5$ and $p=.1,.15,.2$. The largest logit error was below
$9\cdot10^{-10}$ in double precision, both in a direct calculation
and in the decoder used for training.

\subsection{Testing a prediction without the trial initialization}
\label{app:lanes}

\paragraph{Forecast and baselines.}
The ordered population optimum uses separate streams. Does the
width effect in a trained network also reduce to $m$ independent
copies of the single-stream problem? We tested this prediction
against differentiating a single network through the interleaved
training sequences. Both forecasts start from the initialization
distribution. Neither uses the starting weights of any trial.

For $m=1,2,3$ draw fresh independent styles in each training
document. Each of its 15 bits copies the corresponding style
with independent flip probability $.15$. The input contains the
beginning token and the preceding bits, with learned absolute
positions. The network receives no attribute labels. We use the
architecture, batch size 128 and first 256 steps of the schedule
in Appendix~\ref{app:network-tests}. Initializations 171001--171064
supply the forecast. Initializations 172001--172080 supply the
validation runs, with common styles and noise across widths
and loads within an initialization. Thus each of 80 blocks
has three loads and two widths. We evaluate all 480 runs at
updates $32,64,128,256$. For each width, the initialization
within a block is identical across loads.

For the joint forecast use Appendix~\ref{app:transfer-time}
with separate running counts for each attribute in the integration
rule. At position $t$, suppose the next attribute has $s$ ones in
its $j$ prior reports. The conditional target is $g_j(s)$. Along
with the previous bit and position, the count vector determines
the branch masses. The same path splitting argument as in
Appendix~\ref{app:edge-rule} gives exact edge probabilities.
Using integer masses with denominator $2^m20^{15}$ yields
212, 564 and 1,334 weighted documents. We update the gradient
moments through both blocks at every step. Predictions are
averages of the resulting statistics over the 64 initialization
pairs. The first baseline predicts zero width effect. The
second uses the single-stream width forecast with
$\lfloor k/m\rfloor$ visible reports at the same checkpoint and
number of cycles. This retains the loss of history per attribute
but omits interference during learning and generation.

\paragraph{Evaluation.}
Prompts are 14 bits long. For every decision the model receives
the beginning token and its latest $k$ bits with positions reset.
For $k=4,6,8,9$ we sum over every suffix and propagate moments
up to 128 complete cycles. The checkpoints, windows and five
cycle counts $8,16,32,64,128$ give 80 cells per load. For each
cell we use the mean per-attribute conditional variance $W$,
the variance $U$ after pooling bits and the contrast variance
$W_\perp$ of Appendix~\ref{app:periodic}. We write $V$ for the
mean per-attribute unconditional variance and $A$ for mean
absolute distance from $1/2$. $S$ averages squared conditional
sign means given the prompt, and $C$ averages within-attribute
conditional covariance of distinct reports as in
Section~\ref{sec:measure}. Thus $4nW=1-S+(n-1)C$.

For a suffix, let $h_b$ be the vector of conditional expected
future counts after the choice $b$, and let $e_j$ be a unit
vector for the current attribute. The conditional variance
recursion adds
$q(1-q)\|e_j+h_1-h_0\|^2$ to the expected trace of future
count covariance, where $q$ is the probability of one.
For $U$ use the square of the sum of the coordinates instead.
The score $A$ uses the full count distribution at each attribute.
The archive checks all moments by a separate recursion on raw
second moments and verifies $A$ in the opposite time direction.

\paragraph{Primary test.}
We fixed the test plan before forecasting, saved the predicted
logits and curves, and then trained. These stages have local
digests. Write $Y_{sc}$ for the measured width-four minus
width-32 gap in $W$ in seed block $s$ and cell $c$. For each
control $b_c$ and joint forecast $f_c$ test a positive mean of
\[
 T_s=\frac1{80}\sum_c[(b_c-Y_{sc})^2-(f_c-Y_{sc})^2].
\]
Use one-sided paired Student tests over the 80 blocks and Holm
adjustment over the four tests. The intervals below are two-sided
pointwise 95\% intervals. The last column resamples both the
forecast and validation blocks independently 10,000 times and
recomputes the mean improvement. Entries are scaled by $10^6$.

\begin{center}\small
\begin{tabular}{clrrrr}
\toprule
$m$ & Control & Gain & Paired interval & Wins & Two-sample interval\\
\midrule
2 & Zero &314&$[288,340]$&79&$[287,339]$\\
2 & Separate &213&$[199,226]$&80&$[192,235]$\\
3 & Zero &165&$[151,180]$&79&$[150,179]$\\
3 & Separate &485&$[470,500]$&80&$[444,528]$\\
\bottomrule
\end{tabular}
\end{center}

All four adjusted $p$-values are below $2\cdot10^{-36}$,
conditional on the saved forecasts. The 80 cells within a block
reuse the same networks. To measure accuracy of the average
effect, the next table uses root mean squared error against the
average width gap over validation blocks, in units of $10^{-3}$.

\begin{center}\small
\begin{tabular}{crrrrrrrrr}
\toprule
&\multicolumn{3}{c}{$W$ gap}&\multicolumn{6}{c}{Other gaps, joint forecast}\\
\cmidrule(lr){2-4}\cmidrule(lr){5-10}
$m$ & Zero & Separate & Joint & $S$ & $C$ & CE & $H$ & $V$ & $W_\perp$\\
\midrule
1&21.52&---&1.31&9.21&5.17&3.13&4.42&2.27&---\\
2&17.89&14.80&2.51&13.34&10.71&6.25&11.68&2.47&1.51\\
3&12.99&22.10&1.82&11.89&8.22&18.58&24.57&2.33&4.12\\
\bottomrule
\end{tabular}
\end{center}

All 80 measured mean $W$ gaps were negative at each of $m=2,3$.
A constant negative sign therefore suffices on that grid. As a
retrospective scale check, even fitting the best constant directly
to those measured gaps gives errors $8.37,8.56$ in the same units.
Fitting additive effects of step, window and length gives
$4.98,3.51$. Allowing all two-way interactions fitted to the same
data lowers these to $1.33,1.01$, below the prospective errors.

\paragraph{Two supplementary tests.}
After seeing the forecasts and before training, we recorded two
sets of directional predictions. In each set test all directions
jointly by the maximum one-sided paired Student $p$-value, then
apply Holm to the two maxima. With $k=6$ and 16 cycles at step
256, we predicted higher CE and free entropy together with
smaller $W,W_\perp,A$ at both loads. All ten directions held
(adjusted $p<2.01\cdot10^{-37}$). The table gives
forecast and observation for each gap. CE and $H$ use bits per
token.

\begin{center}\small
\begin{tabular}{clrrrrr}
\toprule
$m$& & CE & $H$ & $W$ & $W_\perp$ & $A$\\
\midrule
2 & Forecast & .0854&.0984&$-.0261$&$-.0388$&$-.0750$\\
  & Observed & .0845&.1040&$-.0235$&$-.0407$&$-.0734$\\
3 & Forecast & .1081&.1072&$-.0252$&$-.0363$&$-.0564$\\
  & Observed & .1312&.1304&$-.0273$&$-.0377$&$-.0661$\\
\bottomrule
\end{tabular}
\end{center}

\begin{figure}[htbp]
\centering\includegraphics[width=\linewidth]{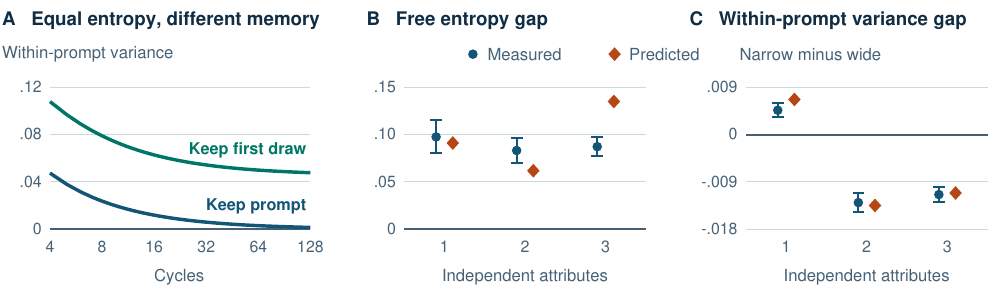}
\caption{(A) Two CE-optimal readers at the same information budget,
$p=.15$. (B,C) Width 4 minus width 32 after 128 updates, using
nine tokens of context and 32 cycles. Bars show pointwise 95\%
intervals over 80 paired training seeds. Entropy is in bits per token.}
\label{fig:load}
\end{figure}

In the second comparison (Figure~\ref{fig:load}) both the entropy
and CE gaps were positive at every load, while the $W$
gap switched sign between one and two attributes (nine directions
together, adjusted $p=2.31\cdot10^{-5}$). This fixes the number
of cycles. As a retrospective check, fixing total output at 36
tokens gives $W$ gaps $+.00415,-.01272,-.01252$ for $m=1,2,3$.
Changing load at fixed training length changes both the number
of independent styles and how many past reports belong to each.

The sign change comes from how repeated reports move together.
For signs, let $S$ average squared conditional means given the
prompt and $C$ average the conditional covariance between distinct
reports of the same attribute. Then
\[
 4n\Delta W=-\Delta S+(n-1)\Delta C .
\]
At one attribute both terms favor the narrow model, contributing
$+.138$ and $+.459$. At two attributes the first still contributes
$+.034$, while the second becomes $-1.690$.

\paragraph{Which variation disappears?}
The width gap in $U$ was only $-.00221$ for three attributes
at the first comparison, compared with $-.02735$ in $W$.
Correlated movements of distinct attributes can mask the loss.
For instance with $m=3,k=9,n=32$, replacing the optimal ordered
reader by the optimal count reader raises $U$ from $.01883$ to
$.02484$ while $W_\perp$ falls from $.05648$ to $.00640$. This
finite example uses exact population recursions. The learned
networks need not implement either optimum.

\paragraph{Reversal timing.}
For each load and score we compared 16 curves over integer
lengths 1 to 128, locating the first positive-to-nonpositive
crossing by linear interpolation. The table counts sign errors
out of 2,048, missing downward crossings for forecast and trial,
and curves where both crossings exist. Errors in cycles use
only these common cases.

\begin{center}\small
\begin{tabular}{ccrrrrr}
\toprule
$m$ & Score & Wrong signs & Missing & Common & Mean error & MAE\\
\midrule
1&$W$&64&1 / 1&15&$-.28$&4.71\\
2&$W$&21&0 / 0&16&$+.68$&1.16\\
3&$W$&4&0 / 0&16&$+.20$&.25\\
2&$W_\perp$&246&0 / 2&14&$+1.18$&1.35\\
3&$W_\perp$&378&4 / 7&9&$-.03$&.18\\
\bottomrule
\end{tabular}
\end{center}

The three-attribute contrast shows the cost of conditioning on
existing roots. At step 128 the forecast incorrectly supplied a
downward crossing for windows 4, 6 and 9, accounting for 377
of 378 sign errors. At step 32 and window 8 both contrast curves
crossed down and back up. For one attribute at step 256 and
window 6 the predicted $W$ gap changed sign three times and the
measured gap once. All other curves in the table changed sign at
most once. For context, the measured $W$ crossings for two and
three attributes all came before cycle seven, while one-attribute
crossings extended to cycle 98.

\paragraph{Which component changes during training?}
The preceding trials suggested that the width gap changes its
composition. Write $W=U+(W-U)$, where $U$ measures movement of
the pooled frequency and $W-U$ measures variation around that
average. For differences from width 32 to width 4 put
$G=\Delta W-2\Delta U$. When $\Delta W<0$, a positive $G$ means
that the pooled term accounts for more of the drop. A negative
$G$ means that contrasts between attributes account for more.

We identified this pattern retrospectively in the 80 blocks.
Before a fresh test we recorded the six directions below.
We used 64 new blocks (initializations 173001--173064), each
with two loads and two widths, for 256 additional models. We
kept the architecture, schedule, noise and document couplings
fixed. Within each block we averaged equally over the same
40 settings at both checkpoints, crossing two or three attributes
with four windows and five answer lengths.

At both checkpoints we predicted $\Delta W<0$. We predicted
$G>0$ after 128 steps and $G<0$ after 256. To remove the direct
variation of individual tokens, we repeated the two $G$ predictions
using $W_o=W-(1-S)/(4n)$ and $U_o=U-(1-S)/(4mn)$.
These subtractions remove the diagonal of each conditional
covariance sum. All six directions held, with maximum one-sided
paired $t$-test $p=5.18\cdot10^{-22}$ across blocks.
The table reports means and pointwise 95\% intervals.
\begin{center}\small
\begin{tabular}{rrrrrl}
\toprule
Step & $\Delta W$ & $\Delta U$ & $\Delta(W-U)$ & $G$ & Interval for $G$\\
\midrule
128 & $-.00744$ & $-.00734$ & $-.00011$ & $+.00723$ & $[.00624,.00823]$\\
256 & $-.01682$ & $-.00140$ & $-.01542$ & $-.01402$ & $[-.01471,-.01334]$\\
\bottomrule
\end{tabular}
\end{center}
The 40 cell means all showed the switch, including after diagonal
removal. They share training runs. The earlier AdamW forecast
gave mean $G$ of $+.00317$ and $-.01163$. It matched the sign
in 31 of 40 settings at step 128 and 39 of 40 at step 256.
Thus the head analyzed below isolates a source of variation that
matters early, while the later width gap depends mainly on
differences among attributes.

\subsection{Width under bounded projection norms}\label{app:widthcost}

How wide must a decoder be to improve on a fair coin by a fixed
amount? Use the cyclic source of Appendix~\ref{app:periodic} with
$m\ge2$, $a=1-2p$, and a true suffix of $k\ge m$ bits preceded by
a beginning token. Use the architecture of
Proposition~\ref{prop:representation}, allowing any fixed number
$L\ge2$ of blocks. Bound all Euclidean operator norms of the
projections, feedforward matrices and readout, and all coordinatewise
normalization gains, by a constant. Bound the Euclidean norm of each bias and
each token or position vector by that constant times $\sqrt d$.
The normalization stabilizer $\xi>0$ is fixed. Attention scores
are dot products divided by $\sqrt d$.

\begin{theorem}[Width needed for a fixed CE gain]\label{th:widthcost}
For every fixed $0<\delta\le a^4/(4\ln 2)$ and sufficiently
large fixed norm bounds, the smallest width giving test CE at most
$1-\delta$ bits is of order $\ln^2 m$, uniformly in $k\ge m$.
One set of weights suffices for all these lengths up to any chosen
maximum. For $k=mr$ with $r\to\infty$ and $r\le\ln m$, weights
chosen for $r$ at the same order of width attain uniform logit
error $O_p(1/r)$ against the ordered optimum.
\end{theorem}

\begin{proof}
\emph{Influence of a whole attribute.}
We adapt the softmax influence argument of \cite{hahn} to all
previous reports of the next attribute at once. Number the inputs
from $1$ through $N=k+1$, beginning token first. Let $D_i$ be
the distance between two residual vectors at position $i$, and
$(TD)_i=i^{-1}\sum_{j\le i}D_j$. A block gives the coordinatewise
bound
\[
 D'\le C\sqrt d\,e^{C\sqrt d}(I+T)D .
\]
Indeed normalization is $C$-Lipschitz with output norm at most
$C\sqrt d$. The scores are bounded by $C\sqrt d$ in absolute
value and change by at most $C(D_i+D_j)$. Interpolate scores
and values linearly. Each attention weight $\alpha_j$ in row $i$
is at most $e^{C\sqrt d}/i$. The derivative of the weighted value
$\bar V$ is $\sum_j\alpha_j[\dot V_j+\dot s_j(V_j-\bar V)]$
for scores $s_j$. This gives the bound since the residual
feedforward map has bounded Lipschitz constant. Constants $C$
may change from line to line.

Write $w$ for the indicator of indices $N+1-hm\ge2$, $h\ge1$.
These are the relevant reports, with $w_N=0$.
Since $(Tw)_i\le1/m+1/i$, the harmonic sum bound gives
$(T^q w)_N\le1/m+(1+\ln N)^{q-1}/N$ by induction for $q\ge1$.
For $N\ge m$ this is at most $C_q(1+\ln m)^{q-1}/m$.
Couple prefixes conditional on opposite values of the next
attribute's hidden sign using common uniforms. Only marked bits
can disagree, each with probability $a$. Initially
$\mathbb E D\le Ca\sqrt d\, w$. Expanding $(I+T)^L$ and applying
the final normalization and readout bounds gives, for logit $z$
and target sign $Y$,
\[
 1-\mathrm{CE}\le \frac{\mathbb E[Yz]}{2\ln 2}
 \le C a^2 d^{(L+1)/2}e^{C\sqrt d}
       \frac{(1+\ln m)^{L-1}}{m}.
\]
The first inequality is the tangent bound for logistic loss.
For the second, $\mathbb E[Yz]$ is $a/2$ times the difference
between the two conditional mean logits. A fixed gain therefore
requires $\sqrt d\ge c\ln m$ for large $m$.

\paragraph{Selecting one phase.}
Use $d$ a sufficiently large constant times $\ln^2(2m)$.
With $s=\lceil 8\ln(2m)\rceil$, form unit position codes $c_i$
from $s$ cosine and sine pairs at angles $2\pi\omega_j i/m$,
divided by $\sqrt s$. Choose the integer frequencies independently
and uniformly modulo $m$. For each nonzero displacement modulo $m$,
the dot product averages $s$ independent centered cosines.
Hoeffding's inequality bounds the chance any off-phase dot
product exceeds $1/2$ by $(m-1)e^{-s/8}<1$.
Fix a successful choice. A common orthogonal rotation
sends $c_i$ to $c_{i+1}$.

Use unit gains and zero offsets for normalization. Use mean-zero Euclidean unit axes in mutually orthogonal subspaces
for codes, symbols and three position tags (beginning, first bit,
remaining bits). Add the code, signed symbol axis and tag, each
scaled by $\sqrt{d/3}$. The beginning token has its own symbol
and code axes. The first normalization is a constant rescaling.
Projecting queries onto the rotated code and keys onto the code
gives scores $\sqrt d\,c_{i+1}^{\top}c_j$ for bits $j\le i$,
now numbering bits from one. Give the beginning token score
$3\sqrt d/4$ using one extra key coordinate and a query bias.
All these projections have bounded norms.

At the last row, $r=\lfloor k/m\rfloor$ bits have maximum score.
The attention average $u$ of signs, with zero beginning value,
differs from the target-stream average $x$ by at most
$2(k+1)e^{-\sqrt d/4}/r\le4m e^{-\sqrt d/4}$.
Write $\lambda\sqrt d\,u$ on a fresh axis, disabling all later
updates. A linear readout after normalization can give
$z=a^2u/\sqrt{1+\lambda^2u^2/(1+\xi)}$.
Take $\lambda>0$ small and the width constant large enough that
$|z-a^2 x|\le a^4/4$. Since $\mathbb E[Yx]=a^2$ and $|z|\le a^2$,
the upper bound $\ln 2-Yz/2+z^2/8$ for the loss in nats gives
the claimed gain.

\paragraph{Resolving the count at the variance peak.}
Now fix $k=mr$ and $r\le\ln m$. The second attention layer
amplifies the count before the feedforward layer interpolates
the optimal logits. Write $A=1+\xi$ and $t=rx$. Set
$\lambda=1/\sqrt r$ above. In units of $\sqrt d$, the new axis
then has coordinate $u_t=t/r^{3/2}$ at the last position and
zero at the beginning and first bit, up to exponentially small
errors. At the first bit the beginning score beats every bit score.

Use the first two tags as keys in the second block. Give these
positions scores
\[
 \frac{\sqrt d\ \pm\ r u_t}{\sqrt{A+u_t^2}},
 \qquad\text{and values}\qquad \pm\sqrt d\,r^{-1/4}
\]
on another fresh axis. All other keys and values are zero.
Indeed the two keys can be $\sqrt d(1,\pm1)$, and the query
reads the last tag and the first new axis, multiplying the latter
by $r/\sqrt d=O(1)$. Thus the second new coordinate in units
of $\sqrt d$ and its normalized version are
\[
 b_t=r^{-1/4}\tanh\!\left(\frac{r u_t}{\sqrt{A+u_t^2}}\right),
 \qquad v_t=\frac{b_t}{\sqrt{A+u_t^2+b_t^2}} .
\]
Here we omit leakage of order $O(e^{-c\sqrt d})$. Both selected sets are separated from the discarded keys by at least a fixed multiple of $\sqrt d$ at the
rows used, $k=mr$, and the width constant can absorb the factor
$k+1$. Subsequent maps on the displayed coordinates amplify these
errors by at most polynomial factors in $d$.

Use two GELU units to subtract $\sqrt{dA}\,v_t$ on the second
axis via $\mathrm{GELU}(y)-\mathrm{GELU}(-y)=y$. Its remaining
coordinate in units of $\sqrt d$ is
$O(|b_t|(u_t^2+b_t^2))=O(r^{-3/4})$.
On a fresh readout axis interpolate $\sqrt A\,z(j)$ at $v_j$
for integers $|j|\le J=\lceil1+2\ln(r)/\ell\rceil$, using the
optimal logits and $\ell$ of Appendix~\ref{app:representation}.
Extend by constants. Consecutive knots have spacing at least
$c r^{-3/4}$, and every other integer input with $|t|\le r$ lies outside the
knots by at least that distance. Indeed replacing $A+u_t^2$
by $A$ in both denominators changes $v_t$ by $O(r^{-5/4})$
uniformly, since $|y|\operatorname{sech}^2 y$ is bounded.
The resulting function is increasing with derivative of order
$r^{-3/4}$ on $[-J-1,J+1]$.

Replace each hinge $(v-v_j)_+$ by
$\mathrm{GELU}(S(v-v_j))/S$ with $S=r^{7/8}$. At its own knot
the error is zero. At every other integer input the Gaussian
tail gives error $O(e^{-c r^{1/4}}/S)$. Slope jumps are
$O_p(r^{3/4})$. Thus the input and output matrix norms for
these units are at most $O_p(\sqrt J S/\sqrt d)$ and
$O_p(\sqrt J r^{3/4}/S)$, both bounded, and the bias norm is
$O_p(\sqrt J S)=O_p(\sqrt d)$. The extension costs $O_p(r^{-2})$
by the exponential tail of $z(j)$. The $2J+1$ hinges and two subtraction units fit in $2d$.
The added readout coordinate has bounded Euclidean magnitude.
The final normalization therefore divides it by
$\sqrt A+O(1/r)$. Reading that axis proves the uniform bound.
\end{proof}

At $n\tau_r\asymp1$, Proposition~\ref{prop:route} now yields
$W,W_\perp\asymp1$ with these norm bounds. The position table
and attention cache still grow with context length.

\subsection{A width threshold for feedback}\label{app:activation}

The previous width bound concerns prediction on data. To analyze
free generation, consider a family in which
we can solve for the optimal scores and output gain
as the number of attributes grows. The model has the full causal mask.
We restrict one head to positional scores and signed values.
This isolates what happens when many individually weak distractors
affect the same prediction.

\paragraph{An attention head with a bounded score range.}
Use a window of $m$ and a true prompt of one cycle. Work in signs.
The suffix at each teacher decision contains one independent fair
sign from each stream. Only the oldest sign $X_1$ predicts the
target $Y$, with $\mathbb E[Y\mid X]=a^2X_1$ for $a=1-2p$.
Put $\gamma=\exp(\sigma\sqrt d)$ for a fixed $\sigma>0$.
After a common score shift let the exponentiated scores of the $m$
bits be $u_i\in[1,\gamma]$ and that of the beginning token be one.
For a scalar gain $b$ the sign mean is
\[
 D=\frac{\sum_i u_i X_i}{1+\sum_i u_i},\qquad
 v(x)=\frac{x}{\sqrt{1+x^2/(1+\xi)}},\qquad
 \mu=\tanh(bv(D)).
\]
The logit is $2b v(D)$. The stabilizer $\xi>0$ is fixed.

This is a subfamily of the two-block architecture in
Appendix~\ref{app:representation} at $d\ge6$. Use five mutually
orthogonal, mean-zero axes of length $\sqrt d$. The bit contributes
its sign on one axis, or the beginning token contributes one on
a second axis. On two further axes put a unit position code whose
first coordinate is $2\ln(u_i)/(\sigma\sqrt d)-1$. Scale both the
symbol and position contributions by $1/\sqrt2$. The first
normalization is a constant rescaling. A constant query of length
$\sqrt d$ and collinear keys with signed amplitude
$(\sigma\sqrt d/2)$ times that first position coordinate give the
specified relative scores. Write the attention average of the
signs on the fifth axis, with zero beginning value. Disable all
remaining updates. Final normalization and a linear map give the
displayed logit. Operator norms are bounded for bounded $b$.
All positions are reset at each window, as in the trained tests.

\paragraph{What CE selects.}
For any fixed $d,\sigma,p$ and all sufficiently large $m$,
population CE is minimized over these score vectors and all
scalar gains by putting $u_1=\gamma$ and every other $u_i=1$.
Let $b_m$ denote the optimal gain at those scores. Then, in bits,
\begin{equation}\label{eq:gain-fit}
 b_m=\beta+O(m^{-1}),\qquad
 \beta=a^2\gamma,\qquad
 L=H_{\rm teacher}=1-\frac{\beta^2}{2m\ln 2}+O(m^{-2}) .
\end{equation}
Here $H_{\rm teacher}$ averages the model entropy on teacher
prefixes. The scores in the numerical test are set to this
extreme pattern at every finite $m$, and we solve for $b_m$.

\begin{proof}
Write $Z=1+\sum_i u_i$, $w_i=u_i/Z$, $s=\sum_i w_i^2$.
Uniformly, $w_i,s\asymp1/m$ and $\mathbb E D^4=O(m^{-2})$.
The CE in nats is
\[
 \ln2+\mathbb E[\ln\cosh(bv(D))-a^2 X_1 b v(D)] .
\]
It is strictly convex in $b$. On bounded intervals its derivative
is $bs-a^2w_1+O(m^{-2})$, since
$\mathbb E X_1v(D)=w_1+O(m^{-2})$ by differencing in $X_1$ and
using $v'(x)=1+O(x^2)$. Bracketing the zero gives
$b=a^2 w_1/s+O(m^{-1})$ uniformly, positive and bounded away
from zero. At the zero the CE equals the mean model entropy
because their difference is $b$ times this derivative.

At the optimizing gain the derivative of the minimized CE
in $u_j$, multiplied by $Z/b$, equals
\[
 \mathbb E[(\mu-a^2X_1)v'(D)(X_j-D)] .
\]
The term containing $D$ outside the derivative is $O(m^{-3/2})$
since $D v'(D)-v(D)=O(|D|^3)$ and the gain derivative vanishes.
For $j=1$ the remaining term tends uniformly to $-a^2$.
For $j\ne1$ it is $b w_j+O(m^{-3/2})>0$. Indeed
$\mu v'(D)=bD+O(|D|^3)$, and differencing $v'$ in both
$X_1,X_j$ gives $|\mathbb E X_1 X_j v'(D)|=O(w_1w_j)$ by its
bounded second derivative. This proves the score choice.
Substitution into the gain and loss expansions gives
\eqref{eq:gain-fit}.
\end{proof}

\paragraph{What the model generates.}
Index the prompt by $1-m,\ldots,0$ and predict signs $X_t$
for $1\le t\le mn$. The rule on its own history has mean
\[
 Y_t=\frac1m\sum_{j=1}^m X_{t-j},\qquad
 D_t=\frac{mY_t+(\gamma-1)X_{t-m}}{m+\gamma},\qquad
 \mu_t=\tanh(b_m v(D_t)).
\]
The extra weight on the right address improves prediction on data.
Once the model feeds its outputs back, the common window average
$Y_t$ can drive every address in the same direction.
Use $H$ for free entropy, $A$ for the average expected absolute
distance of frequencies from $1/2$ and $W,V,U,S,C$ as in
Appendix~\ref{app:lanes}. Write $\phi(x)=1-h_2((1+x)/2)$.

\begin{theorem}[Growth of a common fluctuation]\label{th:feedback}
Let $m,n\to\infty$. If $\beta\le1$ then $H\to1$ and
$W,V,U,A,S,C\to0$ for any growth of $n$. If $\beta>1$ let
$n/\ln m\to c\in(0,\infty)$. Define $\rho>0$ and $y_*>0$ by
\[
 \beta\int_0^1 e^{-\rho u}\,du=1,\qquad
 f(y)=\tanh(\beta v(y)),\qquad f(y_*)=y_* .
\]
With $c_0=1/(2\rho)$, $F=(1-c_0/c)_+$ and
$r=(2/\pi)\arcsin(1-\rho/[2\beta(\beta-1)])$,
\begin{align*}
 1-H&\to F\phi(y_*), & 2A&\to F y_*, &4V&\to F^2 y_*^2,\\
 S&\to F y_*^2 r, &
 C,\ 4W,\ 4U&\to F^2 y_*^2(1-r), &W_\perp&\to0 .
\end{align*}
\end{theorem}
\begin{proof}
We first locate the time at which the window mean leaves a
neighborhood of zero. We then identify its sign by comparing two
continuations of the same prompt. This second step determines how
much of the variation survives conditioning on the prompt.

Write $B_m=b_m m/(m+\gamma)$ and
\[
 X_t=B_mY_t+e_t+\eta_t,\qquad
 \eta_t=X_t-\mu_t,\qquad e_t=\mu_t-B_mY_t .
\]
For prompt indices set $Y_t=\mu_t=e_t=0$ and $\eta_t=X_t$.
Revealing the prompt sequentially makes all the $\eta_t$ bounded
martingale differences with second moments at most one.
Uniformly in the history, for $t\ge1$,
\[
 |\mu_t|\le B_m|Y_t|+O(m^{-1}),\qquad
 |e_t|=O(m^{-1}+|Y_t|^3).
\]
Indeed the oldest token contributes an extra $O(m^{-1})$ to
$D_t$, and both nonlinearities are odd with derivative one at zero.

\paragraph{Small means.}
For $\beta\le1$ let $u=\sup_{t\ge1}\mathbb E Y_t^2$.
For some $0<\kappa<1/2$ we have
$\tanh^2 x\le x^2-\kappa x^4$ on $[-1,1]$.
Since $|v(x)|\le |x|$ and $b_m\to\beta$,
Jensen's inequality and monotonicity of $s-\kappa s^2$ on $[0,1]$
give $\sup_t\mathbb E\mu_t^2\le u-\kappa u^2+o(1)$.
By orthogonality the $L^2$ norm of the average of the last $m$
innovations is at most $m^{-1/2}$. Hence
$\sqrt u\le m^{-1/2}+\sqrt{u-\kappa u^2+o(1)}$ and $u\to0$,
uniformly over horizons.

Now let $\beta>1$. The kernel mass
$\beta\int_0^1 e^{-\lambda x}\,dx$ decreases strictly from
$\beta$ to zero, giving the unique root $\rho$ at mass one.
For $n=O(\ln m)$, with probability tending to one, every sum of
$m$ consecutive innovations up to time $nm$ has absolute value
at most $\sqrt m\ln m$ by the bounded martingale difference
inequality and a union bound. On this event, for any fixed
$\lambda>\rho$,
\[
 |Y_t|\le C_\lambda m^{-1/2}\ln(m)\exp(\lambda t/m).
\]
Indeed, bounding each term of the window by the preceding
estimate for $|\mu_s|$ plus the summed innovations gives the
induction since $(B_m/m)\sum_{j=1}^m e^{-\lambda j/m}$
stays strictly below one. Taking $\lambda$ sufficiently close to
$\rho$ from above, for any fixed $\epsilon>0$,
$Y_t$ and $\mu_t$ tend to zero in probability uniformly up to
$(c_0-\epsilon)m\ln m$ or the end of the answer, whichever comes
first. For $c\le c_0$ this covers a fraction tending to one
as $\epsilon\downarrow0$.

\paragraph{Which sign grows?}
Suppose $c>c_0$. Set $T=m\lfloor(\ln m)/(8\rho)\rfloor$.
Taking $\lambda=2\rho$ above gives
$\max_{t\le T}|Y_t|\le C m^{-1/4}\ln m$ with probability tending
to one. In particular $\sqrt m\max_{t\le T}|e_t|\to0$ in probability.
Let $R>1$ solve $(B_m/m)\sum_{j=1}^m R^{-j}=1$ for large $m$.
By monotonicity and Riemann sums, $m\ln R\to\rho$.
Define
\[
 w_i=\frac{B_m}{m}\sum_{j=1}^{m-i}R^{-j}\quad(0\le i\le m),
 \qquad L_t=\sum_{i=0}^{m-1}w_i X_{t-i}.
\]
Since $w_0=1$, $w_m=0$ and $Rw_{i-1}=B_m/m+w_i$,
$L_t=R L_{t-1}+\eta_t+e_t$. Summing and using
$\sum_{s\ge1}R^{-s}=O(m)$ gives
\[
 G_m=\frac{R^{-T}L_T}{\sqrt m}
   =\frac{L_0}{\sqrt m}
    +\frac1{\sqrt m}\sum_{s=1}^T R^{-s}\eta_s
    +o_{\mathbb P}(1).
\]
At each step use a fresh uniform draw for both a fair sign and
the actual sign, by thresholding at their respective probabilities.
The difference of the fair sign and
$\eta_s$ is a martingale difference with second moment at most
$2\mathbb E|\mu_s|=o(1)$ uniformly through $T$. Since
$m^{-1}\sum_{s=1}^T R^{-2s}\to1/(2\rho)$, substituting the fair
signs changes $G_m$ by $o_{\mathbb P}(1)$.

The two terms are now independent weighted sums of fair signs
with maximum coefficient $O(m^{-1/2})$.
The weights $w_i$ converge uniformly to
$w(i/m)$ where $w(x)=\beta(1-e^{-\rho(1-x)})/\rho$.
By the central limit theorem for bounded triangular arrays the prompt and continuation terms
converge to independent centered Gaussians of variances
$v_p=\int_0^1 w(x)^2\,dx$ and $v_q=1/(2\rho)$.
Integration using $e^{-\rho}=1-\rho/\beta$ gives
$v_p+v_q=\beta(\beta-1)/\rho^2$.
For two independent continuations of one prompt only the first
Gaussian is shared. Thus for $\sigma_m=\operatorname{sign}G_m$
(break ties arbitrarily) the limiting expected sign product is
$r$. Indeed the two limiting linear forms have unit directions
at angle $\arccos(v_p/(v_p+v_q))$, and rotational symmetry gives
disagreement probability equal to this angle divided by $\pi$.

\paragraph{Agreement across a whole window.}
To pass from $G_m$ to all recent means, put
$J_t=\sqrt m R^{-t}Y_t$ and $p_j=B_mR^{-j}/m$. Then
\[
 J_t=\sum_{j=1}^m p_j J_{t-j}+N_t,\qquad
 N_t=\frac{R^{-t}}{\sqrt m}\sum_{j=1}^m(\eta_{t-j}+e_{t-j}).
\]
The $p_j$ sum to one and are at least $a_0/m$ for a fixed
$a_0>0$. On each block of $m$ consecutive indices the range
(maximum minus minimum) of $J$ is at most
\[
 (1-\delta)\,(\text{preceding range})+
 2\exp(B_m)\max_{\text{block}} |N_t|
\]
for some fixed $\delta>0$. To see this, first set the forcing in
the new block to zero. Each value averages the preceding block
by jumping backwards with probabilities $p_j$ until reaching it.
From the first half of the new block each of the last
$\lfloor m/4\rfloor$ preceding sites has direct probability at
least $a_0/m$. From the second half, two jumps via the first
$\lfloor m/2\rfloor$ new sites give probability at least
$\lfloor m/2\rfloor a_0^2/m^2$ per such site. The shared mass
contracts the range. Restoring the forcing, induction using
$p_j\le B_m/m$ bounds its effect at position $i$ by
$(1+B_m/m)^{i-1}\max_{\text{block}} |N_t|$.

Through $T$, the maximum forcing in block $k$ starting at
$(k-1)m+1$ is at most $2\ln(m)R^{-(k-1)m}$ with probability
tending to one, by the preceding bounds. Starting from zero
range, iteration gives range $o_{\mathbb P}(1)$ on the block
ending at $T$, since $T/m$ grows proportionally to $\ln m$
and both geometric factors stay below one by fixed margins.
Substitution in $L_T$ gives
\[
 G_m=\frac{B_m}{m}\sum_{i=0}^{m-1}w_iR^{-i}J_{T-i}
       +o_{\mathbb P}(1).
\]
Here the innovation contribution has second moment at most
$R^{-2T}$ by orthogonality, and the error contribution vanishes
by the bound on $e_t$. The coefficients sum to a positive limit.
Since $R^m\to e^\rho$ and the limiting Gaussian has no atom at
zero, with probability
arbitrarily close to one for sufficiently small fixed $d_0>0$,
\[
 \sigma_m Y_t\ge d_0 R^T/\sqrt m\qquad(T-m<t\le T).
\]

\paragraph{Growth and saturation.}
Choose $0<\lambda<\rho$ close to $\rho$ and $1<b<\beta$ with
$b\int_0^1 e^{-\lambda x}\,dx>1$.
For small fixed $h>0$ consider the lower bounds
\[
 q_t=\min\{h,d_0R^T m^{-1/2}\exp(\lambda(t-T)/m)\},
 \qquad t>T-m .
\]
Whenever $\sigma_m Y_t\ge q_t$ we have
$\sigma_m\mu_t\ge b q_t$ for all sufficiently large $m$.
Indeed the increasing map $x\mapsto\tanh(b_m v(mx/(m+\gamma)))$
has slope strictly greater than $b$ on $[0,h]$ uniformly for
large $m$, and the extra oldest-token term costs $O(m^{-1})$.
The minimum bound $q_t$ dominates $m^{-1/2}\ln m$ since
$R^T=m^{1/8+o(1)}$. Starting with the block ending at $T$,
induction therefore gives, for $t>T$,
\[
 \sigma_m Y_t\ge\frac b m\sum_{j=1}^m q_{t-j}
                   -m^{-1/2}\ln m
 \ge q_t ,
\]
using $q_{t-j}\ge q_t e^{-\lambda j/m}$ and the strict kernel
inequality. The cap is reached by
$(1/(8\rho)+3/(8\lambda)+o(1))m\ln m$. The coefficient can be
made arbitrarily close to $c_0$.

The ratio $f(x)/x$ decreases strictly for $x>0$, from $\beta$
to a value below one at $x=1$. Thus $f$ has a unique positive
fixed point $y_*$ and iteration from $h$ and $1$ converges to
it for $h$ small. Once a full oriented window lies in
$[l,u]$ with $f(l)>l$ and $f(u)<u$, the next block lies in
$[f(l)-o(1),f(u)+o(1)]$ by induction, using uniform convergence
of the mean rule to $f$ and the innovation bound. Applying this
for any fixed number of blocks and then increasing that number
shows that $\sigma_m Y_t$ and $\sigma_m\mu_t$ converge to $y_*$
uniformly in probability after $(c_0+\epsilon)m\ln m$ for any
fixed $\epsilon>0$. The initial probability loss can be made
arbitrarily small by taking $d_0$ small.

\paragraph{Conditional and pooled moments.}
Let $I_t$ indicate $t>c_0m\ln m$. The small-mean and saturation
estimates, boundedness and $\epsilon\downarrow0$ give
\[
 \frac1{mn}\sum_{t=1}^{mn}
   \mathbb E(\mu_t-\sigma_m y_* I_t)^2\longrightarrow0 .
\]
For $c\le c_0$ or $\beta\le1$ use zero for the approximating
term, with the latter case valid for any $n\to\infty$.
The late fraction tends to $F$ when $\beta>1$.
Continuity gives $1-H\to F\phi(y_*)$. For two continuations
sharing the prompt, $S$ averages the products of the two means
at each position in expectation. Hence $S\to F y_*^2 r$.

Each attribute has late fraction within $1/n$ of the overall
fraction. Its average innovation has second moment at most $1/n$.
By Jensen's inequality the sign frequencies $2M_j-1$ therefore
approach $\sigma_m F y_*$ in mean square averaged over $j$,
as does their pooled mean. This gives $2A\to F y_*$ and
$4V\to F^2 y_*^2$. Subtracting the expected product across two
continuations from the second moment gives
\[
 4W,\ 4U\longrightarrow F^2y_*^2(1-r),\qquad
 W_\perp\longrightarrow0 .
\]
Finally $4nW=1-S+(n-1)C$ yields $C\to F^2 y_*^2(1-r)$.
All displayed limits of deficits and moments are zero in the
small-mean cases.
\end{proof}

\paragraph{When two widths change order.}
In this family $\beta>1$ exactly when
$d>[\ln(1/a^2)/\sigma]^2$. For two such widths in increasing order
write $c_i=1/(2\rho_i)$ and $K_i=y_{*,i}\sqrt{1-r_i}$.
The growth rate and the positive fixed point increase with
$\beta$ by their defining equations. Thus $c_2<c_1$, and at
$c>c_2$ the narrow model has higher limiting free entropy and
smaller $A$. It also has higher CE for large finite $m$ by
\eqref{eq:gain-fit}. But $2\sqrt W\to K_i(1-c_i/c)_+$.
When $K_2<K_1$ the narrow model first has smaller variance and
then larger variance, with a unique positive-variance crossing at
\begin{equation}\label{eq:width-cross}
 c_\times=\frac{K_1 c_1-K_2 c_2}{K_1-K_2}>c_1 .
\end{equation}
Such pairs exist since $\rho/\beta\to1$ and $r\to1$ as
$\beta\to\infty$. The sign of the amplified fluctuation becomes
more predictable from the prompt. This ultimately reduces the
spread among answers to that prompt even though individual
answers move farther from the mean. In this example the change
is shared across attributes. The variation in differences between
attributes vanishes.

\subsection{The transition at finite offsets}\label{app:profile}

The growing mode also determines the shape of the transition, down
to a random translation in time. Fix $\beta>1$ and suppose
$b_m=\beta+O(m^{-1})$. Retain the notation of the preceding proof,
extending the process beyond the answer when needed. Put
\[
 t_m^\circ=\frac{\ln m}{2\rho},\qquad
 \kappa=\beta^2\int_0^1 u e^{-\rho u}\,du,\qquad
 \Lambda_m=G_m/\kappa,\qquad \Lambda=(G_p+G_q)/\kappa ,
\]
where $G_p,G_q$ are independent centered Gaussians with variances
$v_p,v_q$. Two answers to the same prompt share $G_p$ and have
independent copies of $G_q$.

There is a unique continuous solution $y$ of
\[
 y(s)=\int_0^1 f(y(s-u))\,du,\qquad
 y(s)\sim e^{\rho s}\quad(s\to-\infty).
\]
It increases from zero to $y_*$. For $\lambda\ne0$ put
$y_\lambda(s)=\operatorname{sign}(\lambda)y(s+\ln|\lambda|/\rho)$,
and set $y_0=0$. With $s_t=t/m-t_m^\circ$, for fixed $D>0$,
\[
 \max_{|s_t|\le D}
 \left(|Y_t-y_{\Lambda_m}(s_t)|+
       |\mu_t-f(y_{\Lambda_m}(s_t))|\right)
 \ \xrightarrow{\mathbb P}\ 0,\qquad \Lambda_m\Rightarrow \Lambda .
\]
Thus a single deterministic curve and the two Gaussian variances
specify the limit for any fixed number of continuations.

\begin{proof}
Iterate the integral operator downwards from $e^{\rho s}$.
The first iterate is smaller since $f(x)\le\beta x$ for $x\ge0$.
All iterates are nonnegative and nondecreasing in $s$. Their
deficit from $e^{\rho s}$ is at most $C e^{3\rho s}$, by induction
using $|\beta x-f(x)|\le C_0|x|^3$, the Lipschitz constant $\beta$
and $\beta\int_0^1e^{-3\rho u}\,du<1$. The limit solves the
equation by bounded convergence on each integration interval.
It is continuous by the integral formula, positive by the tail
estimate, and tends to the positive fixed point. A constant
interval would force the preceding interval of length one to
be constant as well, by $y'(s)=f(y(s))-f(y(s-1))$ and strict
monotonicity of $f$. For uniqueness, the absolute difference of
two solutions divided by $e^{\rho s}$ is bounded by its average
over the preceding unit interval with density
$\beta e^{-\rho u}$. A positive maximum on $(-\infty,s]$ would
propagate arbitrarily far back, contradicting the tail condition.
The same comparison gives
$|y_\lambda(s)-y_\nu(s)|\le |\lambda-\nu|e^{\rho s}$.

The projection calculation above gives $\Lambda_m\Rightarrow\Lambda$.
The coefficient sum relating $G_m$ to the nearly constant $J_t$
on the block ending at $T$ is
\[
 \frac{B_m}{m}\sum_{i=0}^{m-1}w_i R^{-i}
 =\frac{B_m^2}{m^2}\sum_{j=1}^m jR^{-j}\longrightarrow\kappa .
\]
Hence $\max_{T-m<t\le T}|J_t-\Lambda_m|=o_{\mathbb P}(1)$.
Also $m\ln R=\rho+O(m^{-1})$ by the Riemann sum error and
the nonzero derivative of the limiting kernel mass at $\rho$.

Fix a large $K$ and restrict to $|\Lambda_m|\le K$, with the innovation
bound of the preceding proof. As long as all earlier $|J_t|$
after $T-m$ are at most $2K$, the forcing in the recursion for
$J_t$ satisfies, for $t>T$,
\[
 |N_t|\le C\left(R^{-t}\ln m+K^3 R^{2t}/m\right).
\]
This follows by inserting $|Y_j|\le 2K R^j/\sqrt m$ in the cubic
error bound. On each block of $m$ steps, including a final partial
block, the preceding maximum deviation from $\Lambda_m$ increases by
at most $e^{B_m}\max |N_t|$, by the same averaging argument.
Summing the two geometric bounds through $s_t\le-L$ costs
$O(R^{-T}\ln m+K^3e^{-2\rho L})$. For sufficiently large fixed
$L$ this closes the induction by applying it up to the first
possible violation. Returning to $Y_t$, the tail estimate for $y$
now yields
\[
 \max_{-L-1\le s_t\le-L}|Y_t-y_{\Lambda_m}(s_t)|
 \le C K^3 e^{-3\rho L}+o_{\mathbb P}(1).
\]

For $-L<s_t\le D$ the difference in absolute value is bounded
by $\beta/m$ times the sum of the preceding $m$ absolute differences
plus $o_{\mathbb P}(1)$ uniformly for fixed $L,D$. Indeed
$\mu_j=f(Y_j)+O(m^{-1})$, the innovation averages vanish and
the deterministic integral has uniform Riemann sum error
$O(m^{-1})$ since $|y_\lambda'|\le2$. For the homogeneous comparison,
$\exp(\rho s_t)$ is a supersolution because the right-endpoint
sum for $\beta e^{-\rho u}$ is at most one. Thus the initial
error grows by at most $e^{\rho(D+L+1)}$. The added forcing costs
$o_{\mathbb P}(1)$ by iteration over a fixed number of blocks,
or directly by the bound $(1+\beta/m)^{m(D+L)+1}$ on its
amplification. First let $m$ grow, then increase $L$, and finally
remove the restriction on $K$ by tightness. This proves the claim.
\end{proof}

\paragraph{Moment corrections.}
Suppose $n-t_m^\circ\to\theta$ along a subsequence. For
$0\le x\le1$ let
\[
 h_j(x)=f(y_\Lambda(\theta-j-x)),\qquad
 B(x)=\sum_{j\ge0}h_j(x),\qquad
 \mathcal V(Z)=\mathbb E\operatorname{Var}(Z\mid G_p).
\]
Here $j$ counts cycles backwards from the last, and $x$ measures
the remaining fraction of that cycle. The following limits
retain the first correction to independent fair draws.
\begin{align*}
 n(1-H)&\longrightarrow
   \int_0^1\sum_{j\ge0}\mathbb E\phi(h_j(x))\,dx,\\
 nS&\longrightarrow
   \int_0^1\sum_{j\ge0}\mathbb E[(\mathbb E[h_j(x)\mid G_p])^2]\,dx,\\
 4n^2W-n&\longrightarrow
   \int_0^1\left(\mathcal V(B(x))-
          \sum_{j\ge0}\mathbb E h_j(x)^2\right)dx,\\
 4n^2U&\longrightarrow
   \mathcal V\left(\int_0^1 B(x)\,dx\right).
\end{align*}
The identity $4nW=1-S+(n-1)C$ gives the correction for $C$.

To justify summing over early cycles, orthogonality and the
triangle inequality give
$\|Y_t\|_2\le C/\sqrt m+(B_m/m)\sum_{j=1}^m\|Y_{t-j}\|_2$.
A supersolution is $C'(R^{t+m}-1)/\sqrt m$ for large $C'$,
since $B_m-1$ stays positive. Hence $\|\mu_t\|_2=O(e^{-\rho j})$
in backward cycle $j$. This summable bound and
$\phi(x)\le x^2$ allow truncation to finitely many cycles.
On these, the profile limit gives the integrals by boundedness
and Riemann sums. Products of conditional means use two
independent continuations of the same prompt. For $U$, the sum
of all innovations divided by $m$ has variance at most $n/m$.

For $W$ the diagonal terms of the raw second moment of the
sign sum contribute $n$. At distinct times $s<t$ we may replace
$\mathbb E X_s X_t$ by $\mathbb E\mu_s\mu_t$ with an error
$O(m^{-1/2})$ uniformly through $nm$. Indeed force $X_s$ to
opposite signs with common future uniforms. Half the expected
absolute discrepancy is bounded by the response starting at
one with earlier entries zero, using the linear recurrence with
coefficients $b_m/(m+\gamma)$ at lags $1,\ldots,m-1$ and
$\gamma b_m/(m+\gamma)$ at lag $m$. This follows from the
Lipschitz bound on the mean rule. The response at lag
$1\le l\le m$ is $O(m^{-1})$ by induction with coefficients
bounded by $C/m$. Thereafter it is at most
$C m^{-1}\exp((\rho+O(m^{-1}))l/m)$ by exponential comparison,
since the tilted kernel mass differs from the previous one by
$O(m^{-1})$. This bounds $|\mathbb E\eta_s\mu_t|$, up to a
constant, and $n^2/\sqrt m\to0$. Subtracting the squared
conditional mean leaves the stated correction.

\subsection{Predicting the two crossings at finite load}
\label{app:rollout}

\paragraph{Prediction without rollouts.}
Use $a^2=1/2$, $\sigma=(\ln 2)/4$ and $\xi=10^{-5}$.
The leading limit in Theorem~\ref{th:feedback} gives
$c_\times=5.0100$ for widths 36 and 256.
It treats the transition as instantaneous on the scale of
$\ln m$ and drops the variation of individual draws.
At $m=65{,}536$ this suggests a late crossing at 55.56 cycles.
The model with $\beta=8$ starts amplifying early enough that
even the first few cycles matter.

To retain the transition, integrate the profile in
Appendix~\ref{app:profile}. Let $G$ denote the pair of Gaussian
variables $(G_p,G_q)$. For a position $x\in[0,1]$ in a cycle
write
\[
 h_j=f(y_{\Lambda}(j-1+x-t_m^\circ)),\qquad
 T_x=\sum_{j=1}^n h_j,\qquad B_x=\sum_{j=1}^n (1-h_j^2).
\]
Approximate the sign draws at fixed $G$ by independent signs with
these means. The prediction is
\[
 4n^2\widehat W=\int_0^1
 [\mathcal V(T_x)+\mathbb E B_x]\,dx,\qquad
 4n^2\widehat V=\int_0^1\mathbb E[T_x^2+B_x]\,dx .
\]
For $4n^2\widehat U$ use $\mathcal V(\int T_x\,dx)+
m^{-1}\int\mathbb E B_x\,dx$. Average $1-\phi(h_j)$ and
$(\mathbb E[h_j\mid G_p])^2$ for $H$ and $S$ respectively,
then use $4nW=1-S+(n-1)C$ for $C$. For $A$ convolve the
two-point laws at fixed $x,G$ before averaging. For $\beta\le1$
use zero means. These finite-size formulas are approximations.
The profile proof justifies the stated moment corrections near
onset. It does not assume that draws conditional on the final
sign are independent. In particular we use the residual term
for $U$ and the convolution for $A$ as numerical approximations.

We started the profile at its exponential tail, at least
$25/\rho$ cycles before its center, and integrated by the
trapezoid rule with 256 steps per cycle. We averaged over
24 cycle midpoints and integrated each standardized Gaussian on
$[-9,0]$ and $[0,9]$ by a 64-point Gauss--Legendre rule.
Products of conditional means use two standardized Gaussians
of correlation $v_p/(v_p+v_q)$. The calculation uses the limiting
gain $\beta$ without any measurements from the validation runs.
Doubling the number of time steps and cycle midpoints and using
96 Gaussian nodes per half interval changed every predicted
crossing by less than $.008$ cycles.

\paragraph{Independent check.}
At each finite $m$ the comparison process uses the population
gain $b_m$ for the specified extreme scores. Conditional on a
positive oldest bit, the remaining count is
$J\sim\mathrm{Binomial}(m-1,1/2)$. With
$V_J=v((\gamma+2J-m+1)/(m+\gamma))$ we solve
$\mathbb E[V_J(\tanh(b_m V_J)-a^2)]=0$ by scalar root finding.
To sample each next token we update the count in the moving
window and index the resulting two-by-$(m+1)$ probability table
by the oldest token and count. Across 4,416 inputs at four widths
and four lengths, direct double-precision evaluation by our
two-block decoder agreed with the scalar law to within
$5\cdot10^{-15}$ in logits.

We selected the widths and test lengths after inspecting theory
curves, then saved forecasts, code and a local plan before drawing
the validation pairs. At each load the same 8,192 prompts and
random numbers couple widths 36 and 256, with two independent
continuations per prompt. Widths 9 and 16 use the first 1,024
pairs. Each prompt contains $m$ independent fair signs.
We measured every integer horizon through $\lceil7\ln m\rceil$.
The prompt pair is the independent statistical unit.

\paragraph{Two fixed horizons.}
At $m=65{,}536$ the exact CE gap is $+.00068$ bits per token.
For each length we predicted the directions of the gaps in
$H,W,A$ jointly. The maximum one-sided paired $t$-test $p$-value
across the six directions is $3.45\cdot10^{-8}$.
The table gives width 36 minus 256, with pointwise paired
95\% intervals for $W$. It also reports the gap in conditional
covariance as a diagnostic.
\begin{center}\small
\begin{tabular}{rlrrrrl}
\toprule
Cycles & & $H$ & $A$ & $C$ & $W$ & Interval for $W$ \\
\midrule
11 & Predicted & $+.8228$ & $-.3009$ & $-.1490$ & $-.01845$ & \\
   & Measured  & $+.8234$ & $-.3016$ & $-.1516$ & $-.01905$ & $[-.02219,-.01591]$ \\
78 & Predicted & $+.6956$ & $-.1985$ & $+.0302$ & $+.00958$ & \\
   & Measured  & $+.6957$ & $-.1987$ & $+.0327$ & $+.01020$ & $[.00650,.01391]$ \\
\bottomrule
\end{tabular}
\end{center}
At 78 cycles, the observed $W$ values are $.07075$ and $.06054$.
Pooling all attributes gives $U=.06876$ and $.06052$. Most of the
variation moves all attributes together. In the same setting
widths 9 and 16 give $W=.00321,.00347$ and free entropy
$.99995,.99882$ respectively.

\paragraph{Does the crossing prediction transfer?}
The table records every sign change of the paired mean $W$ gap,
linearly interpolated in cycles. The first column of predictions
uses the leading late-crossing formula. Both directions under
the profile calculation are shown alongside the observations.
The last column uses 4,000 paired bootstrap draws per load and
gives the 2.5th and 97.5th percentiles of the final upward
crossing when present. A dash means no such crossing in range.
\begin{center}\small
\begin{tabular}{rrrrrrl}
\toprule
 & Leading & \multicolumn{2}{c}{Profile} & \multicolumn{2}{c}{Observed} & Upward \\
$m$ & $c_\times\ln m$ & Down & Up & Down & Up & interval \\
\midrule
256 & 27.78 & -- & -- & 4.54 & -- & -- \\
1,024 & 34.73 & 6.18 & 11.83 & 4.86 & 22.83 & $[15.83,35.97]$ \\
4,096 & 41.67 & 5.01 & 19.78 & 5.19 & 18.94 & $[14.78,24.91]$ \\
16,384 & 48.62 & 4.84 & 27.01 & 4.71 & 29.13 & $[23.10,38.78]$ \\
65,536 & 55.56 & 4.83 & 34.12 & 4.77 & 33.54 & $[27.46,42.64]$ \\
\bottomrule
\end{tabular}
\end{center}
The upward crossing was absent from all resamples at 256,
four at 1,024 and none at larger loads. At the smallest load the
profile misses a downward crossing. At 1,024 its upward crossing
is 11 cycles early. At the three largest loads the root mean
squared errors of the profile for the whole gap curve are
$.00073,.00117,.00051$. The corresponding leading formulas give
$.03117,.02569,.02272$. These errors include the first cycles,
where the leading limit need not be accurate.

\subsection{Learning to distinguish a target report}\label{app:pressure}

The most recent token enters the residual stream directly.
A predictor can combine it with a count to discount an irrelevant
report, even without locating any earlier token. To isolate what
it learns beyond these two cues, write $X_1,\ldots,X_k$ for the
suffix in signs, oldest first, and $Y$ for the next sign. At
each fixed length $k$, under the teacher law let
\[
 F=\Big(\sum_j X_j,X_k\Big),\qquad
 g=\mathbb E[Y\mid X_{1:k}],\qquad b=\mathbb E[g\mid F],\qquad h=g-b .
\]
For an empty prefix use constant $F$. If the next attribute has
previous reports with sign sum $T$, then
$g=a\tanh(T\operatorname{atanh} a)$ by Bayes' rule, where $a=1-2p$.
The definition works even when the window ends mid-cycle.

\paragraph{Two directions in the CE gradient.}
For logit $z$ and sign mean $\mu=\tanh(z/2)$ define
\[
 r_{\rm pool}=\frac{\mathbb E[\mu b]}{\mathbb E b^2},\qquad
 r_{\rm addr}=\frac{\mathbb E[\mu h]}{\mathbb E h^2}
\]
when the corresponding denominator is positive. Since
$\mathbb E[h\mid F]=0$, every function of $F$ has zero address
coefficient. The Bayes predictor has both coefficients equal to
one. These are regression coefficients and may lie outside $[0,1]$.
In nats the CE derivative in direction $h$ is
\[
 \left.\frac{d}{dt}L(z+th)\right|_{t=0}
 =\tfrac12\mathbb E[(\mu-g)h]
 =-\tfrac12(1-r_{\rm addr})\mathbb E h^2 .
\]
The same formula holds for $b$ and $r_{\rm pool}$. Their
orthogonality gives the best mean-square approximation in their
span, $\mu_2=r_{\rm pool}b+r_{\rm addr}h$. Binary KL in nats
is at least half the squared difference in sign means. Hence
\[
 2(L-L_*)\ge\mathbb E(\mu-g)^2
 \ge (1-r_{\rm pool})^2\mathbb E b^2+
     (1-r_{\rm addr})^2\mathbb E h^2 ,
\]
where $L_*$ is the Bayes loss and zero directions are omitted.

\paragraph{One cycle.}
At $k=m$ the $m$ inputs are independent fair signs, so the best
homogeneous linear approximation to $\mu$ is
$\sum_j t_jX_j$ with $t_j=\mathbb E[X_j\mu]$.
Here $g=a^2 X_1$ and, for $m\ge2$, $b=a^2\sum_{j<m}X_j/(m-1)$.
For $m\ge3$ this gives
\[
 a^2r_{\rm pool}=\sum_{j<m}t_j,\qquad
 a^2r_{\rm addr}=t_1-\frac1{m-2}\sum_{j=2}^{m-1}t_j .
\]
The second coefficient compares the correct report to the other
earlier reports while excluding the residual token. At $m=2$
the count and last sign already determine the first sign.

\paragraph{Accounting for an AdamW update.}
Let $J=\nabla_\theta z$ include both attention blocks and their
nonlinear layers. For the training average over full causal prefixes
of lengths $0,\ldots,14$ and documents, put $A=\mathbb E[hz]$. Then
$2\nabla L=\mathbb E[(\mu-b)J]-\nabla A$.
At $\mu=b$, a fresh population step $-\eta D\nabla L$ with a
positive diagonal matrix $D$ increases $A$ to first order at
rate $\|\sqrt D\,\nabla A\|^2/2$. This rate can vanish if the
network's derivatives cannot distinguish the reports.

For update $s$ write $\Delta\theta_s=\theta_s-\theta_{s-1}$.
Let brackets average the minibatch at $\theta_{s-1}$ with labels
$Y=2y-1$, and put
$H_s=[hJ]$, $B_s=[(\mu-b)J]$, $N_s=[(Y-g)J]$.
Write hats for bias-corrected first-moment averages ($\beta_1=.9$). Using the
actual bias-corrected second moment $\hat v_s$ gives exactly
\[
 \Delta\theta_s=\frac{\eta_{s-1}}{2}
 \operatorname{diag}\big((\sqrt{\hat v_s}+\epsilon)^{-1}\big)
 (\widehat H_s-\widehat B_s+\widehat N_s)-\eta_{s-1}\lambda\theta_{s-1} .
\]
Given the training history, fresh documents give $\mathbb E[N_s]=0$
before preconditioning.
For the deterministic forecast, brackets instead use the weighted
paths with the original teacher mean $g$, $N_s=0$ for soft
targets, and the second moment includes
the hard-label variance as in Appendix~\ref{app:transfer-time}.
For either trajectory the change of any fixed evaluation
coefficient $r$ is exactly
$\int_0^1 \nabla r(\theta_{s-1}+u\Delta\theta_s)^\top\Delta\theta_s\,du$.
For example, $\nabla r_{\rm addr}=
\mathbb E[h(1-\mu^2)J]/(2\mathbb E h^2)$ under the evaluation law.
Splitting this inner product by parameter group credits changes in
queries, keys and later layers along the same update. The groups
share the gradient history and denominator.

\subsection{Frequencies carried by a choice}\label{app:harmonic}

\paragraph{Matching the teacher law.}
Use the cyclic source of Appendix~\ref{app:periodic} with even
$m\ge4$ and suffix length $k=m$. The teacher suffix
is uniform since each attribute occurs once. Only its oldest
sign predicts the next report. Conditional on the suffix the
target has mean $b$ times that sign, where $b=a^2=(1-2p)^2$.
Hence two permutations placing the oldest sign in the same model
slot give the same joint law of input and target. For any fixed
decoder that sees only these permuted inputs this matches both
test CE and entropy on teacher prefixes. The matched CE may
differ from that on the original order.

Number the true suffix positions from oldest to newest. Write just
the first three entries of the permuted list, leaving the rest
fixed. The matched pairs are $213$ versus $312$ and $231$ versus
$321$. In each pair model slot one reads lag $m-1$ in the first
case and lag $m-2$ in the second. We repeat the permutation at
every prediction. The new token always enters the chronological
history in its true position.

\paragraph{A finite-horizon identity.}
Let $N=mn$, $X_t\in\{-1,1\}$, $\mathcal F_0$ be generated by
the prompt and $\mathcal F_t=\sigma(\mathcal F_0,X_{1:t})$.
Put $\mu_t=\mathbb E[X_t\mid\mathcal F_{t-1}]$, $v_t=1-\mu_t^2$.
For $z_\ell=\exp(2\pi i\ell/m)$ define
\[
 E_\ell=\frac1N\mathbb E\operatorname{Var}\left(
 \sum_{s=1}^N z_\ell^s X_s\,\middle|\,\mathcal F_0\right),
 \qquad 0\le\ell<m ,
\]
using squared modulus for complex variance. $E_0$ measures the
common sum and $E_{m/2}$ measures the alternating sum.
Let $d_{t,h}$ be half the difference in the conditional mean
of $X_{t+h}$ when we set $X_t$ to $+1$ versus $-1$ at the same
prefix. Thus $d_{t,0}=1$. With $D_t(z)=\sum_{h=0}^{N-t}z^h d_{t,h}$,
\begin{equation}\label{eq:harmonic-power}
 E_\ell=\frac1N\sum_t\mathbb E[v_t|D_t(z_\ell)|^2],\qquad
 4NU=E_0,\qquad 4N(W-U)=\sum_{\ell=1}^{m-1}E_\ell .
\end{equation}
Indeed the martingale increment of the weighted sum at $t$ is
$z_\ell^t(X_t-\mu_t)D_t(z_\ell)$, giving the first equality by
orthogonality. Grouping signs by attribute gives $m$ sums
$n(2M_j-1)$. Parseval's identity gives the remaining equalities.
The argument holds conditional on each prompt.

\paragraph{Two wrong lags at identical entropy.}
The population optimum for the ordered, one-cycle window reads slot one. Under
either intervention it therefore predicts $\mu_t=bX_{t-s}$ for
the corresponding lag $s$. Both wrong lags have test CE
$1-\frac12\log_2(1-b^2)$ since their signs are independent of the
target. Every prefix has entropy $h_2((1+b)/2)$, so the two free
entropies and the local variances also coincide. A choice affects
only its descendants at multiples of $s$, with response $b^j$
at lag $js$. Thus
\[
 E_\ell(s)=\frac{1-b^2}{N}\sum_{t=1}^N
 \left|\sum_{j=0}^{\lfloor(N-t)/s\rfloor}(b z_\ell^s)^j\right|^2 .
\]
For every $n\ge1$,
$E_{m/2}(m-2)>1-b^2>E_{m/2}(m-1)$.
The even lag adds terms of the same sign. The odd lag alternates,
giving a partial sum strictly between zero and one whenever a
descendant fits. These inequalities persist after dividing each
power by its mean local variance, with middle term one.

Put $q_s=m/\gcd(m,s)$. Averaging the displayed squares over
$\ell$ retains exactly the pairs of indices $j,j'$ with
$q_s\mid(j-j')$. Since $q_{m-2}=m/2$ and $q_{m-1}=m$, every
retained term for the odd lag also occurs for the even lag.
The shorter lag adds at least one diagonal term, so
$W(m-2)>W(m-1)$ at every horizon. For fixed $m$ as $n\to\infty$,
geometric summation gives
\[
 E_\ell(s)\longrightarrow\frac{1-b^2}{|1-bz_\ell^s|^2},\qquad
 4nW(s)\longrightarrow 1+2\sum_{j\ge1}b^{j q_s}
 =\frac{1+b^{q_s}}{1-b^{q_s}}.
\]
The limiting common powers agree, yet the variation among
attributes yields a persistent ratio
\[
 \frac{W(m-2)}{W(m-1)}\longrightarrow
 \frac{(1+b^{m/2})^2}{1+b^m}.
\]

The same calculation separates the strength and timing of
retrieval. Give the two lags coefficients $b_e,b_o\in(0,1)$.
The limiting $4nW$ is larger for the even lag exactly when
$b_e>b_o^2$. Thus the even lag has higher token entropy
throughout $0<b_e<b_o$, while its frequency variance changes
rank at $b_o^2$ in the long-answer limit. Equality of the
teacher losses here requires $b_e=b_o$. This boundary is for
the two specified conditional laws.

\paragraph{Checking an affine approximation.}
For a general sign mean $f(w)$ on suffixes, take
$g(w)=c+\sum_{j=1}^m b_j X_{t-j}$ and $r=f-g$.
Write $P$ for the transition induced by $f$ on chronological suffixes and
$\delta u(w)=[u(w_+)-u(w_-)]/2$ for the difference after
appending opposite signs and dropping the oldest one.
Define $\psi_0=1$, $\psi_i=\sum_{j=1}^{\min(i,m)} b_j\psi_{i-j}$
and $H_L=\sum_{i=0}^L z^i\psi_i$. Then
\[
 R_0=0,\qquad R_{L+1}=H_Lr+z P R_L,\qquad
 D_t(z)=H_{N-t}+z\delta R_{N-t}(w_t)
\]
for the suffix $w_t$ before draw $t$. Indeed, unrolling
$X_t=g(w_t)+r(w_t)+(X_t-\mu_t)$ in the weighted sum gives
coefficient $z^t H_{N-t}$ on each residual and innovation.
The future innovations have conditional mean zero. The conditional
sum of future residuals gives the stated recursion.
Consequently replacing $D_t$ by $H_{N-t}$ in
\eqref{eq:harmonic-power} changes the square root of the power
by at most $(N^{-1}\sum_t\mathbb E[v_t|\delta R_{N-t}(w_t)|^2])^{1/2}$
by the triangle inequality. This bound keeps the original state
law and local variances. Changing them to the affine decoder's
law requires a separate comparison.

\subsection{Moving a choice while matching teacher loss}\label{app:address}

Can a learned network show the predicted separation? Consider
four attributes. A decoder that always reads the first input
can be made to copy a sign from three tokens ago or two tokens
ago. Neither sign predicts the target on data. During generation,
however, a lag of two keeps the descendants of a choice on
positions of the same parity. A lag of three alternates between
the two parities. We test for this effect on the entire law
over continuations, and then intervene inside attention.

\paragraph{Design.}
We used the binary source, two-block architecture and schedule
of Appendix~\ref{app:lanes}, now with $m=4,6$ and 512 AdamW updates.
Noise was $p=.15$. Each training document contained 15 reports.
For evaluation the model saw a beginning token and one cycle of
history, resetting positions at each step. We calculated the
distribution of $n=32$ further cycles by summing over suffixes.
The variance recursion in Appendix~\ref{app:lanes} applies with
alternating signs on the count coordinates for $E_{m/2}$, after
multiplying count variance by $4/N$. All prompts are averaged
with their exact uniform weights.

We recorded the comparisons before forecasting. The joint
gradient-moment calculation used 2,464 and 5,962 weighted
training documents, respectively. At every retained prefix we
used the true next-bit probability for the mean gradient.
The paths preserve edge probabilities, while nonlinear
network gradients are integrated approximately. We used 32
independent initializations (181001--181032) and saved numerical
predictions before training 64 new blocks (182001--182064).
Each test block shares style and flip draws across loads and
widths, with one initialization per width shared across loads.
These local records and hashes are in the archive.

\begin{figure}[htbp]
\centering\includegraphics[width=\linewidth]{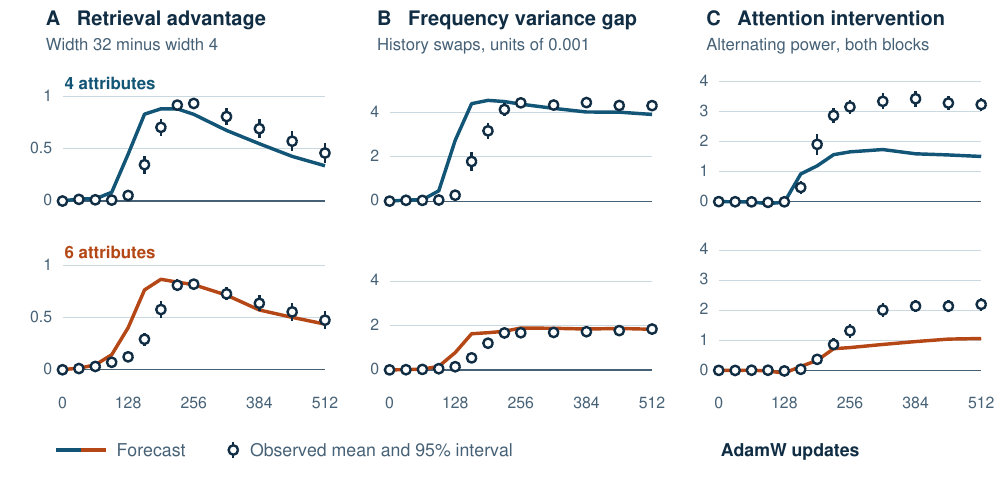}
\caption{Learning which report to use. A shows the difference
in $r_{\rm addr}$ between widths 32 and 4. B and C compare
even to odd lags at width 32. B moves the input signs and
C moves the final attention scores in both blocks.
Intervals are pointwise over 64 independent test blocks.}
\label{fig:address}
\end{figure}

\paragraph{From retrieval to frequency variance.}
Use the matched pairs of Appendix~\ref{app:harmonic}.
We compare the even lag to the odd lag within each pair and
average the two differences. At width 32 and step 512, the
ratio of mean $W$ values is already close to the prediction
for the population rule with $b=.49$. The elementary lag calculation
uses only the source and horizon. The separate network forecast
also predicts the growth of the gap during learning
(Figure~\ref{fig:address}).

\begin{center}\small
\begin{tabular}{rrrrrrrr}
\toprule
 & \multicolumn{2}{c}{$10^3W$} & \multicolumn{3}{c}{Even/odd ratio} &
 \multicolumn{2}{c}{$10^3\Delta W$}\\
$m$ & Odd & Even & Lag rule & Forecast & Observed & Forecast & Observed (95\%)\\
\midrule
4 & 8.986 & 13.289 & 1.450 & 1.451 & 1.479 & 3.903 & $4.302\ [4.148,4.457]$\\
6 & 8.258 & 10.096 & 1.221 & 1.231 & 1.223 & 1.830 & $1.838\ [1.775,1.901]$\\
\bottomrule
\end{tabular}
\end{center}

Both orderings give the same mean teacher CE (1.219 and 1.193
bits for the two loads, compared with .822 and .821 before
permutation). Teacher entropy is unchanged. The mean free entropy
differences were $-.00199$ and $-.00003$ bits. The two ways of
splitting variance both locate the effect. Changes in $W-U$
account for 98.8\% and 97.7\% of the gap. In
$128\Delta W=-\Delta S+31\Delta C$, the covariance term accounts
for 99.5\% and 99.3\%. These are alternative decompositions of
the same gap. All 64 blocks gave positive $\Delta W$ at each load.
Holding the predictive input in slot one and swapping slots two
and three changed $10^3W$ by only $+.015$ and $+.022$.
Averaging the clean probability over suffixes of equal count and
last sign reduced $10^3 W$ from 22.94 to 13.09 and 21.62 to 11.17.

\paragraph{Where attention matters.}
For each permutation $\pi$ we send the final query's score for
position $i$ to position $\pi(i)$. Values, the beginning token
and the self position stay fixed. The directly edited row keeps
the same weights as a multiset. We recompute all later operations,
including the second block's scores if we edit the first block.
Moving keys and values together leaves the output unchanged.
Moving scores alone need not match teacher CE. In the two-block
intervention the CE gaps are $+.0134$ and $+.0083$ bits.

Write $A$ for the mean attention weight on slot one minus the
mean on slots $2,\ldots,m-1$, averaged over the final queries
of both blocks and all clean suffixes. Let $E=E_{m/2}$ and
$\bar v=N^{-1}\sum_t\mathbb E v_t$. The first two rows below
give clean width differences (32 minus 4). The next two give
input permutation differences at width 32, normalizing before
differencing in row four. The fifth compares the raw input
effects between widths. The last row moves scores in both
blocks at width 32. Intervals are pointwise 95\% paired $t$
intervals. All twelve predicted directions held, with largest
one-sided $p=8.71\cdot10^{-12}$ for the conjunction.

\begin{center}\small
\begin{tabular}{lrrrr}
\toprule
&\multicolumn{2}{c}{Four attributes}&\multicolumn{2}{c}{Six attributes}\\
Quantity & Forecast & Observed & Forecast & Observed\\
\midrule
$r_{\rm addr}$ & .338 & $.461\ [.363,.559]$ & .439 & $.476\ [.389,.564]$\\
$A$ & .263 & $.447\ [.404,.489]$ & .265 & $.338\ [.299,.376]$\\
Input $E$ & 2.512 & $2.703\ [2.630,2.775]$ & 2.492 & $2.481\ [2.437,2.526]$\\
Input $E/\bar v$ & 3.320 & $3.721\ [3.582,3.861]$ & 3.275 & $3.283\ [3.202,3.365]$\\
Width effect on input $E$ & .712 & $1.140\ [.861,1.419]$ & 1.243 & $1.318\ [1.080,1.557]$\\
Score $E$ & 1.501 & $3.226\ [2.997,3.454]$ & 1.058 & $2.194\ [1.980,2.409]$\\
\bottomrule
\end{tabular}
\end{center}

The second block carries most of the measured response.
Editing only the first gives gaps $+.164,-.044$. Editing
only the second gives $3.145,2.216$. The two-block forecast
understates the effect by about half. It also misses the sign
of the first-block effect for four attributes.

\paragraph{Timing and prediction error.}
We tested four trajectories against two controls, predicting zero
or predicting the forecast's own temporal mean separately for each
load. Within each block we averaged squared-error reductions over
both loads and steps $32,64,\ldots,256,320,384,448,512$.
One-sided paired tests against each control favored the forecast
for all four quantities (largest Holm-adjusted $p=8.39\cdot10^{-20}$
over eight tests, conditional on this forecast). The first four
rows give root mean square errors against the 24 test means.
The last four are descriptive checks of the ordinary width gaps
(4 minus 32) on unpermuted inputs.

\begin{center}\small
\begin{tabular}{lrrrr}
\toprule
Quantity & Forecast & Zero & Time mean & Signs correct\\
\midrule
$r_{\rm addr}$ & .196 & .551 & .330 & 24/24\\
$A$ & .110 & .285 & .197 & 21/24\\
Input $E$ & .596 & 1.908 & 1.155 & 24/24\\
Score $E$ & .958 & 1.898 & 1.416 & 23/24\\
\midrule
$S$ & .00534 & .00968 & .00775 & 22/24\\
$C$ & .00998 & .03081 & .01634 & 24/24\\
$W$ & .00241 & .00740 & .00393 & 24/24\\
$H$ & .03478 & .10014 & .05366 & 24/24\\
\bottomrule
\end{tabular}
\end{center}
These cells share training trajectories. The clean width gap in
$W$ stayed negative at every saved nonzero step for both loads.
The corresponding matched input forecasts for $U$ and free entropy
were less accurate than either control.

For a descriptive time scale, linearly interpolate the first time
the mean $r_{\rm addr}$ reaches $1/2$. At width 32 the forecast
gives 129 and 134 updates against 170 and 177. At width 4 it
gives 406 and 453 against 470 and 507. Only 34 and 31 of 64
narrow models individually reached the threshold. These times
describe mean retrieval. They do not locate a change of sign
in a variance gap.

\subsection{Equal optimal loss can hide opposite feedback}\label{app:alternate}

Only the oldest report in a single cycle predicts the next sign.
The remaining reports are independent fair signs on data. During
generation they can either reinforce or cancel a fluctuation.
At fixed $d\ge9$ and $\sigma>0$, allow a sign $s_j\in\{-1,1\}$
on the value at lag $j$ in Appendix~\ref{app:activation}, with
$s_m=1$. With positions reset at each step, use
\[
 D_t=\frac{\sum_{j=1}^m u_{m+1-j}s_jX_{t-j}}{1+\sum_i u_i},
 \qquad \mu_t=\tanh(bv(D_t)).
\]
Optimize over these signs, $1\le u_i\le\gamma$ and the gain $b$.
At every fixed $(u,b)$ the joint law of $D_t$ and the target
under teacher forcing is independent of the signs. Thus for all
sufficiently large $m$, each sign pattern with $u_1=\gamma$,
$u_{i>1}=1$ and $b=b_m$ is a global CE minimizer in this family.
They have identical teacher entropy and CE by \eqref{eq:gain-fit}.

\paragraph{Three minimizers at the same width.}
Take fixed $\beta>1$ and $n/\ln m\to c>c_0$ as in
Theorem~\ref{th:feedback}. Define $w=F^2y_*^2(1-r)/4>0$.
For even $m$ the limiting statistics are
\begin{center}\small
\begin{tabular}{lrrrr}
\toprule
Signs on the other reports ($j<m$) & Free entropy & $W$ & $U$ & $W_\perp$\\
\midrule
All positive & $1-F\phi(y_*)$ & $w$ & $w$ & $0$\\
All negative & $1$ & $0$ & $0$ & $0$\\
Alternating, $s_j=(-1)^j$ & $1-F\phi(y_*)$ & $w$ & $0$ & $w$\\
\bottomrule
\end{tabular}
\end{center}
The first row is Theorem~\ref{th:feedback}. For the third,
multiply every sign in the first process, including its prompt,
by $(-1)^t$. Oddness of the prediction function gives precisely
the alternating rule. The prompt retains its law. Each attribute
is either unchanged or flipped throughout, preserving $W$ and
free entropy exactly. Its pooled variance is the variance of
the original alternating average, at most $W-U$ by projecting
the centered frequency vector orthogonally to the common direction.
Now use $W_\perp=m(W-U)/(m-1)$.

\paragraph{Why negative feedback stays dispersed at individual tokens.}
For the second row, at any fixed $\beta>0$, uniformly in $n\ge1$,
\[
 1-H\asymp m^{-1},\qquad
 4W=\frac1n+O\big((mn)^{-1/2}+m^{-1}\big).
\]
Write $T=mn$ and $g(y)=\tanh(\beta v(y))$. With $Y_t$ the mean
of the preceding $m$ signs, put $g_t=g(Y_t)$ for $t\ge1$.
Since $D_t=(-mY_t+(\gamma+1)X_{t-m})/(m+\gamma)$,
we have $X_t=-g_t+\epsilon_t+\xi_t$ with
$|\epsilon_t|\le C/m$ and $\xi_t=X_t-\mu_t$.
On the prompt set $g_t=\epsilon_t=0$ and $\xi_t=X_t$.
In chronological order the $\xi_t$ are bounded martingale
differences with conditional variances bounded below. Constants
here may depend on the fixed source and head.

Consider the nonnegative quantity
\[
 L_t=\int_0^{Y_t}g(y)\,dy+\frac1{2m}\sum_{i=t-m}^{t-1}g_i^2
 \ \ge\ c'Y_t^2.
\]
Using $m(Y_{t+1}-Y_t)=X_t-X_{t-m}$ and bounded $g'$ gives
\[
 L_{t+1}-L_t\le-\frac{(g_t-g_{t-m})^2}{2m}
 +\frac{g_t(\xi_t-\xi_{t-m})}{m}+O(m^{-2}).
\]
The current noise has zero expected product with $g_t$.
For the delayed term, force opposite signs at $t-m$ after a
common history, then couple by shared uniforms. Each differing
input changes the next probability by at most $C/m$, since the
gain and score ratio are bounded. In the next $m-1$ draws the
expected number of differences including the forced one is at
most $(1+C/m)^m$ by induction. Remaining prompt draws agree.
The two conditional expectations of $g_t$ therefore differ by
$O(1/m)$, giving $|\mathbb E[g_t\xi_{t-m}]|=O(1/m)$.
Since $\mathbb E L_1=O(1/m)$, summation gives
\[
 \sum_{t=1}^T\mathbb E(g_t-g_{t-m})^2=O(1+T/m),
 \qquad \max_{1\le t\le m}\mathbb E Y_t^2=O(1/m).
\]
For $t>m$ and $t-m\le i<t$, telescope the increments of $Y$.
Cauchy--Schwarz on the drift and orthogonality within each
of the two noise sums give
\[
 \mathbb E(Y_t-Y_i)^2\le C/m+
 \frac C m\sum_{j=t-m}^{t-1}\mathbb E(g_j-g_{j-m})^2 .
\]
Now $Y_t+g_t$ is the window average of
$g_t-g_i+\epsilon_i+\xi_i$. Since $|Y_t|\le|Y_t+g_t|$, Lipschitz
continuity and the last two displays give
$\sum_{t=1}^T\mathbb E Y_t^2=O(T/m)$, counting each summand
at most $m$ times. Conversely, the window mean of $\xi_i$
has second moment at least $c'/m$ and equals $Y_t$ plus the
window mean of $g_i-\epsilon_i$. Summing its second moments
gives the matching lower bound, since $|g_i|\le C|Y_i|$ on
generated positions. Thus the mean of $\mathbb E\mu_t^2$ has
order $1/m$, which proves the entropy claim by $\phi(x)\asymp x^2$.

For each attribute average $X_t=\mu_t+\xi_t$ over its $n$ reports.
The noise averages contribute $(1-O(1/m))/n$ to $4W$ by
orthogonality. The mean-square contribution of the predictable
parts is $O(1/m)$ by Jensen's inequality, so Cauchy--Schwarz
gives the stated error. The same estimate holds for $4V$.
It follows that $U,A,S,C$ also vanish as $m,n\to\infty$.

\paragraph{Realization in two blocks.}
Use eight orthonormal mean-zero axes at any fixed $d\ge9$.
In units of $\sqrt{d/3}$ the input contains a signed bit $x$,
a beginning indicator $e$ ($x=0$ there), the lag sign $s$,
and a unit two-dimensional position code with first coordinate
$2\ln(u_i)/(\sigma\sqrt d)-1$ (use $u_i=1$ at the beginning).
Disable the first attention update. Its feedforward layer writes
$sx$ and $e$ on two new axes in the same units. Indeed for
$G=\mathrm{GELU}$ and $J(y)=G(y)+G(-y)$, use
$(J(x+s)-J(x-s))/J(2)$ and $G(e)-G(-e)$.
Both normalizations before the second attention have constant
scale, since the squared residual norms are $d$ and $4d/3$.
Use the positional scores of Appendix~\ref{app:activation}
and read the product axis to write $\lambda\sqrt d D_t$ on
the last axis, with $\lambda^2=(4/3+\xi)/(1+\xi)$ for the
normalization stabilizer $\xi$. Disable the second feedforward
update. Reading this axis after final normalization with weight
$2b\sqrt{1+\xi}/\sqrt d$ gives the required logit. Projection norms
and individual embedding norms are bounded independently of $m$
at the stated fixed width.

\subsection{The earliest possible departure from averaging}\label{app:envelope}

We prove Theorem~\ref{th:signed-width}. The sign vector is fixed
before the prompt and all generation draws. Bounds on probabilities
below are uniform in this fixed vector. They do not permit choosing
signs after observing a path.

\paragraph{How early can any optimal rule amplify a fluctuation?}
Write $T=mn$, $a_j=s_j/(m+\gamma)$ for $1\le j<m$ and
$a_m=\gamma/(m+\gamma)$. Let $R$ be convolution with these
causal weights, retaining rows $1,\ldots,T$. Set $\mu_t=0$
on the prompt and $\xi_t=X_t-\mu_t$ throughout. Then
$D=R\mu+R\xi$, with $\sum|a_j|<1$ and $\sum a_j^2=O(1/m)$.
For $n/\ln m\to c\in(0,\infty)$ the bounded martingale
difference inequality and a union bound give
$\|R\xi\|_\infty\le\delta_m=C\sqrt{\ln(m)/m}$ with probability
tending to one, for a sufficiently large fixed $C$.

Let $f(y)=\tanh(\beta v(y))$. On this event the largest absolute
conditional mean $M$ satisfies
$M\le f(M+\delta_m)+O(m^{-1})$ by $b_m=\beta+O(m^{-1})$.
It follows that $M\le y_*+o(1)$ for the largest nonnegative
fixed point $y_*$ of $f$. In particular $y_*=0$ for $\beta\le1$.
For $\beta>1$, fix $\lambda>\rho$ as defined in
Theorem~\ref{th:feedback}. Since
\[
 b_m\sum_{j=1}^m |a_j|e^{-\lambda j/m}
 \ \longrightarrow\ \beta\int_0^1 e^{-\lambda x}\,dx<1 ,
\]
induction using $|\mu_t|\le b_m|D_t|$ gives
$|\mu_t|\le C_\lambda\delta_m e^{\lambda t/m}$.
Thus every rule has vanishing means up to
$\tau m\ln m$ or the end of the answer, for each
$0<\tau<c_0=1/(2\rho)$, by taking $\lambda$ close enough to $\rho$.

\paragraph{Sharp bounds over minimizers.}
Let $F=(1-c_0/c)_+$ for $\beta>1$ and $F=0$ otherwise.
For each attribute the average innovation has second moment at
most $1/n$. The fraction of reports after the cutoff differs
across attributes by at most $1/n$. Taking $\tau\uparrow c_0$,
boundedness and the preceding estimates give
\[
 \limsup_{m\to\infty}\ \max_s (1-H_s)\le F\phi(y_*),\qquad
 \limsup_{m\to\infty}\ \max_s 2A_s\le F y_*,\qquad
 \limsup_{m\to\infty}\ \max_s 4V_s\le F^2 y_*^2 .
\]
The all-positive pattern attains all three limits by
Theorem~\ref{th:feedback}. Since $W_s\le V_s$, a positive
limiting within-prompt variance is impossible for $F=0$.
For $F>0$ the all-positive pattern attains
$4W\to F^2 y_*^2(1-r)>0$. The condition $F>0$ is equivalent to
$\beta\int_0^1 e^{-x/(2c)}\,dx>1$, giving the claimed width
threshold, including averaging at equality.

\paragraph{How many sign patterns amplify?}
This count treats the $2^{m-1}$ masks equally. Put
$A(\omega)=\sum a_j e^{ij\omega}$ and
$\kappa=\sup_\omega\operatorname{Re}A(\omega)$.
Use $\|\cdot\|$ and $\langle\cdot,\cdot\rangle$ for the
mean-square norm and inner product over generated times and
draws, with sequences zero-extended as needed. Parseval gives
$\langle\mu,R\mu\rangle\le\kappa\|\mu\|^2$.
Since $\mu_t$ has the sign of $D_t$ and magnitude at most
$b_m|D_t|$,
\[
 (b_m^{-1}-\kappa)\|\mu\|^2
 \le\langle\mu,R\xi\rangle
 \le\|\mu\|\|R\xi\|.
\]
By orthogonality and a uniform positive lower bound on conditional
variances, $\|R\xi\|^2\asymp 1/m$. Also
$\|R\xi\|\le\|D\|+\|R\mu\|\le C\|\mu\|$ since the filter has
absolute mass at most one and $|\mu_t|\ge c'|D_t|$ on the
bounded range. Thus whenever $\kappa\le 1/(2\beta)$,
$1-H\asymp\|\mu\|^2\asymp1/m$, uniformly in $n$.
The conditional variance argument of Appendix~\ref{app:alternate}
then gives $4W,4V=1/n+O((mn)^{-1/2}+1/m)$, each with that error.

Under the uniform count, each of the first $m-1$ signs is an
independent fair sign. At a fixed frequency the last lag adds
at most $\gamma/(m+\gamma)$. Hoeffding's inequality bounds the
chance of exceeding $1/(3\beta)$ by $e^{-\Omega(m)}$ for large
$m$. A mesh with spacing at most $m^{-2}$ suffices since
$|A'|\le m$. A union bound gives the same exponential order
as an upper bound for $\kappa>1/(2\beta)$. In the regime
$F>0$, for any fixed $0<\epsilon<F^2y_*^2(1-r)/4$, the fraction
with $W>\epsilon$ is therefore $e^{-\Theta(m)}$, using the
one all-positive mask for the lower bound. Counting masks
provides no assumption on how often optimization selects them.

\subsection{Which gradient fluctuations move together?}\label{app:joint-noise}

We adapt Gaussian reweighting of example gradients \cite{wucov}
to paths with unequal probabilities. Related work studies
continuous-time limits of adaptive optimizers \cite{malladi}.
Here we keep the discrete updates and test their predictions
for the distribution of answers.

An AdamW step normalizes each coordinate separately. A logit
combines the updated coordinates. We can therefore hold the
distribution of every coordinate update fixed at a given state
and ask how their dependence changes prediction.

\paragraph{One reverse pass.}
Use the hard and soft document gradients $G,G_*$ in
Appendix~\ref{app:edge-rule}, now as vectors over all parameters.
Let $P$ denote the training law and $Q$ a weighted list of
documents with masses $w_i$. At the current parameters let
$u_Q=\mathbb E_Q G_*$ and $K_Q=\operatorname{Cov}_Q(G)$.
The forecast D of Appendix~\ref{app:transfer-time} feeds AdamW
the mean $u_Q$ and the coordinate second moments
$u_Q^{\odot 2}+\operatorname{diag}(K_Q)/B$ for batch size $B$.
For a joint forecast J, draw fresh independent standard normals
$z_i$ at every update and set
\[
 c_i=\frac{\sqrt{w_i}z_i-w_i\sum_j\sqrt{w_j}z_j}{\sqrt B},
 \qquad g_{\rm J}=u_Q+\sum_i c_i G_i .
\]
The noise equals $\sum_i\sqrt{w_i}z_i(G_i-\mathbb E_Q G)/\sqrt B$.
Thus $g_{\rm J}$ is Gaussian with covariance $K_Q/B$, centered at
$u_Q$ even when the two gradient means differ. A single backward
pass on the logits suffices. For document $i$ at position $t$,
supply the derivative
\[
 [w_i(q_{it}-p_{it})+c_i(q_{it}-y_{it})]/h ,
\]
where $q$ is the predicted probability, $p$ the conditional
probability under $P$, $y$ the observed bit and $h$ the document
length. One normal per document preserves the covariances across
positions as well as parameters.

\paragraph{What changes in one step?}
Forecast I draws independent normals with the same coordinate
means and variances as J. Both update the two moments with
the realized $g$ and $g^{\odot 2}$. At any common optimizer
state J and I give identical laws for each updated coordinate
and its two running moments, since all three are functions of
one scalar gradient. D matches the conditional means of the
running moments but can miss the mean parameter update.

For example, fix two inputs to query and key projections in
one head. With disjoint parameter groups, their updated vectors
$q',k'$ are independent under I. The marginal means of all their
entries agree under J and I. Hence the difference in expected
attention score, J minus I, is exactly
\[
 d^{-1/2}\sum_{a=1}^d\operatorname{Cov}_{\rm J}(q'_a,k'_a).
\]
For a scalar example take binary CE with logit $qk$, initially
$q=k=a>0$, and labels of mean $p=\operatorname{sigmoid}(a^2)$.
Under $Q=P$ both gradients in J equal $Z/\sqrt B$ with
$Z\sim N(0,a^2p(1-p))$. At the first update I and D give the
same expected score. By symmetry and dominated convergence,
\[
 B(\mathbb E_{\rm J}-\mathbb E_{\rm I})[q'k']
 =\eta_0^2\mathbb E\frac{Z^2}{(\epsilon+|Z|/\sqrt B)^2}
 \longrightarrow \eta_0^2 a^2p(1-p)/\epsilon^2 .
\]
Thus discarding correlations can cost order $1/B$ even when
all gradient means vanish. The next bound shows that the joint
Gaussian error is of smaller order for this example.

\paragraph{Error relative to training on fresh documents.}
Fix the initial parameters and $T$ steps. Take a terminal
statistic of the parameters with Lipschitz gradient on bounded
sets, such as a finite-horizon variance. Let $V_s$ be
its expected value after continuing with J from the state at
step $s$. At the actual state $x$ before step $s$ put
$F_s(g)=V_s(\operatorname{AdamW}_s(x,g))$. If $\bar G$ is
the average gradient of $B$ fresh documents from $P$, then
\[
 \mathbb E_{\rm train}V_T-\mathbb E_{\rm J}V_T
 =\sum_{s=1}^T\mathbb E_{\rm train}
   \left[\mathbb E\{F_s(\bar G)-F_s(g_{\rm J})\mid x\}\right].
\]
This follows by telescoping $V_s$ along the training process.
The difference inside the outer expectation is bounded in
absolute value by
\begin{equation}\label{eq:joint-weak}
 L_s\|u_P-u_Q\|+\frac{M_s}{2B}\|K_P-K_Q\|_*
 +\frac{M_s R^2}{B^2}\left[1+
 \frac{1+\sqrt3}{3}\sqrt{rB}\right],
\end{equation}
where $L_s,M_s$ bound the Lipschitz constants of $F_s,\nabla F_s$,
$r=\operatorname{rank}K_P$, $R=\max_{i\in\operatorname{supp}P}\|G_i-u_P\|$
and $\|\cdot\|_*$ is the nuclear norm.

The first two terms compare Gaussian laws. Shift the mean and
then interpolate the covariance linearly. Gaussian integration
by parts gives the covariance derivative of the expectation as
$\mathbb E\operatorname{tr}((K_P-K_Q)\nabla^2 F_s)/(2B)$.
One can add isotropic noise of vanishing variance before taking
the limit to cover singular covariances.

For the last term put $A=G-u_P$ under $P$ and
$Z\sim N(0,K_P)$. Both are centered since
$\mathbb E_P G=\mathbb E_P G_*$. In the batch mean replace
independent copies of $A/B$ by $Z/B$ one at a time.
The first replacement costs at most $M_s R^2/B^2$ by cancellation
of the linear terms and $\mathbb E\|Z\|^2\le R^2$. With $j\ge1$ copies
already replaced, averaging over their sum smooths $F_s$
on the range of $K_P$. In direction $a$ in that range the
third derivative is bounded by
\[
 M_s\|a\|^2\,\frac{B}{\sqrt j}\sqrt{a^\top K_P^\dagger a} ,
\]
with $\dagger$ the pseudoinverse. Indeed take two derivatives
on the function restricted to this range, bounded almost
everywhere by $M_s\|a\|^2$, and one on the Gaussian density,
whose directional derivative has $L^1$ norm bounded by the
remaining factor. Taylor terms through degree two cancel by
matching moments. For $a=A,Z$, $\mathbb E[a^\top K_P^\dagger a]=r$
and their fourth norm moments are bounded by $R^4,3R^4$,
respectively. Applying Cauchy--Schwarz to the third-order
remainders and summing $\sum_{j=1}^{B-1}j^{-1/2}\le2\sqrt B$ gives
\eqref{eq:joint-weak}.

For fixed $T$ the constants can be bounded independently of
$B$. At each coordinate write the Adam ratio as
$c^\top v/(\|v\|+\epsilon)$, where $v$ lists past gradients
weighted by the square roots of the bias-corrected second-moment
weights, and $c$ rescales the first-moment weights accordingly.
This map is bounded by $\|c\|$. Its gradient tends to $c/\epsilon$
at zero and its Hessian away from zero is bounded by
$5\|c\|/\epsilon^2$, giving a globally Lipschitz first derivative
even at initialization. Parameters therefore stay in a compact
set on which document gradients are smooth. With common normals
for later J steps the chain rule bounds both Lipschitz constants
by polynomials in the norms of these normals, with finite means.
For $Q=P$ the resulting weak error is $O_T(B^{-3/2})$.
Appendix~\ref{app:crossing-bound} makes the bound uniform over
answer lengths and gives conditions for locating a reversal.

\subsection{Predicting trajectories at two new batch sizes}\label{app:noise-test}

The mean retrieval coefficient rose later than predicted in
Appendix~\ref{app:address}. A pilot on the first twelve forecast
initializations suggested that sampling the gradient fluctuations
jointly delays the predicted rise. We tested this explanation
on new networks and two new batch sizes. The previous batch of
128 is excluded from the tests.

\paragraph{Design.}
Use the four-attribute setting of Appendix~\ref{app:address},
with 15 reports per training example, a flip probability of .15,
a one-cycle evaluation window and 32 cycles of continuation.
Keep the same AdamW schedule and vary batch size, holding
updates fixed. This also varies the number of labels. Each
of 64 independent test blocks (192001--192064) contains four
models, crossing widths 4 and 32 with batches of 32 and 512.
Widths share training data. The smaller batch uses the first
32 documents of the larger one at each step. Initializations
are shared across batch sizes at each width.

All forecasts use the same 32 independent initialization blocks
(191001--191032), disjoint from validation, and 2,464 weighted
paths. They differ in how they propagate the gradient moments.
D uses one deterministic trajectory per initialization. I and
J each draw Gaussian gradients for one trajectory per initialization,
with diagonal and full covariance, respectively. They reuse
their standardized noise across batch sizes to estimate marginal
means. This coupling does not reproduce the joint fluctuations
of nested batches. The design and forecasts were saved locally
before training the validation models. No continuation samples
are used. Checkpoints are $32,64,\ldots,256,320$, plus initialization
for plotting and interpolation.

\paragraph{Predictive comparisons.}
Here all width gaps use 32 minus 4. For each block we averaged
the reduction in squared error over the two batch sizes and
nine nonzero checkpoints. The four prespecified quantities
were $r_{\rm addr}$, the attention contrast of
Appendix~\ref{app:address}, $H$ and $W$. J improved on both D
and I for all four, using one-sided paired $t$ tests with Holm
correction over the eight comparisons (largest adjusted
$p=7.88\cdot10^{-13}$, conditional on the fixed forecasts).
The table gives root mean squared error against the 18 validation
means. Its last two columns separate the J forecast by batch.
The rows below the line are descriptive. The last two rows
use the width-32 effect on alternating power, with the history
or the scores in both blocks permuted.

\begin{center}\small
\begin{tabular}{lrrrrr}
\toprule
Quantity & D & I & J & J at 32 & J at 512\\
\midrule
Retrieval & .2660 & .2630 & .1233 & .1513 & .0866\\
Attention & .1045 & .1082 & .0690 & .0402 & .0889\\
Free entropy $H$ & .04102 & .03985 & .01635 & .02146 & .00861\\
$10^3 W$ & 2.973 & 3.011 & .952 & 1.212 & .585\\
\midrule
$10^3 S$ & 5.815 & 5.410 & 3.402 & 4.091 & 2.533\\
$10^3 C$ & 12.308 & 12.431 & 3.983 & 5.091 & 2.408\\
Teacher CE & .02751 & .02797 & .01305 & .01645 & .00836\\
Input power gap & .925 & .888 & .568 & .649 & .472\\
Score power gap & .855 & .916 & .400 & .363 & .434\\
\bottomrule
\end{tabular}
\end{center}

To assess finite forecast precision, subtract the sample variance
of each predictor divided by 32 from its squared error. The
validation variance cancels in the difference. We resampled
forecast and test blocks independently 10,000 times, keeping
their internal pairings and recomputing the correction. All
eight pointwise 95\% percentile intervals for improvement
exclude zero. As a further comparison, give D the best common
integer shift in $[-320,320]$ per metric in hindsight, using
linear interpolation and constant endpoints. Its errors in
the first four rows are $.156,.104,.02588,2.097$, still above
J. For input power this control beats J ($.516$).

\paragraph{How much of the timing error remains?}
At width 32 the mean address coefficient reaches $1/2$ at
245.4 and 135.7 updates by interpolation between checkpoints.
D predicts 156.9 and 113.2, I predicts 160.2 and 113.1, and
J predicts 209.2 and 118.8. J recovers 90.4 of the observed
109.7 updates of delay. One of 64 small-batch evaluation runs
and one of 32 small-batch D trajectories never crossed. All
others crossed by step 320. These are times for the ensemble
mean. The $W$ gap remained positive at every evaluated nonzero
step, even as the contribution of differences between attributes
overtook that of the pooled count.

\paragraph{Checking the training paths.}
On J trajectories for the first four initializations, compare
moments at the same parameters using all $2^{15}$ documents
and the reduced support. Let $u=\nabla_\theta r_{\rm addr}$
at the current parameters. Before AdamW normalization the
noise variance along this direction is $u^\top K_P u/B$.
At width 32, the median ratio to the diagonal approximation
across both batches was .64 at initialization, then 11.8, 18.2,
19.5 and 14.6 at steps 96, 160, 224 and 320. At step 160 the
median relative error from replacing $K_P$ by $K_Q$ in the
directional variance was 46\%, and the median relative norm
error in the gradient mean was 32\%. Retaining correlations
and integrating the training law are separate issues.

\paragraph{A separate test of full integration.}
After seeing the results above we replaced the compressed
support in J by all 32,768 training documents. Two documents
sharing their first 14 reports have identical causal inputs.
We combine their derivatives before backpropagation, retaining
separate random coefficients on the two final labels. This
requires 16,384 distinct inputs. We kept the 32 initialization
seeds and all optimizer settings. This integrates the gradient
mean and covariance exactly up to numerical error. The Gaussian
law of the batch gradient is still an approximation.

On the first test, the full calculation placed the two retrieval
times at 249.0 and 133.6, compared with 245.4 and 135.7. We used
these data in developing the comparison. We therefore locked
the forecasts and repeated the experiment on 64 disjoint blocks
(193001--193064), again with both widths and batch sizes. The
four primary tests compared full integration with compressed J
on this replication, preserving the original aggregation and
using Holm correction over the four tests.

\begin{figure}[htbp]
\centering\includegraphics[width=.97\linewidth]{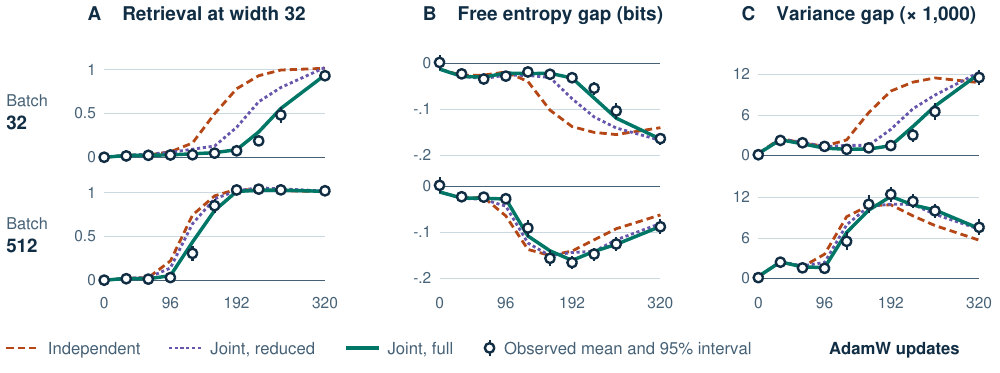}
\caption{Four attributes, 32 cycles. A measures retrieval beyond count
and last sign. B and C give width 32 minus 4. The lines use Gaussian
gradients. All predictions preceded the 64 replication blocks.
Intervals are pointwise.}
\label{fig:gradients}
\end{figure}

All four comparisons favored full integration (Figure~\ref{fig:gradients}, largest adjusted
$p=.000192$). As in the first test, all pointwise resampling
intervals for the corrected reductions exclude zero. The table
reports root mean squared errors on the replication, with I
and J using the same reduced support as before.

\begin{center}\small
\begin{tabular}{lrrrr}
\toprule
Quantity & I & J & Full joint & Correct signs, full\\
\midrule
Retrieval & .3027 & .1670 & .0526 & 18/18\\
Attention & .1021 & .0710 & .0245 & 18/18\\
Free entropy $H$ & .04547 & .02299 & .00897 & 18/18\\
$10^3 W$ & 3.444 & 1.443 & .558 & 18/18\\
\midrule
$10^3 S$ & 5.125 & 4.037 & 3.154 & 17/18\\
$10^3 C$ & 14.253 & 6.059 & 2.358 & 18/18\\
Teacher CE & .03264 & .01845 & .00627 & 18/18\\
Input power gap & .971 & .653 & .141 & 18/18\\
Score power gap & .939 & .502 & .122 & 17/18\\
\bottomrule
\end{tabular}
\end{center}

\paragraph{Two different times.}
At width 32 the mean retrieval coefficient reaches $1/2$.
Separately, the main source of the width gap in $W$ shifts
from the pooled count to differences among attributes when
$2\Delta U-\Delta W$ crosses from positive to negative
($\Delta$ denotes width 32 minus 4). We interpolate the first
such crossing after the first nonzero checkpoint. The intervals
resample the 64 replication blocks 10,000 times. All resampled
mean curves crossed.

\begin{center}\small
\begin{tabular}{lrrrr}
\toprule
Event & Batch & Reduced J & Full joint & Replication (95\%)\\
\midrule
Retrieval & 32 & 209.2 & 249.0 & $258.2\ [249.4,268.8]$\\
 & 512 & 118.8 & 133.6 & $139.3\ [135.0,143.3]$\\
Variance composition & 32 & 172.5 & 239.3 & $243.5\ [227.9,259.3]$\\
 & 512 & 102.8 & 128.3 & $136.3\ [132.5,140.0]$\\
\bottomrule
\end{tabular}
\end{center}

The time estimates describe averages. At batch 32 only 60 of
64 test models and 31 of 32 full-law forecasts at width 32
reached the retrieval threshold individually. Both timing
forecasts are early at both batch sizes. Checkpoints are 32
or 64 updates apart, so the decimals indicate interpolation
only. Each schedule uses a different number of documents.

\paragraph{What keeps the variance gap positive?}
As a descriptive check, we computed $C$ directly from two-time
probabilities. In all 18 replication means the covariance term
$31\Delta C/128$ accounted for 98.6--105.4\% of $\Delta W$.
At step 160 and batch 512 it contributed $+.011106$, while
the single-position term $-\Delta S/128$ offset $.000127$,
leaving $+.010979$. The full forecast gave $+.010119$.
A share above 100\% means the two terms act in opposite directions.

\subsection{Where must the first reversal occur?}
\label{app:crossing-bound}

Fix two widths, the architecture and initialization of
Appendix~\ref{app:network-tests}, $T$ AdamW steps with fixed
hyperparameters and positive denominator stabilizer, a window
$k\ge1$ and $m$ attributes. Use a fixed prompt law with at
least $k$ reports, resetting positions at every prediction.
Let $D_n$ be the
difference in expected $W_n$ between the widths after training
on fresh batches of size $B$. Take either order for the difference.
Let $\widehat D_n$ average the corresponding forecasts from $J$
with $Q=P$ over $M$ independent blocks, each including random
initialization and all gradient draws. A block can couple the
widths and supplies the entire curve. We locate the crossing of
the mean gap, which can exist even if some blocks never cross.

\paragraph{One bound for all answer lengths.}
There are finite constants $A,V,L$ independent of $B,M$
and answer length such that, in exact arithmetic,
for $0<\alpha<1$, with probability at least $1-\alpha$,
\begin{equation}\label{eq:all-lengths}
 \sup_{n\ge1} n|\widehat D_n-D_n|
 \le A B^{-3/2}
 +\frac{V+L\sqrt{2\ln(1/\alpha)}}{\sqrt M}
 =:\epsilon .
\end{equation}
The first term controls the Gaussian approximation, the second
the number of forecast blocks. A finite validation sample has
its own uncertainty. The constants can be large even for short
windows. We use the bound for its scaling, without assigning
its coverage level to empirical intervals.

\begin{proof}
At fixed $T$, AdamW's bounded ratios
(Appendix~\ref{app:joint-noise}) keep all parameters except the
initially Gaussian embeddings uniformly bounded. Layer normalization
with positive stabilizer has bounded output and bounded derivatives
of each fixed order for bounded gain and bias. It precedes each
residual branch and the readout. Hence even for unbounded embeddings
the logits and their first three parameter derivatives are uniformly
bounded. In particular both bit probabilities are at least some
$a>0$ at every suffix.

Write $K$ for the suffix transition matrix and $\Pi$ for the matrix
with stationary rows. Each entry of $K^k$ is at least $a^k$.
Subtracting the common mass from all rows gives geometric
convergence to $\Pi$, uniformly in the parameters above.
In fact $R_t=K^t-\Pi$ has norm $O(\rho^t)$ for some $\rho<1$
even including its first two parameter derivatives. The stationary
row solves a nonsingular linear system after imposing normalization.
Its derivatives are bounded by compactness of the allowed transition
matrices. Differentiating $R_t=(K-\Pi)^t$ for $t\ge1$ inserts
at most two bounded factors among geometrically decaying powers.
Increasing $\rho$ absorbs the polynomial in $t$.

Let $f$ return the last bit of a suffix. For generated times
$i,i+mh$ let $c_{i,h}$ average their conditional covariance over
prompts. For prompt suffix $x$ the covariance is
\[
 \nu_i(f\cdot R_{mh}f)-(\nu_i f)(\nu_i R_{mh}f),
 \qquad \nu_i=e_x^\top K^i ,
\]
where the dot denotes pointwise multiplication. Replacing $\nu_i$
by the stationary row gives $c_h$. Thus $c_h=O(\rho^h)$ and
$c_{i,h}-c_h=O(\rho^{i+h})$, also through two derivatives.
Writing $b_0=1$ and $b_h=2$ for $h>0$ gives
\[
 n W_n=\frac1{mn}\sum_{h=0}^{n-1} b_h
 \sum_{i=1}^{m(n-h)} c_{i,h}
 =\Gamma+\frac{\Lambda}{n}+O(\rho^n/n),
\]
where
\[
 \Gamma=\sum_{h\ge0} b_h c_h,\qquad
 \Lambda=\sum_{h\ge0} b_h
 \left[\frac1m\sum_{i\ge1}(c_{i,h}-c_h)-h c_h\right].
\]
Indeed, extend the geometric sums, increasing $\rho<1$ again
to absorb polynomial factors. This expansion holds through two
derivatives, so the constants in \eqref{eq:joint-weak} for the
terminal statistic $nW_n$ are uniformly bounded in $n$.
Sum the bound over $T$ and both widths and average over
initializations to obtain the first term of \eqref{eq:all-lengths}.

For one forecast block write $Z_n$ for its gap times $n$, and
$Z_0=0$. The expansion gives
$L=\sup_n\|Z_n\|_\infty<\infty$ and
$V=\sum_{n\ge1}\|Z_n-Z_{n-1}\|_\infty<\infty$,
with suprema over possible blocks and batch sizes. The expected
supremum of the centered sample mean is at most $V/\sqrt M$
by summing the standard errors of its increments. Replacing one
block changes that supremum by at most $2L/M$. The bounded
differences inequality gives the second term.
\end{proof}

\paragraph{Eventual direction.}
Each $W_n$ eventually decreases strictly. To see why,
let $\pi$ be the stationary row and $u=\sum_{h\ge0}R_{mh}f$.
Then $u-K^m u=f-\pi f$ and
\[
 \Gamma=2\pi[(f-\pi f)u]-\pi[(f-\pi f)^2]
 =\pi[u^2-(K^mu)^2]>0 .
\]
The last expression averages conditional variances of $u$
after $m$ steps. If it vanished, the self-loop at the all-zero
suffix would force $u=K^mu$ there, contradicting $\pi f>0$.
Hence $W_n-W_{n+1}\sim\Gamma/n^2$. Likewise, the first nonzero
coefficient in $(\Delta\mathbb E\Gamma,\Delta\mathbb E\Lambda)$,
if any, gives the eventual sign of both $D_n$ and
$D_n-D_{n+1}$. This leaves room for several early reversals.

\paragraph{Inverting the band.}
Use any simultaneous nodal radii $e_n$, for instance $\epsilon/n$
above. Interpolate $\widehat D_n$ and $\widehat D_n\pm e_n$
separately between integers to get $\widehat D,U,L_-$, respectively.
Starting at any integer $a$ with $L_-(a)>0$, let $r(g)$ be
the first $x\ge a$ with $g(x)\le0$, or $+\infty$ if absent.
On the coverage event,
\[
 r(L_-)\le r(D)\le r(U).
\]
Indeed $r$ is monotone for the pointwise order and $L_-\le D\le U$.
Both endpoints are sharp given just the nodal bands. Ceilings
bound the first nonpositive integer. Restart at a later certified
positive node to bracket another reversal. Negate the gap and
swap the band edges for upward crossings. Within each segment
$[j,j+1]$ the true curve is strictly decreasing whenever
$L_-(j)>U(j+1)$, yielding a test for uniqueness on a run of segments.
If $L_-$ stays positive through integer $j$ and $U(j+1)<0$,
all curves first cross on this same segment. Evaluating the linear
forecast at the true root then gives
\[
 |r(D)-r(\widehat D)|\le
 \frac{\max(e_j,e_{j+1})}{\widehat D_j-\widehat D_{j+1}}.
\]
This denominator uses only the forecast. A band that permits
no crossing at all gives no finite upper bound on its timing.

\subsection{How many cycles does a reversal take?}\label{app:cross-test}

Give both widths a suffix of $k=4r$ bits from $r$ cycles of
the four-attribute source. Between consecutive reports of an
attribute the network makes three other choices. Does its ability
to use all these reports matter for the first change in the
ordering of $W$?

\paragraph{A baseline that uses only the source.}
Compare the population CE optimum with $r$ cycles of history
against a reader that always predicts a fair coin. The prompt
is drawn from the source. Each of the four attributes appears
once per cycle and the attributes are independent. Hence it
suffices to study a single attribute, with its own last $r$
reports as the state $s$. Put $b=(1-2p)^2$.
The fair reader has $W_0(n)=1/(4n)$. For any integer $r\ge1$ and $0<p<1/2$, the ratio
$W_r(n)/W_0(n)$ increases strictly from below one to above one.
The first integer $n_r$ with $W_r(n_r)\ge W_0(n_r)$ satisfies
\[
 n_r\asymp_p\tau_r^{-1/2}
 \asymp_p r^{1/4}\exp(Cr/2),\qquad C=-\ln(2\sqrt{p(1-p)}).
\]
Here $C$ denotes the exponent of Theorem~\ref{thm:window}.
The fair reader has higher token entropy throughout.

To see why, let $\pi$ be the true $r$-report marginal and
$\mu(s)$ the conditional sign mean. The reader appends $x=\pm1$
with probability $(1+x\mu(s))/2$ and drops the oldest report,
giving state $s^x$. This transition preserves $\pi$, since the
joint law before dropping a report is the true $(r+1)$-report
law. Let $F_j(s)$ be the expected sum of the next $j$ signs,
starting with $F_0=0$. For one draw with $j$ draws left including
itself define
\[
 g_j(s)=1+\frac{F_{j-1}(s^+)-F_{j-1}(s^-)}2,\qquad
 A_j=\mathbb E_\pi[(1-\mu(s)^2)g_j(s)^2].
\]
By \eqref{eq:innovation} and stationarity,
$4nW_r(n)=n^{-1}\sum_{j=1}^n A_j$. The posterior odds of
the positive attribute are $((1-p)/p)^{\sum_i s_i}$.
Thus increasing any sign strictly increases the probability
of the next positive report. Use the same uniform draws in
the two chains starting at $s^+$ and $s^-$. Their order is
preserved, and there is positive probability that their newest
signs stay distinct for any given finite number of steps.
Each additional future report therefore increases $g_j(s)$
strictly. This proves strict increase of the ratio.

At $n=1$ the ratio equals $1-\mathbb E_\pi\mu^2<1$.
For fixed $r$, conditioning on the prompt subtracts only
$O_r(n^{-2})$ from the stationary frequency variance.
Indeed, in any $r$ steps there is a fixed positive probability
of overwriting both windows with common draws, so differences
in expected total counts are bounded uniformly in $n$.
Stationary sign covariances are nonnegative at all lags
(Appendix~\ref{app:window}) and equal $b$ at lag one.
Consequently the limiting ratio is at least $1+2b$.
For the scale as $r$ grows, if $n^2\tau_r\to0$ then the ratio
tends to $4p(1-p)<1$ by Theorem~\ref{th:uniform-window}.
At $n=\lceil K/\sqrt{\tau_r}\rceil$ the lower bound in
Theorem~\ref{th:warm} makes the ratio exceed one for sufficiently
large fixed $K$. These two bounds give the stated order.

For $p=3/20$ the first reversals occur at 2, 3 and 4 cycles
respectively. For one report $\mu(s)=bs$ and
$A_j=(1-b^2)(1+\cdots+b^{j-1})^2$. For two reports
$\mu(x,y)=\lambda(x+y)$ with $\lambda=b/(1+b)$.
The effect of one choice on the expected sign $i$ steps later
obeys $h_{-1}=0$, $h_0=1$, $h_i=\lambda(h_{i-1}+h_{i-2})$
for $i\ge1$. Hence $A_j=(1-2b\lambda)(\sum_{i=0}^{j-1}h_i)^2$.
For three reports the exact mean is
\[
 \mu(x,y,z)=\frac{b(1+b)(x+y+z)-2b^2xyz}{1+3b}.
\]
Use the eight states in the recursion
$F_j(s)=\sum_{x=\pm1}(1+x\mu(s))(x+F_{j-1}(s^x))/2$.
Rational arithmetic yields the following gaps, rounded to
six decimals. Their strict signs and monotonicity of the ratio
certify the unique change of ordering at integer lengths.
\begin{center}\small
\begin{tabular}{rrr}
\toprule
History $r$ & $W_r(r)-W_0(r)$ & $W_r(r+1)-W_0(r+1)$\\
\midrule
1 & $-.060025$ & $+.027935$\\
2 & $-.007845$ & $+.027439$\\
3 & $-.000230$ & $+.018692$\\
\bottomrule
\end{tabular}
\end{center}
This baseline gives the same prediction at every training
step and batch size. It assumes complete use of the suffix by
one reader and complete forgetting by the other.

\paragraph{Test design.}
We saw a reversal from one to two cycles in the networks of
Appendix~\ref{app:noise-test} when we later evaluated shorter answers. We also inspected
full-law predictions at windows 6, 8 and 10 before choosing
all whole cycles that fit within 14 bits. We recorded the grid
and analysis plan, fixed the forecasts, then trained on 64 new
independent blocks (194001--194064), with the same initialization
law, minibatch coupling, architecture and optimizer as in that
appendix. No trial weights, logits or outputs enter the forecasts.
We used the existing 32 simulation blocks for D, J and the full
calculation. The reported forecasts average over initializations and,
where applicable, normal draws.

Each block contains widths 4 and 32 and batch sizes 32 and 512.
Evaluate after 128, 192 and 320 updates with one, two and three
cycles of visible history. At each step we reset positions.
For each of these 18 settings we compute conditional moments
at $n=1,\ldots,32$ generated cycles, averaging over true prompt
suffixes. Thus there are 576 grid points but only 64 independent
training blocks. Gaps are wide minus narrow. Figure~\ref{fig:crossing}
averages the gaps and their contributions with equal weights
over the 18 settings in A and B.

\paragraph{Testing the gap magnitude.}
For one block compare squared errors in predicting $\Delta W$,
averaged over all 576 points. We tested improvement of the full
forecast against four fixed alternatives by paired one-sided
$t$ tests on these block scores, with Holm adjustment across tests.
All four favored the full forecast, the largest adjusted
$p$ being $6.63\times10^{-9}$. Pointwise percentile intervals for
all four reductions also excluded zero in 10,000 independent
resamples of the two sets of blocks, preserving the internal pairing
of each. The tests condition on the saved forecasts.

\begin{center}\small
\begin{tabular}{lrrrr}
\toprule
Forecast & $10^3$ RMSE & Signs & Integer hits & Crossing MAE\\
\midrule
Zero &16.70&0&0&---\\
Optimal and fair &31.72&574&16&.413\\
D &6.77&564&10&.727\\
J on reduced support &5.19&565&10&.676\\
Full, pooled by window &8.36&574&16&.267\\
Full &1.87&575&17&.140\\
\bottomrule
\end{tabular}
\end{center}

RMSE uses the 576 observed mean gaps. Signs count strict agreement.
Pooling averages the full forecast across both batch sizes and
the three training times for each window. This descriptive control
removes dependence on the training schedule. The optimal and fair
readers often locate the reversal but greatly overstate the gap,
even giving larger squared errors than zero.

\paragraph{Timing and uncertainty.}
Every nonzero forecast and each measured mean curve starts
negative and crosses once on this grid. The integer time is the
first cycle count with nonnegative gap. The last column gives mean
absolute error in cycles when interpolating adjacent gap means
linearly. At batch 512, update 128 and window 8 the full forecast
gave 3.089 versus 2.915 observed, the only integer miss.

We resampled the 64 trial blocks 10,000 times, taking the maximum
absolute deviation across all 576 points in units of each original
standard error. Its 95th percentile was 3.228. The resulting
approximate simultaneous band excluded zero at 566 points.
Both the ideal comparison and the full forecast agreed with all
566 signs. Inverting the band as in Appendix~\ref{app:crossing-bound}
determined nine integer times uniquely. The full forecast was
inside 15 of 18 interpolated intervals. These intervals concern
uncertainty in the measured curve. The near tie on integer timing
motivated the additional test below.

\paragraph{Why does the sign change?}
The narrow model had higher test CE in all 18 settings, and higher
free entropy and within-prefix variance at every length.
Averaging over settings, its entropy advantage was .098 bits
at one cycle and .101 at 32 cycles. The variance contributions
in Section~\ref{sec:measure}, in units of $10^{-3}$, were
\begin{center}\small
\begin{tabular}{rrrrr}
\toprule
$n$ & $\Delta\bar v/(4n)$ & $\Delta v_{\rm path}/(4n)$ &
$(n-1)\Delta C/(4n)$ & $\Delta W$\\
\midrule
1&$-31.758$&$-.668$&0&$-32.426$\\
2&$-15.919$&1.982&8.446&$-5.490$\\
3&$-10.640$&2.831&13.745&5.936\\
8&$-4.030$&2.511&18.179&16.659\\
32&$-1.020$&.871&9.637&9.488\\
\bottomrule
\end{tabular}
\end{center}
Within one cycle the prefix already varies across answers
because earlier attributes have been generated. Its contribution
need not vanish at $n=1$. At 32 cycles, $\Delta S$ and
$\Delta C$ were both positive in all 18 settings.
The full forecast gave RMSEs of .00699 bit for entropy,
.00461 for $S$ and .00852 for $C$, omitting the 18 cases
without a pair of reports for $C$. It got 554 of 558 covariance
signs right. The calculations use the exact suffix law with
an independent check via raw count moments and state occupancy.

\paragraph{A fresh test where predictions disagree.}
The full forecast and the two ideal readers disagreed on exactly
three signs. We kept all forecasts fixed. After seeing the
first 64 blocks, we specified two-sided tests on these three
points, chose 640 new independent blocks (201001--201640)
using the pilot variances, and trained all four models per block.
We stopped at step 320 for batch 32 and 128 for batch 512.
The initial 64 blocks are excluded. Each row gives $10^3\Delta W$
and a two-sided Bonferroni $t$ interval with joint nominal coverage
95\% over three rows. The last column reports the first integer
reversal on the separate eight-cycle grid.

\begin{center}\small
\begin{tabular}{rrrrrrrc}
\toprule
Batch & Step & $k$ & $n$ & Ideal & Full & New mean [interval] & First\\
\midrule
32 &320&12&4&18.69&$-2.18$&$-1.29\ [-2.18,-.40]$&5\\
512&128&8&3&27.44&$-.46$&$+.91\ [+.54,+1.28]$&3\\
512&128&12&4&18.69&$-2.45$&$-1.17\ [-1.48,-.85]$&5\\
\bottomrule
\end{tabular}
\end{center}

All three signs repeated (largest Holm-adjusted two-sided
$p=.000542$). With three visible cycles, the learned models
took an extra cycle to reverse relative to the ideal readers.
With two visible cycles and batch 512 the full calculation
predicted a delay that did not occur. The error persisted with
ten times as many test blocks. Both D and reduced J also gave
negative signs in all three rows. These tests separate the
learned forecasts from the ideal comparison at selected points.
The ranking among learning models uses the original grid.

\paragraph{Why the middle row is fragile.}
In units of $10^{-3}$, the predicted contribution from
cross-cycle covariance was $7.50$ and the measured value was
$7.33$. The other two terms together were $-7.96$ and $-6.42$,
enough to reverse the sign. The original 32-block prediction
had a Monte Carlo standard error of $.66$, larger than its
magnitude. After seeing this result we ran 128 additional
forecast blocks (202001--202128) at batch 512 and step 128
with the same Gaussian law. These gave $1.08$ with a pointwise
95\% simulation interval $[.33,1.83]$ in the middle row and
$-1.17$ $[-1.79,-.55]$ in the last. The middle sign is sensitive
to the simulation draws. The retrospective calculation leaves
all original scores unchanged.

\paragraph{Ruling out a later reversal at one cycle of context.}
Here $k=m=4$. We conditioned on the saved logits and checked
the six full forecasts and six trial means (two batch sizes,
three checkpoints) retrospectively. For each curve let
$Y_n=n^2\Delta W_n$, width 32 minus 4. All twelve have
$Y_1<0<Y_2$ and $Y_n$ strictly increasing for every integer
$n\ge1$. Thus the crossing between one and two cycles is unique
even beyond the evaluation grid. This statement concerns the
archived means over 32 forecast or 64 trial blocks.

To see how a finite check suffices, let $P$ advance one cycle
on the 16 suffixes. For every saved kernel,
$\sum_y\min_x(P^8)_{xy}>.9$. Hence after $t$ cycles the maximum
total variation between rows is at most
$d_t=.1^{\lfloor t/8\rfloor}\le8(3/4)^t$.
For any bit coordinate, its stationary lag-$h$ covariance has
magnitude at most $d_h/4$ by Cauchy--Schwarz, since its conditional
mean has range at most $d_h$. Starting at cycle $i$ from a given
prompt changes that covariance by at most $3d_i d_h$.
Indeed the state law is within $d_i$ of stationarity. Subtract
the minimum from the conditional mean, then bound changes in the
product expectation and each factor of the product of means.

Write $a_n=n^2W_n-(n-1)^2W_{n-1}$ for one model. Adding cycle
$n$ adds the last variance and twice its covariances with earlier
cycles, averaged over prompts and coordinates. Comparing with the
stationary covariance sum gives
\[
 |a_n-\Gamma|\le6\sum_{h=0}^{n-1}d_{n-h}d_h+
 \tfrac12\sum_{h\ge n}d_h\le (384n+16)(3/4)^n=:E_n .
\]
The archive check uses outward rounding for probabilities and
count moments. It verifies the two signs and positive increments
through 64, with $Y_{64}-Y_{63}>.028$ throughout. For $n>64$,
the increment differs from this last one by at most
$2(E_n+E_{64})\le4E_{64}<.001$.

\section{From local entropy to variance}
\label{app:force}
Consider a scored binary report with mean $\mu$ given its full
prefix. Its variance is $v=1-\mu^2$. Let
$f(v)=h_2((1+\sqrt{1-v})/2)$, where $h_2$ is binary entropy.
The function is increasing and concave. Its derivative for
$x=\sqrt{1-v}$ is $\operatorname{atanh}(x)/(2x\ln 2)$, increasing
in $x$ by its power series. Thus for average entropy $H$ and
average local variance $\bar v$,
\[
 f^{-1}(H)\le\bar v\le H.
\]
Jensen's inequality and the chord through the endpoints give the
two bounds. They are attained by a constant absolute mean and a
mixture of deterministic and fair draws, respectively.

\section{Which part of the word-frequency variance changes?}
\label{app:lex}
For a fixed generator let $m_i=E[F_i\mid\mathcal F_{i-1}]$,
$U=\sum_i m_i$, $E_0=\sum_i(F_i-m_i)$.
Write $\langle X,Y\rangle_0$ for the expected trace of
within-prompt covariance. With $V=\langle T,T\rangle_0/n^2$,
define
\[
 A_0=\frac1n\sum_i E\|F_i-m_i\|^2,\quad
 B_0=\frac1n\langle U,U\rangle_0,\quad
 L_0=\frac2n\langle U,E_0\rangle_0.
\]
Then
\[
 nV=A_0+B_0+L_0,\qquad
 B_0=\frac1{2n}\sum_i E\|\Delta b_i\|^2.
\]
The first equality follows from orthogonality of the residuals.
For the second, take successive conditional expectations of $U$.
Terms through $m_i$ are known before draw $i$. For later terms the
tower property gives $E[\sum_{j>i}m_j\mid\mathcal F_i]=b_i(X_i)$.
The two-draw argument for \eqref{eq:innovation} proves the formula.
Likewise $A_0=(2n)^{-1}\sum_i E\|\Delta F_i\|^2$.
Thus $B_0/A_0$ compares squared changes in future expected counts
and in the current feature. A model can change its future
probabilities even when both token choices score zero.

\paragraph{Replaying native continuations.}
For each of the four settings we replay the 256 saved paths using
the original FP32 checkpoint and context policy. We sum the
probabilities of all vocabulary entries matching each word. The
maximum absolute difference between original and recomputed entropy
is below $.001$ bit. Since a token contributes to at most one
word, $A_0$ is estimated by averaging $\sum_j m_{ij}(1-m_{ij})$.
For $B_0$ and $L_0$ use sample covariances within each prompt with
divisor 15. The sample counterpart $\widehat D_0$ of
$\langle E_0,E_0\rangle_0/n$ need only agree with $\widehat A_0$
in expectation. The exact sample sum uses $\widehat D_0$.
\begin{center}\small
\begin{tabular}{llrrrrrr}
\toprule
Model & Window & $nV$ & $A_0$ & $D_0$ & $B_0$ & $L_0$ & $B_0/A_0$\\
\midrule
160M&Full&.4193&.1869&.1889&.1967&.0337&1.053\\
&16&.3342&.1647&.1655&.1470&.0218&.892\\
410M&Full&.5654&.1833&.1821&.3344&.0489&1.824\\
&16&.3167&.1562&.1509&.1678&$-.0019$&1.074\\
\bottomrule
\end{tabular}
\end{center}
For 160M and 410M respectively, the changes in $B_0$ are
$-.0498$ $[-.0684,-.0298]$ and $-.1666$ $[-.2029,-.1290]$.
Changes in $B_0/A_0$ are $-.161$ $[-.285,-.023]$ and $-.750$
$[-.938,-.546]$. In contrast the intervals for the change in
the signed term $L_0$ are $[-.0325,.0076]$ and $[-.0725,-.0295]$.
The changes in $nV/A_0$ are $-.215$ $[-.437,.033]$ and
$-1.057$ $[-1.349,-.741]$. All intervals here use 20,000 paired
resamples of the 16 prompts, pointwise at 95\%.

\paragraph{A change in the frequency of counted tokens.}
The mean probability assigned to any listed word falls from
$.239$ to $.213$ at 160M and from $.250$ to $.211$ at 410M.
As a sensitivity check, replace each feature by
$F_i-q\sum_j F_{ij}$, with $q$ the relative frequencies among
the 33 words pooled over the reference articles. This removes
count changes proportional to the reference mix. The resulting
$B_0/A_0$ falls from $.969$ to $.524$ and from $1.578$ to $.645$.
A fall in full-vocabulary entropy is not required for the local
variance of selected features to fall.

\subsection{A bound for any finite vocabulary}\label{app:information}

How much information about earlier draws must a model use to produce
a given dispersion? Let $X_i$ be the one-hot vector of token $i$ in
an answer of length $n$ to prompt $P$. All quantities below use the
generator's own law. Write $p_i=E[X_i\mid P,X_{<i}]$ for the next
distribution and $m_i=E[X_i\mid P]$ for its mean at that position.
Define
\[
 V_{\rm id}=E\operatorname{tr}\operatorname{Cov}
 \left(n^{-1}\textstyle\sum_i X_i\mid P\right),\quad
 d=\frac1n\sum_i E(1-\|m_i\|^2),\quad
 A_0=\frac1n\sum_i E(1-\|p_i\|^2).
\]
Here $d$ is the probability of different tokens in two independent
answers at a common position, averaged over prompts and positions.
For $A_0$ the two draws share the entire generated prefix.
Let $\mathcal I=n^{-1}\sum_i I(X_i;X_{<i}\mid P)$ in bits. By the
chain rule this is the mean entropy given only prompt and position,
minus $\hf$. For every such generator,
\begin{equation}
 \big(\sqrt{nV_{\rm id}}-\sqrt{A_0}\big)^2
 \le (n-1)(d-A_0) \le (n-1)(\ln 2)\mathcal I .
 \label{eq:memory-info}
\end{equation}
If a state $S_i$ mediates the effect of generated history on the
next draw given $P$, data processing gives
$\mathcal I\le n^{-1}\sum_i I(S_i;X_{<i}\mid P)$.
In particular a state with at most $2^B$ values gives $\mathcal I\le B$.
This budget concerns the generated past. The budget in
Theorem~\ref{th:capacity} concerns hidden attributes on data.
For two policies with $A_1>A_2$ (their respective draw variances),
a reversal $V_1<V_2$ therefore requires
$\sqrt{A_1}-\sqrt{A_2}<
\sqrt{(n-1)\ln 2}\,(\sqrt{\mathcal I_1}+\sqrt{\mathcal I_2})$
by the triangle inequality.

\paragraph{Proof.}
In the space of square-integrable vectors, $\sum_i(X_i-p_i)$ has
squared norm $nA_0$ by orthogonality. Adding $\sum_i(p_i-m_i)$
gives squared norm $n^2V_{\rm id}$. By the reverse triangle
inequality, the change in norm is at most the norm of the added
term. Since $p_1=m_1$, its squared norm is at most
$(n-1)\sum_i E\|p_i-m_i\|^2=n(n-1)(d-A_0)$ by Cauchy--Schwarz.
The positive and negative parts of a probability difference have
equal mass. Hence $\|p_i-m_i\|^2\le \|p_i-m_i\|_1^2/2$.
Pinsker's inequality bounds this by $(\ln 2)D_{\rm KL}(p_i\Vert m_i)$
for KL in bits. Taking expectations and summing gives
\eqref{eq:memory-info}.

\paragraph{Sharpness with one remembered bit.}
Draw a fair sign $Y_1$. For $i>1$ draw conditionally independent
signs of mean $\gamma s_iY_1$, where $0<\gamma<1$ and $s_i\in\{-1,1\}$
is a fixed positional schedule. All schedules store the same bit,
have fair marginals and give
\[
 \mathcal I=1-\hf=\frac{n-1}{n}\left[1-h_2((1+\gamma)/2)\right],
 \qquad
 V_{\rm id}=\frac{(1+\gamma\sum_{i>1}s_i)^2+(n-1)(1-\gamma^2)}{2n^2}.
\]
The variance follows by conditioning on $Y_1$ and summing the two
token variances. The two schedules below can both minimize population
CE in this family, with a common gain across positions and a known clock.

Let $n$ be odd. The data begin with a fair sign. The next $1\le l\le(n-1)/2$ signs are
conditionally independent noisy copies of it with correlation
$\alpha\in(0,1)$, and all later signs are independent fair draws.
Fit one gain $0\le\gamma<1$. For any positive gain, CE requires $s_i=+1$
on the copy positions at the optimum and is indifferent elsewhere.
The mean probability on data that $Y_i=s_iY_1$ for $i>1$ is then
$(1+\alpha l/(n-1))/2$. Binary CE thus selects
$\gamma=\alpha l/(n-1)$, giving test CE exactly $\hf$.
We may choose either all signs positive or equal numbers of each
with the copies positive.

Fix $\alpha$ and let $l/\sqrt n\to\infty$ and $l/n\to0$.
Keeping all signs positive gives
$V_{\rm id}\sim\gamma^2/2\sim(\ln 2)\mathcal I$, so the ratio
of the outer terms of \eqref{eq:memory-info} tends to one.
Balancing signs gives $V_{\rm id}\sim1/(2n)$.
Thus even equal information use, CE and entropy allow an unbounded
ratio of variances. Both variances vanish in this regime. If
$l/(n-1)\to c\in(0,1/2)$, the first tends to $\alpha^2c^2/2$
and the second still vanishes. The gain constraint matters because
an unrestricted predictor can use zero gain at the fair positions.

\section{What persists across a generated document?}
\label{app:text-full}

Suppose one continuation of a prompt uses \emph{the} more often than
the others in its first block of 128 tokens. Does it keep doing so in the last
block? A tendency that persists across blocks can make the
word frequencies of whole documents differ substantially, even when
the prompt is fixed. This is the within-input variation isolated in
Section~\ref{sec:window}.

We test for persistence by giving the same pretrained model either
its full history or just the last 16 tokens. In both Pythia-160M and
Pythia-410M \cite{pythia}, shortening the context raises test loss
and reduces the spread of function-word frequencies across responses
to the same prompt. We can trace most of the drop to weaker associations
between different parts of the response.

\paragraph{Holding the prompt and weights fixed.}
For each of 16 four-token English prompts, we sample 16 continuations
of 512 tokens at temperature one, using the full vocabulary and paired
random draws across conditions. Once the window fills, we recompute
all layers on the last 16 raw tokens, resetting positions. We keep
the weights fixed. We measure $\hf$ along each model's own
continuations and test CE on 512 targets from each of 60 WikiText-103
articles \cite{wiki}.

\paragraph{Measuring the spread of word frequencies.}
For each continuation we count 33 common function words and divide
by 512 to obtain a vector $M$. For each prompt we sum the sample
variances of these frequencies across continuations, then average
over prompts to obtain $V$. We report $R=V/V_{\rm wiki}$, where
$V_{\rm wiki}=.00111037$ is the corresponding sum across articles.
To see where the samples concentrate, we measure the mean Euclidean
distance from each continuation to the model's sample mean for that
prompt ($d_{\rm own}$) and to the WikiText mean ($d_{\rm wiki}$).

\subsection{How much of the decline comes from distant parts of the text?}
\begin{figure}[ht]
\centering
\includegraphics[width=.98\linewidth]{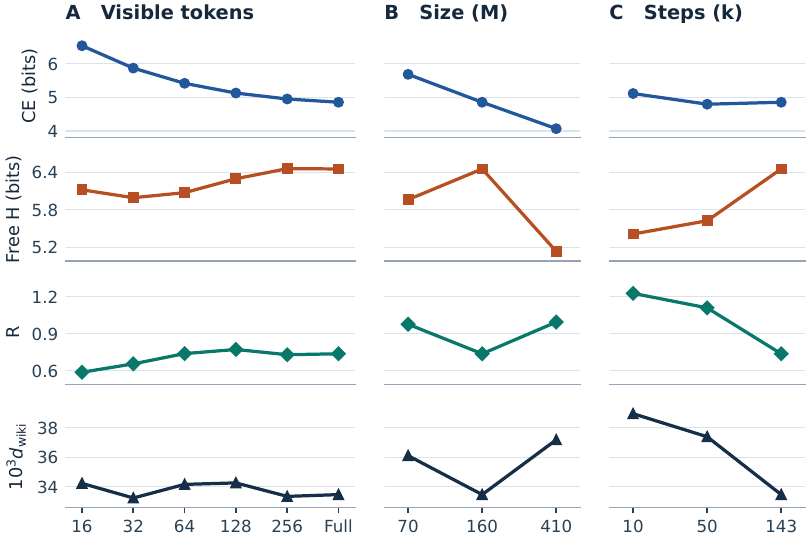}
\caption{Three ways to change predictions in Pythia. We vary (A) the
visible history of the final 160M model, (B) the size of the final
model and (C) the training step of the 160M model. All three columns
include the final 160M model with full history. Lines connect sample
means. Table~\ref{tab:lm} reports one comparison per column.}
\label{fig:lm}
\end{figure}

At 160M, the 16-token limit raises test CE from 4.854
to 6.534 bits and lowers $R$ from .738 to .588
(Figure~\ref{fig:lm}A). To measure persistence over comparable spans of
text, we split each continuation into four equal blocks of
128 tokens. Let $M_i$ be the frequency vector in block $i$ and
$C_{ij}$ the sum of the covariances of each word's frequency in
blocks $i$ and $j$, computed within prompts and averaged across them.
Since $M$ is the average of the four block vectors, \eqref{eq:cov} gives
\[
 V=\underbrace{\tfrac1{16}\sum_{i=1}^4 C_{ii}}_{\text{variation within blocks}}
   +\underbrace{\tfrac1{8}\sum_{1\le i<j\le4} C_{ij}}_{\text{covariance across blocks}}.
\]
Imagine shuffling each block position independently among the
continuations of a prompt. The shuffled documents retain the first
term, while the second vanishes in expectation. At 160M the second
term falls by .000127, accounting for 76\% of the .000166 decline
in $V$. The covariance between the first and last blocks alone falls
from .000152 to .000027.

\begin{table}[ht]
\centering\small
\caption{Paired differences for panels A, B and C of Figure~\ref{fig:lm},
respectively. The window and training comparisons use 160M. Brackets give
95\% percentile bootstrap intervals resampling 16 stems and 60 articles
separately. The last two rows scale distances by $10^3$.}
\label{tab:lm}
\begin{tabular}{@{}lrrr@{}}
\toprule
 & 16 tokens $-$ full & 70M $-$ 410M & 10k $-$ final\\
\midrule
CE & $+1.680$ & $+1.613$ & $+.259$\\
 & $[1.607,1.757]$ & $[1.562,1.665]$ & $[.236,.284]$\\
$\hf$ & $-.334$ & $+.828$ & $-1.043$\\
 & $[-.427,-.242]$ & $[.743,.910]$ & $[-1.128,-.959]$\\
$R$ & $-.150$ & $-.018$ & $+.490$\\
 & $[-.230,-.080]$ & $[-.147,.123]$ & $[.399,.623]$\\
$10^3 d_{\rm own}$ & $-2.882$ & $-.353$ & $+7.468$\\
 & $[-4.215,-1.570]$ & $[-2.081,1.591]$ & $[6.586,8.533]$\\
$10^3 d_{\rm wiki}$ & $+.760$ & $-1.069$ & $+5.467$\\
 & $[-1.116,2.658]$ & $[-2.770,.903]$ & $[3.977,6.768]$\\
\bottomrule
\end{tabular}
\end{table}

We repeated this comparison on Pythia-410M. The 16-token window
again raises CE and lowers $R$, this time from .994 to .557
(Table~\ref{tab:replication}). Covariance across blocks accounts for
70\% of the decline in $V$. The association between the first and
last blocks nearly disappears.

\begin{table}[ht]
\centering\small
\caption{Follow-up on final 410M. Short uses 16 tokens. The same
bootstrap as Table~\ref{tab:lm} gives the paired intervals. The
last three rows are rescaled for readability.}
\label{tab:replication}
\begin{tabular}{@{}lrrrr@{}}
\toprule
 & Full & Short & Short $-$ full & 95\% interval\\
\midrule
CE &4.070 &5.859 &$+1.789$ &$[1.716,1.867]$\\
$\hf$ &5.135 &5.211 &$+.076$ &$[-.031,.177]$\\
$R$ &.994 &.557 &$-.437$ &$[-.573,-.328]$\\
$10^3 d_{\rm own}$ &30.908 &23.554 &$-7.354$ &$[-8.925,-5.714]$\\
$10^3 d_{\rm wiki}$ &37.182 &34.500 &$-2.681$ &$[-5.261,.373]$\\
$10^3 C_{14}$ &.450 &$-.027$ &$-.477$ &$[-.585,-.370]$\\
\bottomrule
\end{tabular}
\end{table}

\paragraph{Which average do the samples approach?}
At both checkpoints the continuations cluster more tightly around
their own prompt mean. The means themselves move farther from the
WikiText mean on average. This movement helps explain why the two
distance measures in Tables~\ref{tab:lm} and~\ref{tab:replication}
tell different stories. As in Section~\ref{sec:window}, conditioning
on the prompt separates fluctuations across its answers from
differences between prompts.

\subsection{Why can a shorter context lower entropy during generation?}
\label{sec:transport}

At 160M, the short window raises test loss on WikiText, yet mean
token entropy falls when the model generates its own continuations
(Table~\ref{tab:lm}). To see how this happens,
imagine pausing a full-context generation and hiding all but the last
16 tokens. We can first ask how the model's uncertainty changes at
that very prefix. We can then let it continue with the short window.
Its choices may lead it to passages where the next token is easier
to predict.

Call the full and short predictors $F$ and $S$. For a horizon of
$N$ tokens, write $E_{ij}$ for the mean next-token entropy of
predictor $i$ on prefixes generated by $j$. Both start from the same
prompt distribution. For example, $E_{SF}$ measures the uncertainty
of the short predictor when we replay the full predictor's paths.
This intermediate measurement separates the two effects,
\[
 \underbrace{E_{FF}}_{\text{full context}}
 \ \xrightarrow{\quad +D_N\quad}\
 \underbrace{E_{SF}}_{\text{hide history on the same paths}}
 \ \xrightarrow{\quad -L_N\quad}\
 \underbrace{E_{SS}}_{\text{generate with short context}} .
\]
The direct change $D_N=E_{SF}-E_{FF}$ holds the prefixes fixed.
The path term $L_N=E_{SF}-E_{SS}$ is positive when the short
predictor finds its own prefixes easier to continue.

\begin{proposition}[Finite-horizon sign criterion]\label{prop:sign}
Let $\delta h_t(x)$ be the entropy of $S$ minus that of $F$ at
prefix $x$ before token $t$. Write $d_t^F$ and $\pi_t$ for the
prefix laws of $F$ and the data, with $\pi_t g$ denoting the
expectation of $g$ under $\pi_t$. Then
\begin{equation}
 \Delta\hf(N)=D_N-L_N,\qquad
 D_N=\underbrace{\frac1N\sum_t\pi_t\delta h_t}_{W_N}
      +\underbrace{\frac1N\sum_t(d_t^F-\pi_t)\delta h_t}_{J_N}.
 \label{eq:sign}
\end{equation}
Equivalently, if $\lambda_t$ is the total probability moved between
tokens by switching from $F$ to $S$, and $c_{t,N}$ is the expected
future entropy lost per unit of moved probability under $S$, then
\[
 L_N=\frac1N\sum_{t=1}^{N-1}d_t^F[\lambda_t c_{t,N}].
\]
Free entropy falls exactly when $L_N>W_N+J_N$.
\end{proposition}

To obtain the first identity, insert $E_{SF}$ between $E_{SS}$
and $E_{FF}$, then add and subtract the mean local change $W_N$ on
data prefixes. The adjustment $J_N$ measures how that change differs
on full-model prefixes. The second identity follows each shift in
token probability through the rest of the continuation.
Appendix~\ref{app:real} gives the derivation and a two-token example
in which identical changes on data prefixes lead to opposite changes
during generation.

\subsection{When does the change in paths outweigh the direct effect?}

Shortening the window makes both models less certain on the same
full-context prefixes. The difference between the two models lies
mainly in the size of this direct effect. By replaying saved
continuations with both windows, we can measure each step in
\eqref{eq:sign} (Table~\ref{tab:threshold}).

\begin{table}[ht]
\centering\small
\caption{Mean entropy changes in bits per token at $N=512$.
$W$ compares predictors on WikiText. Adding $J$ gives the same
comparison on full-model paths. The last two columns forecast
$D-L$ using short continuations started from WikiText or full-model
prefixes. Values are rounded independently.}
\label{tab:threshold}
\begin{tabular}{@{}lrrrrrrr@{}}
\toprule
 & $W$ & $J$ & $D=W+J$ & $L$ & $D-L$ & \multicolumn{2}{c}{Forecast anchor}\\
\cmidrule(l){7-8}
 & & & & & & Real & Full\\
\midrule
160M & $1.174$&$-1.098$&$.076$&$.411$&$-.334$&$-.263$&$-.275$\\
410M & $1.334$&$-.878$&$.456$&$.380$&$+.076$&$+.226$&$+.158$\\
\bottomrule
\end{tabular}
\end{table}

At 160M the direct increase is just .076 bits per token.
The shift to the model's own short-context paths lowers entropy by
.411 bits, more than offsetting that increase. At 410M the path
effect is similar in size, but the direct increase is much larger.
The two effects nearly cancel, leaving an estimated difference of
$+.076$ bits at 512 tokens.

\begin{figure}[ht]
\centering
\includegraphics[width=.98\linewidth]{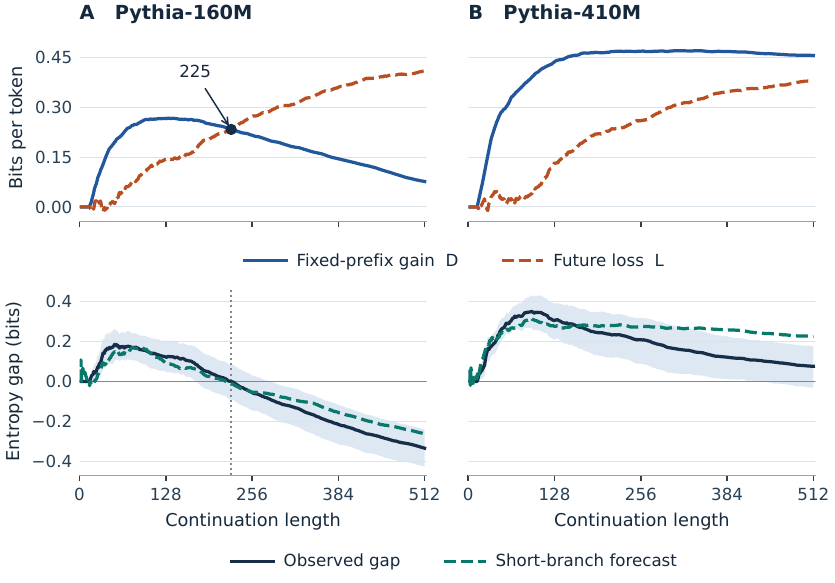}
\caption{Entropy response to a 16-token context limit. Top panels
compare the gain $D_N$ and loss $L_N$ in \eqref{eq:sign}. Bottom panels
show the cumulative mean entropy difference, its pointwise 95\%
stem-bootstrap interval, and the forecast from short continuations
anchored on real prefixes. Each point averages over the first $N$
tokens, so a crossing reflects the accumulated effect of both terms.}
\label{fig:prefix}
\end{figure}

Figure~\ref{fig:prefix} shows how the gap develops. At 160M, entropy
is higher on average over the first 128 tokens with the short window.
Later on, the short model tends to visit prefixes it finds easier
to continue. Around token 225
the cumulative difference turns negative and stays negative through
token 512. At 410M it ends close to zero.

\paragraph{Can short continuations anticipate the reversal?}
We also estimate the gap by starting the short predictor at intervals
along an article or a full-model continuation and letting it generate
at most 128 tokens at a time. Starting from articles places the
160M reversal near token 218. Both approaches overestimate the final
gap at 410M. Appendix~\ref{app:branches} gives the forecasts and
shows how their errors depend on the starting prefixes.

\subsection{What changes across model sizes and training steps?}
With full context, test loss falls as model size grows. Lexical
dispersion follows a different pattern. It is almost as high at 70M
as at 410M and falls between early and late checkpoints of 160M
(Figure~\ref{fig:lm}B--C). One way to sustain an unusual word
frequency is to repeat the same token \cite{xu}. One 70M continuation ends
with 198 copies of a single token. Across continuations,
different repetitions can push word frequencies far apart even when
the next token is almost certain.

Removing highly repetitive samples narrows the gap between 70M and
160M only slightly. The models also differ in how their own
continuations evolve. From the first block to the last, mean token
entropy rises by .57 bits at the final 160M checkpoint, changes by
just .06 at 410M and falls at 70M and at the early 160M checkpoint
(Appendix~\ref{app:real}).
These differences in how the text develops help explain the value
of comparing a checkpoint with itself. We can change how much history
the model sees while keeping its learned predictions for any given
visible input fixed.

\paragraph{How much do future predictions change?}
We replayed the paired window experiments to recover the model's probabilities for
each counted word. These words become less frequent in the short
window. To separate the two effects, use the squared change in
\emph{future} expected counts from \eqref{eq:innovation}, relative
to the corresponding squared change in the current word.
Appendix~\ref{app:lex} shows how to measure the ratio without new
continuations. The numerator is the within-prompt variance of the sum of predicted
word probabilities, summed over words. The denominator is the sum
of one-step conditional variances. The ratio falls from $1.053$ to $.892$ at 160M and from
$1.824$ to $1.074$ at 410M. At both checkpoints a smaller amount
of later variation accompanies a unit of local variation.
To check sensitivity to the size of the word list's total count,
we also subtracted the count vector expected if all counted words
came in their average WikiText proportions. The ratio for these
residual features falls from $.969$ to $.524$ and from $1.578$
to $.645$, respectively.

\subsection{Which differences survive across blocks?}\label{app:sets}

If a word occurs ten times in one block, it can dominate a
squared count even if it never appears again. We therefore record the
set $K_b$ of distinct token IDs in each of four 128-token blocks.
Use the unit vector $Z_b=\mathbf1_{K_b}/\sqrt{|K_b|}$. Its inner
product with another block vector is the size of their intersection
divided by the geometric mean of their sizes. This measures relative
overlap while ignoring repetitions inside each block.

Let $A$ be the mean variance trace of a block, $C$ the average
covariance trace over the six distinct block pairs, and $V_Z$
the trace variance of the mean of the four vectors. All are computed
within a prompt and then averaged. For an independent answer
$Z'$ to the same prompt,
\[
 A=1-\tfrac14\sum_b E\langle Z_b,Z'_b\rangle,\qquad
 C=\tfrac16\sum_{b<c}E\langle Z_b,Z_c-Z'_c\rangle,\qquad
 4V_Z=A+3C .
\]
Thus $C$ measures how much more two blocks overlap when they belong
to one answer than when they come from different answers to the
same prompt. To estimate each trace use the sample covariance with
divisor one less than the number of answers. Equivalently subtract
the average inner product across all distinct answer pairs from
the average within one answer.

\paragraph{From discovery to a new test.}
On the original 16 prompts we explored several representations.
With $Z_b$, truncation increased $A$ by .0097 and .0189 and
decreased $4V_Z$ by .0516 and .1058 at 160M and 410M.
Before drawing new answers we recorded three predictions per
checkpoint in a local plan. We expected $A$ to rise, $C$ to fall
and $4V_Z$ to fall.

We then took the first four tokens of the same 60 articles used
for test CE. None of these openings appeared among the 16 original
prompts. We drew eight new pairs of answers per article and checkpoint,
giving 1,920 answers of 512 tokens. Each pair shares the sampling
noise at every step and the first 13 tokens exactly. We averaged the
two estimates for one duplicated opening and weighted all 59 distinct
openings equally. For each bootstrap replicate we resampled 59 openings with
replacement, keeping both policies, models and all statistics
together. We used 100,000 replicates. The six planned
contrasts use percentile limits at $.025/6$ and $1-.025/6$ for
nominal family coverage of 95\%. Other intervals are pointwise 95\%.

\begin{center}\small
\begin{tabular}{llrrrrr}
\toprule
Model & Statistic & Full & 16 & Change & Adjusted interval & Drops\\
\midrule
160M & $A$    &.8801&.8737&$-.0064$ &$[-.0120,-.0007]$&38/59\\
     & $C$    &.0399&.0108&$-.0291$ &$[-.0357,-.0230]$&58/59\\
     & $4V_Z$ &1.0000&.9062&$-.0938$&$[-.1171,-.0721]$&57/59\\
410M & $A$    &.8787&.8744&$-.0043$ &$[-.0101,+.0016]$&35/59\\
     & $C$    &.0637&.0160&$-.0477$ &$[-.0553,-.0405]$&59/59\\
     & $4V_Z$ &1.0698&.9224&$-.1474$&$[-.1724,-.1237]$&58/59\\
\bottomrule
\end{tabular}
\end{center}

\noindent
The two predictions about persistence and total dispersion replicated
in both models. The prediction about individual blocks failed.
At 160M the normalized overlap between corresponding blocks of
two answers rose after truncation. At 410M the change in $A$
was unresolved. The contribution $3\Delta C/\Delta(4V_Z)$ was
93.2\% and 97.1\%, respectively. For the first and last blocks alone,
covariance fell from .0241 to .0003 and from .0347 to .0027.
After removing every token ID in the original word groups and
renormalizing each block (zero for an empty set), $4V_Z$ still
changed by $-.0875$ $[-.1013,-.0743]$ and $-.1467$ $[-.1629,-.1312]$.

\paragraph{Comparing covariance shares on the same scale.}
For a raw block count vector $N_b$, put $U_b=N_b/\sqrt{128}$.
The variance trace of the mean of the four $U_b$ is
$128V_{\rm id}$. Thus $512V_{\rm id}=A_U+3C_U$ by the same
calculation as for $Z_b$. We divide the change in each cross-block
term by the change in its own total, using unrounded means.
For raw counts the ratios are approximately $1.203/1.615$ at 160M and
$.935/1.098$ at 410M, with the components shown rounded.
As an exploratory check we recomputed each ratio within each of the
100,000 paired resamples. Pointwise 95\% intervals for the raw
shares are $[68.0,85.2]\%$ and $[77.5,99.2]\%$. For normalized
sets they are $[89.8,97.4]\%$ and $[94.4,100.1]\%$.
A share can exceed 100\% if the two components change in opposite
directions. We also compute changes in distinct ID counts from
unrounded means.

\paragraph{Local randomness and raw frequencies.}
We also used exactly the same one-hot features for each draw
and for whole-answer frequencies. For each full path we evaluated
both predictors at the same prefixes. For each policy's own paths,
we saved the chosen tokens, next-token entropies and $1-\|p_i\|^2$.
Within each prompt we computed $d$ in Appendix~\ref{app:information}
by averaging mismatches at matching positions across distinct answers.

\begin{center}\small
\begin{tabular}{lrr}
\toprule
Change with truncation & 160M & 410M\\
\midrule
Shannon entropy, shared (bits)&$+.100\ [+.051,+.147]$&$+.459\ [+.406,+.514]$\\
Shannon entropy, own (bits)&$-.285\ [-.381,-.189]$&$+.057\ [-.047,+.159]$\\
Draw variance $A_0$, own &$+.0030\ [-.0049,+.0109]$&$+.0218\ [+.0127,+.0309]$\\
Prefix variation $d-A_0$ &$-.0029\ [-.0109,+.0050]$&$-.0215\ [-.0307,-.0124]$\\
Position variance $d$ &$+.00006\ [-.00027,+.00041]$&$+.00027\ [-.00007,+.00061]$\\
All tokens $512V_{\rm id}$&$-1.615\ [-2.524,-.941]$&$-1.098\ [-1.467,-.749]$\\
33 words $512V$&$-.192\ [-.264,-.139]$&$-.184\ [-.216,-.152]$\\
33 words, adjusted $512V$&$-.147\ [-.221,-.094]$&$-.144\ [-.171,-.118]$\\
\bottomrule
\end{tabular}
\end{center}

At 410M an increase in conditional draw variance almost exactly
offset a decrease in prefix variation. Consequently the decline
in $512V_{\rm id}$ from 3.031 to 1.933 came almost entirely from
covariance across positions. The same covariance term explains
the 160M decline from 3.276 to 1.661, despite a different entropy
response. The 33 words' aggregate share changed by just $-.0014$
and $+.0020$. Adjusting for their total as in Appendix~\ref{app:lex}
preserves the decline. On the original prompts the raw all-token
changes were $-.171$ and $-.431$, with the interval spanning zero
at 160M.

\paragraph{What can increase as persistence falls?}
The short window raised the mean number of distinct IDs per answer
from 320.3 to 333.5 and from 296.3 to 323.2. This suggests looking
separately at first and later appearances. In this exploratory
calculation let $N_v$ count blocks containing ID $v$, let
$I_v=\mathbf1_{\{N_v>0\}}$ and let $J_v=N_v-I_v$. Since
$I_vJ_v=J_v$, within any prompt
\[
 \operatorname{Var} N_v
 =\operatorname{Var} I_v+
 \underbrace{\operatorname{Var}J_v+2E[J_v]\Pr(I_v=0)}_{\text{reuse contribution}} .
\]
Summing over IDs and dividing by 512 gives the following changes.
The first term is the expected size of the symmetric difference of
two answers' token sets divided by 1,024. We estimate the last
contribution by subtracting the sample variances.
\begin{center}\small
\begin{tabular}{lrrr}
\toprule
 & Presence & Reuse & Total\\
\midrule
160M &$+.0123\ [+.0064,+.0185]$&$-.0676\ [-.0780,-.0576]$&$-.0553$\\
410M &$+.0353\ [+.0284,+.0423]$&$-.1140\ [-.1271,-.1013]$&$-.0787$\\
\bottomrule
\end{tabular}
\end{center}
Thus answers can differ in more token types while showing less
variation in the number of blocks that contain each type. Normalizing the entire answer's
presence vector to unit length changes the question to relative
overlap. Its variance falls by .0151 and .0149. The same two
answers can have both a larger intersection and a larger symmetric
difference. The decline in persistence survives both conventions
for weighting the blocks.

\section{Language-model measurements and the entropy criterion}\label{app:real}

\paragraph{Inputs.}
The stems, in draw order, are
\emph{On the second day}, \emph{According to the report},
\emph{The story begins with}, \emph{For the first time},
\emph{One of the most}, \emph{At the end of}, \emph{There was a time},
\emph{It was the first}, \emph{In the middle of}, \emph{After a few days},
\emph{At the beginning of}, \emph{By the time the}, \emph{For many years the},
\emph{Since the beginning of}, \emph{A number of people}, and
\emph{As a result of}. We use the shared tokenizer without adding
special tokens. In WikiText-103 raw v1, top-level headings delimit
64 articles. We remove these headings, concatenate nonempty lines
and keep 60 articles with at least 516 tokens. 

\paragraph{Conditions and sampling.}
The non-deduplicated Pythia checkpoints share a tokenizer and
training order. We evaluate the final 70M, 160M and 410M models
and the 160M model at steps 10k and 50k. The final step is 143k.
The 160M window sweep uses $k=16,32,64,128,256$, and the 410M
follow-up uses $k=16$. Counting shared initial draws in each
condition gives $11\times16\times16\times512=1{,}441{,}792$
scored positions, excluding auxiliary branches. Sampling continues
past end-of-text.

\paragraph{Decoding and numerical checks.}
We sample in batches of 32 by maximizing logit minus the log of an
independent unit exponential draw for every vocabulary entry. The
random seed is 541239 plus the zero-based batch index. We reuse
full-context outputs and draws through the first $k+1-4$ predictions
for limited histories. All 50,304 logits are included. On the local
160M implementation an initial BF16 consistency check failed before
any primary path was saved. On eight 129-token excerpts the mean
total variation distance from an eager FP32 reference was .371
using BF16 scaled dot-product attention and .00015 using FP32.
The evaluation paths and teacher losses use FP32. In spot checks of the
primary FP32 runs with scaled dot-product attention, full decoding
with versus without a cache differed by at most .00031 in
total variation. Separate suffix recomputation agreed within .001
bits for selected target losses and entropies. We also reproduced
both full and 16-token results using the alternate 160M step-143k weight
snapshot. Peak PyTorch allocation was 4.64 GiB, with one model loaded
at a time on a single RTX 5090.

\paragraph{Attributes and intervals.}
We decode each token separately, strip surrounding whitespace,
lowercase it and require exact equality to one of the entries below.
The ten groups also define a pooled alternative.
\begin{center}\small
\begin{tabular}{@{}ll@{}}
\toprule
the, a, an & is, was, are, were, be\\
and, or, but & it, its, this, that\\
in, on, at & i, we, you\\
to, of, for & he, she, they\\
from, with, by & as, if, when\\
\bottomrule
\end{tabular}
\end{center}
All tokens contribute to the denominator. For each planned difference
we resample stems with replacement jointly across conditions, retaining
all their draws, and resample articles separately. We recompute article
CE, the reference trace and the centroid on each of 5,000 replicates.
We use the 2.5th and 97.5th percentiles of the resulting distribution.

\paragraph{Sensitivity.}
At 160M, 16 tokens versus full history gives pooled-group $R=.743$
versus .814. Four token indicators for any punctuation in
\texttt{.,!?;:}, any digit, an uppercase first nonspace character
and any newline give .724 versus .875. For 70M versus 410M
these alternatives give 1.192 versus 1.090 and 1.594 versus 1.031,
reversing the small primary difference. Restricting the analysis to
the final 256 tokens attenuates the 16-token effect on $R$ to $-.038$.
Among 256 draws per condition, 91 short and 56 full draws contain
end-of-text. No primary draw contains an ID beyond the tokenizer.
Retaining pairs with neither end-of-text nor 20\% or more duplicate
four-grams leaves 131 pairs across all stems, with $\Delta R=-.212$.
All draws enter the primary estimates.

At 410M the same filter retains 141 pairs with $\Delta R=-.413$ and
$\Delta\hf=+.004$ bits $[-.118,.117]$. Pooling into ten word classes
gives $\Delta R=-.366$ on all draws. Using the formatting indicators
gives $+.076$ $[-.216,.423]$.

\paragraph{Location and covariance.}
With the 16-token limit, the mean distance of the prompt centroids
to the WikiText mean rises from .0206 to .0254 at 160M and from
.0208 to .0262 at 410M. At 160M the change in first-to-last block
covariance $C_{14}$ is $-.000126$ $[-.000207,-.000039]$.
At 410M the short-window $10^3 C_{14}$ is $-.027$ $[-.105,.046]$.
The intervals here and in Table~\ref{tab:replication} distinguish
the level under the short window from the paired change.

\paragraph{Full-context comparisons.}
For the final 70M, 160M and 410M models, CE is 5.683, 4.854 and
4.070 bits, free entropy is 5.963, 6.455 and 5.135, and $R$ is
.977, .738 and .994. At 160M, $R$ falls from 1.227 at step 10k
to 1.110 at 50k and .738 at the end, while free entropy rises.
CE at 50k (4.796) is slightly below final CE on this sample.

\paragraph{Repetition and entropy drift.}
The 70M draw with 198 identical final token IDs has mean entropy
.0045 bits in the last block.
We measure duplication as one minus the number of distinct token
four-grams divided by 509, counting overlapping windows. The six
70M draws and two 10k draws with at least 20\% duplication
contribute 5.24\% and 1.36\% of their respective
variance traces, using the original stem means. Removing them and
recentering changes $R$ from .977 to .943 and from 1.227 to 1.221.
Even a stricter paired 5\% filter leaves gaps relative to final 160M
of $+.208$ and $+.457$, respectively.

The full-context entropy change from the first to the last 128 positions
is $+.567$ bits $[.439,.686]$ at final 160M, versus $+.063$
$[-.060,.186]$ at 410M. It is $-.226$ at 70M and $-.268$ at 10k.
The distinctive drift of final 160M persists after excluding
end-of-text and high-duplication paths.

\subsection{How a change in token probabilities affects later prefixes}
We derive the path term in Proposition~\ref{prop:sign} using a
finite-horizon form of the performance difference lemma
\cite{kakade,ross}. The expected entropy of a continuation
\cite{braverman,cao} measures the effect of an earlier choice.
Differences between prefix distributions can either grow or shrink
over time \cite{he}.

\paragraph{Local loss and prefix evolution.}
Let $F$ and $S$ be full and short predictors, with distributions
$f_t(\cdot\mid x),s_t(\cdot\mid x)$ at prefix $x$ before draw $t$.
Let $h_{F,t}(x)$ and $h_{S,t}(x)$ be their entropies in bits.
For a teacher law $P$ with prefix marginals $\pi_t$ and conditional
$p_t$, write $\pi_t g$ for expectation of a function $g$ of the prefix.
For positive predictive probabilities, the change in teacher-forced CE is
\[
 \Delta\ce_N=\frac1N\sum_{t=1}^N\pi_t
 \left[D_{\rm KL}(p_t\|s_t)-D_{\rm KL}(p_t\|f_t)\right].
\]
The local change in entropy $\delta h_t=h_{S,t}-h_{F,t}$ instead satisfies
\[
 \delta h_t(x)=-\sum_y(s_t-f_t)(y\mid x)\log_2 f_t(y\mid x)
                 -D_{\rm KL}(s_t\|f_t)(x).
\]
Thus even at fixed prefixes, increased CE does not fix the sign of
the entropy change.

For $i\in\{F,S\}$ let $K_t^i$ append a token sampled by predictor $i$.
For example $K_t^S g(x)=\sum_y s_t(y\mid x)g(xy)$. Starting from a
common distribution over prompts, the generated prefix laws obey
$d_{t+1}^i=d_t^i K_t^i$. With $\Delta d_t=d_t^S-d_t^F$,
\begin{equation}
 \Delta d_{t+1}=\Delta d_t K_t^S+d_t^F(K_t^S-K_t^F),\qquad
 \Delta d_1=0 .
 \label{eq:transport}
\end{equation}
The first term propagates earlier differences. The second injects
the new change in next-token probabilities. This equation is exact
on the whole prefix, even if a model reads only a suffix.

\paragraph{Future entropy carried by the shifted probability.}
For a continuation of $N$ tokens let $V^S_{N+1}=0$ and
$V^S_t=h_{S,t}+K_t^S V^S_{t+1}$. This is the expected sum of entropies
from $t$ to $N$ given the prefix. At each $x$, put
$\lambda_t=\tfrac12\sum_y|s_t-f_t|$. When $\lambda_t>0$ define
$q^+_t=(s_t-f_t)_+/\lambda_t$ and $q^-_t=(f_t-s_t)_+/\lambda_t$.
These distributions specify which next tokens gained or lost mass.
Define
\[
 c_{t,N}(x)=\mathbb E_{y\sim q^-_t}V^S_{t+1}(xy)
             -\mathbb E_{y\sim q^+_t}V^S_{t+1}(xy),
\]
setting it to zero when the conditionals agree. A positive value means
the new choices lead to less uncertain continuations on average.

\begin{proof}[Derivation of the path term in Proposition~\ref{prop:sign}]
After subtracting $D_N$, the remaining difference times $N$ is
$\sum_t\Delta d_t h_{S,t}$. Substitute
$h_{S,t}=V_t^S-K_t^S V_{t+1}^S$ and use \eqref{eq:transport}.
The sum telescopes to
$\sum_{t<N}d_t^F(K_t^S-K_t^F)V_{t+1}^S=-\sum_{t<N}d_t^F[\lambda_t c_{t,N}]$.
By cross-scoring, the same residual is
$N(E_{SS}-E_{SF})=-NL_N$. Dividing by $-N$ gives the claim.
\end{proof}
The adjustment $J_N$ in \eqref{eq:sign} includes differences in
initial prompts between the real and generated texts.
 
\paragraph{Identical teacher statistics can hide opposite outcomes.}
Consider two binary tokens. The teacher and $F$ draw a fair first bit
and an independent second bit with entropy .30. The alternative $S_{\alpha}$
draws a first one with probability $\alpha$ and uses second-bit entropies
1 after zero and .10 after one. Choose all nonfair second-bit
probabilities below one half. For $\alpha=.25$ and $.75$ the teacher CE
increases by the same .292 bits per token, by symmetry of the first
target. The teacher entropy increase is also identical at .031 bits.
Yet
\[
 \Delta\hf(2)=\tfrac12[h_2(\alpha)-.30-.90\alpha]
\]
is $+.143$ and $-.082$, respectively. On $[.5,1]$ the unique zero
is $\alpha\simeq .6761$ by monotonicity. Identical aggregate teacher
measurements leave the direction of the probability shift unidentified.

\paragraph{The order of comparison.}
The decomposition in \eqref{eq:sign} changes the readout first.
Reversing that order assigns the interaction differently. At $N=512$ the four
cross-scores, with rows indexing the readout and columns the path
source in order $(F,S)$, are
\[
 E^{160}=\begin{pmatrix}6.4551&6.3631\\6.5314&6.1209\end{pmatrix},
 \qquad
 E^{410}=\begin{pmatrix}5.1349&5.3727\\5.5908&5.2111\end{pmatrix}.
\]
Averaging the two orders assigns
$\tfrac12[(E_{FS}-E_{FF})+(E_{SS}-E_{SF})]$ to the path change.
At 160M this gives $-.251$ bits, 75\% of the net decline, leaving
$-.083$ for the readout. At 410M the corresponding terms are
$-.071$ and $+.147$. In fact the 410M path effect changes sign,
from $-.380$ with the short readout to $+.238$ with the full one.
Only the net change is invariant to the order.

\paragraph{Paired comparisons at 512 tokens.}
Replayed and original cumulative gaps agree within $.000004$ bits
at every horizon at both checkpoints. The exploratory contrast of the
two window responses (410M minus 160M) is $+.410$ bits $[.304,.515]$
under paired resampling. The difference in $D$ is $+.379$
$[.333,.427]$ and the difference in $L$ is $-.031$ $[-.098,.038]$.

\paragraph{Locating the final negative segment.}
At 160M the cumulative gap is already slightly negative at token 14
and positive at 15. The first and last 128-token blocks average
$+.122$ bits $[.048,.195]$ and $-.691$ bits $[-.812,-.569]$.
The following values bracket the start of the final run of negative
cumulative differences in Figure~\ref{fig:prefix}.
\begin{center}\small
\begin{tabular}{@{}rrr@{}}
\toprule
Horizon $N$ & Direct change $D_N$ & Path term $L_N$\\
\midrule
224 & .23317 & .23301\\
225 & .23253 & .23309\\
\bottomrule
\end{tabular}
\end{center}
The bootstrap range for the onset is 173--283. At token 225 the
pointwise interval for the gap is $[-.091,.086]$. For the other
160M window lengths $32,64,128,256$, the corresponding onsets are
112, 112, 173 and unobserved through 512. At $k=256$ the terminal
gap is $+.004$ $[-.045,.057]$. At 410M with $k=16$ the first and
last blocks give $+.305$ and $-.059$ bits, respectively.

\section{Estimating a finite response from short continuations}
\label{app:branches}
The entropy forecasts use eight blocks of 64 tokens, a finer
partition than the four blocks used to measure lexical persistence. For the first
128 positions we independently sample 16 short-policy paths per stem
using a new random stream. For block $b=3,\ldots,8$, start a new branch
with a prefix ending after $64(b-2)$ post-prompt tokens. Take 64 draws
under $S$ and use the entropies of its next 64 draws for the block.
The primary anchor is the corresponding WikiText prefix, using all 60
articles with four draws each. The alternative uses each of the 256
archived full-model paths as an anchor. Only the last 16 tokens of
each anchor are visible to $S$. For example, the prediction for token
129 uses the real suffix after 64 post-prompt tokens and 64 new draws.
It has no access to the evaluation path of the short model.
The comparator for both forecasts is the observed cumulative entropy
of the archived full model. We use the same block schedule for the
two checkpoints and do not fit a coefficient.

Let $a(t)$ be the first target of the branch used to score position $t$,
$\nu_a$ the anchor law before that target, and
$G_{a,t}=K_a^S\cdots K_{t-1}^S h_{S,t}$, with an empty product at $a=t$.
Ignoring sampling noise, the forecast and its residual are
\begin{align}
 \widehat\Delta_N&=\frac1N\sum_{t=1}^N
        [\nu_{a(t)}G_{a(t),t}-d_t^F h_{F,t}], \\
 \Delta\hf(N)-\widehat\Delta_N
   &=\frac1N\sum_{t=1}^N(d_{a(t)}^S-\nu_{a(t)})G_{a(t),t}.
 \label{eq:residual}
\end{align}
The second line follows by propagating $d_a^S$ to time $t$.
With full-model anchors this truncates the sum in
\eqref{eq:transport} to changes since the anchor. In blocks 3--8,
the difference from full-model anchoring is an additional term
$(\pi_a-d_a^F)G_{a,t}$ per target in the forecast. Both versions
share the initial prompt draws and full baseline. The initial prompts
need not follow $\pi_1$.

For each term let $\operatorname{osc}(G)=\sup G-\inf G$ over starting
suffixes and let $\nu^k$ denote the marginal on the last $k$ tokens.
A strict $k$-token rule makes $G$ a function of that suffix. Subtracting
$\inf G$ and applying the definition of total variation yields
\[
 \left|\Delta\hf(N)-\widehat\Delta_N\right|
 \le\frac1N\sum_{t=1}^N
 \operatorname{osc}(G_{a(t),t})
 \big\|(d^S_{a(t)})^k-\nu_{a(t)}^k\big\|_{\rm TV}.
\]
A forecast exceeding this bound in absolute value would certify the
sign at the population level. The residual measures
how much the starting suffix still affects the expected entropy after
the short model has generated its own tokens.

\paragraph{Uncertainty and provenance.}
For horizon curves we resample the 16 prompt clusters in pairs, retaining
all draws within each. The same stem indices resample short branches
from prompts and full-model anchors. For WikiText we independently
resample 60 article clusters, retaining the four branches at every
anchor for each selected article. We compute pointwise percentiles
from 5,000 resamples. For each curve we record the earliest position
of its final strictly negative segment, coding no such segment by 513.
We report the 2.5th and 97.5th percentiles of that location.
The 160M data and both full-history runs informed the design. Before
the 410M short-window evaluation we saved the predictions and hashes
of their inputs in the local record \texttt{prefix/before.json}.
The evaluation script checks those hashes. Only the 410M short-window
outcome was held back. 

\paragraph{Error relative to the observed gap.}
The WikiText forecast at 160M puts the onset at 218 versus 225
observed, with a terminal error of $+.071$ bits. On 410M both
forecasts predict a positive terminal gap. The errors are $+.150$
bits $[.094,.209]$ with WikiText anchors and $+.082$ $[.026,.136]$
with full-model anchors. Using the teacher change $W_N$ alone
would give errors of $+1.508$ and $+1.258$ bits at 160M and 410M.


{\small
\begin{thebibliography}{99}
\bibitem{dapo}
Q. Yu et al.
\href{https://arxiv.org/abs/2503.14476}{DAPO: an open-source LLM reinforcement learning system at scale}.
arXiv:2503.14476, 2025, Section 3.2.
\bibitem{gray}
R. M. Gray.
\href{https://www-ee.stanford.edu/~gray/it.pdf}{\emph{Entropy and Information Theory}}.
Corrected first edition, 2023 revision, Section 2.6.
\bibitem{bergovoy}
R. Yellin Bergovoy, Y. David, and D. Gower.
\href{https://arxiv.org/abs/2612.07486}{Rate, class, and the missing conserved quantity in language models}.
arXiv:2612.07486, 2026.
\bibitem{zhu}
X. Zhu, Z. Qi, W. Liu, H. Chi, Y. Tan, X. Sun, and J. Wang.
\href{https://arxiv.org/abs/2610.16041}{Autoregressive decoding as a martingale:
Characterizing the stochastic dynamics of LLM generation}.
arXiv:2610.16041, 2026.
\bibitem{braverman}
M. Braverman, X. Chen, S. Kakade, K. Narasimhan, C. Zhang, and Y. Zhang.
\href{https://proceedings.mlr.press/v119/braverman20a.html}{Calibration, entropy rates, and memory in language models}.
ICML, 2020.
\bibitem{wu}
Y. Wu and F. Farnia.
\href{https://arxiv.org/abs/2609.02275}{Do large language models capture the diversity in their training data?}
arXiv:2609.02275, 2026.
\bibitem{takahashi}
S. Takahashi and K. Tanaka-Ishii.
\href{https://aclanthology.org/J19-3003/}{Evaluating computational language models with scaling properties of natural language}.
\emph{Computational Linguistics}, 45(3), 481--513, 2019.
\bibitem{yehudai}
G. Yehudai, H. Kaplan, G. Dar, R. Rassin, A. Ghandeharioun, M. Geva, and A. Globerson.
\href{https://arxiv.org/abs/2407.15160}{When can Transformers count to $n$?}
arXiv:2407.15160, 2024, revised 2026.
\bibitem{shaffy}
A. Shaffy, M. Dhakal, S. Shrestha, and K. W. Ross.
\href{https://arxiv.org/abs/2610.16653}{Counting with attention and LayerNorm:
Norm scaling and representation geometry}. arXiv:2610.16653, 2026.
\bibitem{hahn}
M. Hahn.
\href{https://aclanthology.org/2020.tacl-1.11/}{Theoretical limitations of self-attention in neural sequence models}.
\emph{Transactions of the Association for Computational Linguistics}, 8:156--171, 2020.
\bibitem{attention}
A. Vaswani et al.
\href{https://arxiv.org/abs/1706.03762}{Attention is all you need}.
NeurIPS, 2017.
\bibitem{cabannes}
V. Cabannes, E. Dohmatob, and A. Bietti.
\href{https://proceedings.iclr.cc/paper_files/paper/2024/hash/28f734334f9f325b515933e70b6b412c-Abstract-Conference.html}{Scaling laws for associative memories}.
ICLR, 2024.
\bibitem{zucchet}
N. Zucchet, F. D'Angelo, A. K. Lampinen, and S. Chan.
\href{https://proceedings.neurips.cc/paper_files/paper/2025/hash/323b34ddc3b1787a685f4664d8dbb76c-Abstract-Conference.html}{The emergence of sparse attention: impact of data distribution and benefits of repetition}.
NeurIPS, 2025.
\bibitem{malladi}
S. Malladi, K. Lyu, A. Panigrahi, and S. Arora.
\href{https://papers.nips.cc/paper/2022/hash/32ac710102f0620d0f28d5d05a44fe08-Abstract-Conference.html}{On the SDEs and scaling rules for adaptive gradient algorithms}.
NeurIPS 35, 2022.
\bibitem{adam}
D. P. Kingma and J. Ba.
\href{https://arxiv.org/abs/1412.6980}{Adam: a method for stochastic optimization}.
ICLR, 2015.
\bibitem{adamw}
I. Loshchilov and F. Hutter.
\href{https://arxiv.org/abs/1711.05101}{Decoupled weight decay regularization}.
ICLR, 2019.
\bibitem{pythia}
S. Biderman et al.
\href{https://proceedings.mlr.press/v202/biderman23a.html}{Pythia: a suite for analyzing large language models across training and scaling}.
ICML, 2023.
\bibitem{wiki}
S. Merity, C. Xiong, J. Bradbury, and R. Socher.
\href{https://arxiv.org/abs/1609.07843}{Pointer sentinel mixture models}.
ICLR, 2017.
\bibitem{kakade}
S. Kakade and J. Langford.
\href{https://people.eecs.berkeley.edu/~pabbeel/cs287-fa09/readings/KakadeLangford-icml2002.pdf}{Approximately optimal approximate reinforcement learning}.
ICML, 2002, Lemma 6.1.
\bibitem{ross}
S. Ross, G. J. Gordon, and J. A. Bagnell.
\href{https://proceedings.mlr.press/v15/ross11a.html}{A reduction of imitation learning and structured prediction to no-regret online learning}.
AISTATS, 2011.
\bibitem{cao}
S. Cao, G. Valiant, and P. Liang.
\href{https://proceedings.neurips.cc/paper_files/paper/2025/hash/7ab0b27a78dcc27755b55d1bc8274918-Abstract-Conference.html}{On the entropy calibration of language models}.
NeurIPS, 2025.
\bibitem{he}
T. He, J. Zhang, Z. Zhou, and J. Glass.
\href{https://aclanthology.org/2021.emnlp-main.415/}{Exposure bias versus self-recovery: are distortions really incremental for autoregressive text generation?}
EMNLP, 2021.
\bibitem{xu}
J. Xu, X. Liu, J. Yan, D. Cai, H. Li, and J. Li.
\href{https://proceedings.neurips.cc/paper_files/paper/2022/hash/148c0aeea1c5da82f4fa86a09d4190da-Abstract-Conference.html}{Learning to break the loop: analyzing and mitigating repetitions for neural text generation}.
NeurIPS, 2022.
\bibitem{lee}
J. Lee, L. Xiao, S. S. Schoenholz, Y. Bahri, R. Novak, J. Sohl-Dickstein, and J. Pennington.
\href{https://arxiv.org/abs/1902.06720}{Wide neural networks of any depth evolve as linear models under gradient descent}.
arXiv:1902.06720, 2019.
\bibitem{yang}
G. Yang and E. Littwin.
\href{https://arxiv.org/abs/2308.01814}{Tensor Programs IVb: Adaptive optimization in the infinite-width limit}.
arXiv:2308.01814, 2023.
\bibitem{malladilm}
S. Malladi, A. Wettig, D. Yu, D. Chen, and S. Arora.
\href{https://arxiv.org/abs/2210.05643}{A kernel-based view of language model fine-tuning}.
arXiv:2210.05643, 2022, revised 2023.
\bibitem{bayer}
C. Bayer and J. Teichmann.
\href{https://arxiv.org/abs/math/0502473}{The proof of Tchakaloff's theorem}.
arXiv:math/0502473, 2005.
\bibitem{rao}
R. Liu, J. Regier, N. Tripuraneni, M. I. Jordan, and J. McAuliffe.
\href{https://arxiv.org/abs/1810.04777}{Rao-Blackwellized stochastic gradients for discrete distributions}.
arXiv:1810.04777, 2018, revised 2019.
\bibitem{distill}
A. K. Menon, A. S. Rawat, S. J. Reddi, S. Kim, and S. Kumar.
\href{https://arxiv.org/abs/2005.10419}{Why distillation helps: a statistical perspective}.
arXiv:2005.10419, 2020.
\bibitem{wyner}
A. D. Wyner and J. Ziv.
\href{https://doi.org/10.1109/TIT.1973.1055107}{A theorem on the entropy of certain binary sequences and applications---I}.
IEEE Transactions on Information Theory, 19(6), 769--772, 1973.
\bibitem{wucov}
J. Wu, W. Hu, H. Xiong, J. Huan, V. Braverman, and Z. Zhu.
\href{https://proceedings.mlr.press/v119/wu20c.html}{On the noisy gradient descent that generalizes as SGD}.
ICML, PMLR 119, 10367--10376, 2020.
\end{thebibliography}}
\end{document}